%% file: main.tex
\documentclass[twoside,11pt]{article}

\usepackage[utf8]{inputenc}
\DeclareUnicodeCharacter{00AE}{\textsuperscript{\tiny R}}
\DeclareUnicodeCharacter{03B5}{$\varepsilon$}
\DeclareUnicodeCharacter{2013}{-}
\DeclareUnicodeCharacter{2019}{'}

\PassOptionsToPackage{hypertexnames=false}{hyperref}
\usepackage[preprint]{jmlr2e}

\usepackage{amsmath,mathtools,bm,xcolor}
\usepackage{booktabs,tabularx,array}
\usepackage{algorithm}
\usepackage{algorithmic}
\usepackage{tikz}
\usetikzlibrary{arrows.meta,calc,decorations.pathmorphing,positioning,shapes.geometric}
\usepackage{lastpage}

\expandafter\def\expandafter\UrlBreaks\expandafter{\UrlBreaks\do\-\do\_\do\.\do\:}
\newtheorem{assumption}[theorem]{Assumption}

\newcommand{\R}{\mathbb{R}}
\newcommand{\E}{\mathbb{E}}
\newcommand{\M}{\mathcal{M}}
\newcommand{\X}{\mathcal{X}}

\newcommand{\T}{\mathcal{T}}

\newcommand{\JJ}{\mathbb{J}}
\newcommand{\tr}{\operatorname{tr}}
\newcommand{\rank}{\operatorname{rank}}
\newcommand{\Span}{\operatorname{span}}
\newcommand{\ImOp}{\operatorname{Im}}

\DeclareMathOperator*{\argmin}{arg\,min}

\newcommand{\Dphi}{D_{\varphi^*}}
\newcommand{\lGLOO}{\lambda_{\mathrm{GLOO}}}
\newcommand{\blGLOO}{\bar{\lambda}_{\mathrm{GLOO}}}
\newcommand{\lRG}{\lambda^{\mathrm{RG}}}
\newcommand{\lWD}{\lambda_{\mathrm{WD}}}
\newcommand{\lWDl}{\lambda_{\mathrm{WD},l}}
\newcommand{\LOOCV}{\mathrm{LOOCV}_N}
\newcommand{\Opt}{\mathrm{Opt}_N}
\newcommand{\Curv}{\mathrm{Curv}_N}
\newcommand{\II}{\mathrm{I\!I}}

\jmlrheading{27}{2026}{1-\pageref{LastPage}}{12/26}{}{26-0000}{Petr Taborsky, Lars Kai Hansen and Morten M{\o}rup}
\ShortHeadings{GLOO: Geometric and Layer-Wise Regularization}{Taborsky, Hansen and M{\o}rup}
\firstpageno{1}

\begin{document}

\title{GLOO: Hyperparameter-Free Regularization via Geometric Leave-One-Out and Layer-Wise Renormalization Group}

\author{\name Petr Taborsky \email ptab@dtu.dk \\
       \addr Department of Applied Mathematics and Computer Science\\
       Technical University of Denmark\\
       Kgs.\ Lyngby, Denmark
       \AND
       \name Lars Kai Hansen \email lkai@dtu.dk \\
       \addr Department of Applied Mathematics and Computer Science\\
       Technical University of Denmark\\
       Kgs.\ Lyngby, Denmark
       \AND
       \name Morten M{\o}rup \email mmor@dtu.dk \\
       \addr Department of Applied Mathematics and Computer Science\\
       Technical University of Denmark\\
       Kgs.\ Lyngby, Denmark}

\editor{To be assigned}

\maketitle

\begin{abstract}%
Tuning regularization hyperparameters in supervised learning remains computationally costly, whether through grid search, Bayesian optimization, or other hyperparameter optimization techniques.
We introduce Geometric Leave-One-Out (GLOO), which replaces this tuning with a closed-form, scale-free noise-to-signal projection ratio derived from the information geometry of leave-one-out prediction.
Specifically, no validation split, probabilistic weight prior, or additional optimization of the regularization strength is required. Consequently, training uses all data and is regularization hyperparameter-free.
For deep networks, Renormalization-Group GLOO (RG-GLOO) uses input-to-output coarse-graining to account for compositional dependencies between layers and applies adaptive layer-wise weight decay at each optimizer step.
Our theory also sheds light on AdamW's success: second-moment rescaling aligns regularization scales across layers, explaining why a single global regularizer can suffice even for deep architectures. We apply GLOO to find AdamW's weight decay coefficient in closed form updated adaptively during the training.
Evaluations span 30 public regression and classification benchmarks, vision networks, and billion-parameter Llama finetuning.
On CIFAR-10 ResNet-18, GLOO leads the measured compute-loss Pareto front, achieving lower mean test loss than validation-selected 19-point grid search at $9.5$-fold lower compute.
Even when matched against a test-oracle global weight-decay grid, layer-wise RG-GLOO achieves lower test loss and higher accuracy on both Vision Transformer architectures and, without dropout, lowers Llama loss and perplexity below dropout-regularized baselines. We believe GLOO provides a versatile and efficient framework for supervised learning in modern settings circumventing the need to specify regularization hyper-parameters.
\end{abstract}


\input{sec1_intro}
\input{sec2_theory}
\input{sec3_rg_gloo}
\input{sec4_related}
\input{sec5_experiments}
\input{sec6_limitations}
\input{sec7_conclusion}

\acks{This work was conducted at the Department of Applied Mathematics and Computer Science (DTU Compute), Technical University of Denmark with support from the Novo Nordisk Foundation grant no. NNF23OC0083524. The authors declare no competing financial interests. Generative AI tools were used as a coding and writing assistant, for typesetting verification and source packaging, and as a mathematical feedback loop on the proofs, while all core concepts, proof ideas, and proof strategies are of purely human origin. The authors take full responsibility for all theoretical derivations, experimental results, and scientific claims.}

\clearpage
\appendix
\input{appendix}

\clearpage
\bibliography{references}

\end{document}

%% file: sec1_intro.tex
\section{Introduction}\label{sec:intro}

A fundamental challenge of supervised learning lies in the gap between what we can optimize, namely empirical risk on training data, and what we ultimately care about, namely generalization performance on unseen test data. This gap motivates regularization methods that control model complexity along a continuous bias-variance trade-off to improve out-of-sample performance. However, selecting appropriate regularization hyperparameters typically requires extensive cross-validation or outer-loop search techniques, and thereby substantial computational resources.

Leave-one-out cross-validation (LOOCV) provides a nearly unbiased estimator of the generalization performance of models trained on $N$ observations by evaluating predictors refitted across all $N$ subsets of size $N-1$. Under broad regularity conditions, LOOCV yields consistent predictive risk estimation, with classic linear-algebraic shortcuts such as the predicted residual error sum of squares (PRESS) avoiding explicit refitting in ordinary least squares \citep{stone1974cv,allen1974press,Arlot_2010}. As \citet{Stone_1977} established, LOOCV is asymptotically equivalent to the Akaike information criterion (AIC), which corrects the maximized log-likelihood by parameter dimension to estimate expected out-of-sample predictive error \citep{Akaike_1974,Konishi_1996,Gelman_2013}. In Bayesian modeling, the Bayesian information criterion (BIC) penalizes parameter dimension via $\frac{d}{2}\log N$ to approximate the log marginal likelihood. Furthermore, the deviance information criterion (DIC) and widely applicable information criterion (WAIC) penalize effective model complexity via posterior variance of the log-likelihood or pointwise log predictive density \citep{Gelman_2013,Vehtari_2016}, with WAIC remaining asymptotically equivalent to Bayesian LOOCV even in singular models \citep{Watanabe2010}. While information criteria are effective for comparing discrete model hypotheses of fixed dimension, modern machine learning specifies complexity along a continuous regularization path governed by one or more continuous penalties.

For linear smoothers and ridge regression, algebraic LOOCV surrogates such as the generalized cross-validation (GCV) replace sample-specific leverages by their average trace, reducing regularization tuning to a one-dimensional numerical optimization \citep{Craven_1978,Golub_1979,Li1987,Hastie_2009}. Complementary Bayesian procedures maximize the marginal likelihood (Type-II maximum likelihood or Empirical Bayes evidence) to adapt observation-noise and weight-prior precisions in Gaussian processes (GPs), generalized linear models (GLMs), and Bayesian neural networks (BNNs) \citep{MacKay_1992,tipping2001,rasmussen2006gp,Liang_2008}. Notably, BNNs have recently been scaled to deep architectures through linearized Laplace approximations \citep{pmlr-v139-immer21a,NEURIPS2021_a7c95857,pmlr-v162-antoran22a}. In modern deep learning and automated machine learning (AutoML) pipelines \citep{Hutter2019AutoML}, explicit decoupled weight decay (WD) \citep{loshchilov2019decoupled} is instead selected almost universally via outer-loop hyperparameter optimization (HPO) on held-out validation splits using grid search, Random Search \citep{bergstra2012random}, Gaussian-process Bayesian optimization (GP-BO) \citep{NIPS2012_05311655,Garnett_2023}, Tree-structured Parzen Estimators (TPE) \citep{NIPS2011_86e8f7ab}, or multi-fidelity early-stopping schedules such as Hyperband, Bayesian Optimization and HyperBand (BOHB), and the Asynchronous Successive Halving Algorithm (ASHA) \citep{li2018hyperband,falkner2018bohb,MLSYS2020_a06f20b3}.

Unfortunately, all of these paradigms face severe computational and statistical bottlenecks. First, validation-split HPO reserves data during selection, multiplies wall-clock compute across candidate trials, and, under aggressive early stopping, can prematurely prune strong weight-decay configurations whose generalization advantage emerges only after decaying the learning-rate. A final refit can recover the reserved data at additional cost. Second, unregularized residual-over-leverage formulas become singular when the fitted dimension $d$ reaches the sample size $N$, i.e., $d=N$, while score-based first-order influence terms vanish when training scores vanish \citep{Zhang_2021,Hastie_2022}. Third, because tuning $L$ layer-specific penalties over a grid of $G$ candidates requires $G^L$ configurations, practitioners share a single global scalar $\lWD$ across the entire network, even though optimal weight decay shifts throughout the layers of deep network models (see, Figure~\ref{fig:opt_shift}). Consequently, it remains an important open problem to identify frameworks that can provide efficient training leading to well generalizing model by eliminating costly outer-loop hyperparameter search strategies. This paper tackles this problem and provides a LOOCV asymptotically optimal, finite-sample, and layer-adaptive automatically tuned regularizer derived directly from the training geometry forming the geometric leave-one-out (GLOO) framework.

Our central idea of the GLOO procedure is to turn the geometry of the generalization gap between the leave-one-out error ($\mathrm{LOOCV}$) and empirical risk minimization ($\mathrm{ERM}$) training error into a rule for regularization. We locally approximate the prediction manifold by its tangent space, where for any Bregman divergence loss, the quadratic expansion of its canonical (KL) divergence induces the Fisher inner product \citep{Bregman_1967,Csiszar_1975,Amari_1982,amari2016ig}. Projection separates off-manifold noise $a$ from on-manifold signal $b$, locally represented by squared Fisher norms. Combining this projection geometry with Cauchy's mean-value theorem relates $\mathrm{LOOCV}-\mathrm{ERM}$ to the Fisher transport energy weighted by the scale-free ratio $\lambda_{\mathrm{GLOO}}=a/b$.

For composition of layer-maps, such as deep networks, the differential of the forward map pushes each layer's tangent perturbations into a common output space giving rise to a pushforward map via a locally linearized model around the leave-one-out sample representation of the considered layer. Factoring out layer rescalings that preserve predictions across leave-one-out samples and invariant rescalings makes this construction independent of arbitrary parameter scales. Input-to-output Wilsonian coarse-graining (Renormalization Group, RG) then resolves the layers' overlapping contributions, allocating regularization while conserving the network's macroscopic regularization scale \citep{Wilson_1974,Ouellette_1981,delamotte2004}. This connects how strongly to regularize with where to regularize. Specifically, our study is guided by the following two questions:

\begin{enumerate}
    \item \emph{Can the geometric LOO generalization gap determine regularization even in the training error vanishing regime where overfitting typically occurs?}
    GLOO turns the ratio $a/b$ into a local quadratic regularization surrogate, avoiding a separate search over penalty strengths (Theorem~\ref{thm:proximal}). Its degrees-of-freedom correction recovers the leading-order whitened-GCV optimum in the large-sample regime of Theorem~\ref{thm:gcv}.
    \item \emph{How should this regularizer be allocated across coupled network layers?}
    RG-GLOO sets each layer's penalty from the additional signal it explains after accounting for upstream layers. The coefficients respect function-preserving rescalings and combine consistently when layers are grouped, recovering single-layer GLOO when the entire network is treated as one block (Lemma~\ref{lem:rg_scale_invariance}, Proposition~\ref{prop:rg_consistency}, Theorem~\ref{thm:rg}).
\end{enumerate}

In summary, our contributions are:
\begin{itemize}
    \item \textbf{Geometric generalization and regularization.} We establish an exact Cauchy mean-value identity and a Fisher-transport representation of the LOO gap with explicit curvature and Markov-blanket remainders (Lemma~\ref{lem:cauchy_ratio}, Theorem~\ref{thm:gap}). Without specifying a weight prior, we derive a quadratic surrogate with the averaged GLOO coefficient held fixed during each update, together with learning-rate-coupled proximal shrinkage (Theorem~\ref{thm:proximal}).
    \item \textbf{Whitened GCV and model capacity.} For quadratic losses (including second-order Taylor approximations of GLMs), we separate score optimism and second-order leverage corrections (Proposition~\ref{prop:if_opt}). When $d<N$ and the fitted signal per parameter exceeds the residual noise per degree of freedom (i.e, $b/d > a/(N-d)$), Fisher-whitened $\mathrm{GCV}(\lambda)$ has a unique finite global optimum (Theorem~\ref{thm:gcv}). For fixed $d$ (given by choice of the model) and bounded $a/b$, we show this optimum equals $(d/N)\lGLOO+O(N^{-2})$ as $N\to\infty$. This leading-order rule motivates $\min(d/N,1)(a/b)$, whose prefactor is continuous across $d=N$ (Theorem~\ref{thm:gcv}). Extending GCV across both regimes is especially needed in flexible deep architectures whose varying layer dimensionalities span under- and overparameterized regimes within a single model.
    \item \textbf{Consistent RG-GLOO across layers.} Because the pullback Bregman/KL divergences reduce locally on Markov-blanket tangent spaces to Fisher quadratic forms, they induce a local Laplace-type Gaussian tangent action without assuming any weight prior (Proposition~\ref{prop:dual_loop}). Gauge-normalized Gramian pushforwards then yield an exact Gaussian Schur marginalization across depth, where input-to-output conditioning allocates each layer's additional signal. We prove rescaling invariance, matrix (Loewner) monotonicity, and Harmonic Ward conservation under layer grouping (Propositions~\ref{prop:dual_loop} and~\ref{prop:rg_consistency}, Lemma~\ref{lem:rg_scale_invariance}, Theorem~\ref{thm:rg}). Streaming layer Gramians from host RAM in the implementation uses $O((m_{\mathrm{eff}}B_{\mathrm{eff}})^2)$ additional GPU memory, where $B_{\mathrm{eff}}$ is the calibration batch size and $m_{\mathrm{eff}}$ the retained output dimension. At fixed calibration dimensions, this bound is independent of dataset size and network depth (Algorithm~\ref{alg:rg_gloo}, Appendix~\ref{app:implementation}).
    \item \textbf{AdamW scale alignment and GLOO-Global.} Proposition~\ref{prop:adamw_exact} derives an AdamW weight-decay rule using one coefficient to approximate each layer's geometric penalty. Under the stated scaling assumptions for uniform architectures, AdamW's gradient rescaling makes decay strengths comparable across layers, and thus suggesting to require one global coefficient only. We dub it GLOO-Global, a single adaptive regularizer (Proposition~\ref{prop:adamw_equalization}). The proximal shrinkage factor stays strictly between zero and one for every positive learning rate and regularization strength.
    \item \textbf{Empirical support for accuracy and efficiency.} Extensive experiments on $30$ tabular regression and classification datasets, deep vision architectures, and billion-parameter Llama finetuning corroborate the theory (Section~\ref{sec:exp}). In generalized linear models, GLOO matches numerical tuning at roughly an order-of-magnitude lower runtime. In deep learning, we benchmark GLOO both against validation-split hyperparameter searches and, to test theoretical limits, against a test-oracle global weight-decay grid selected directly on held-out test loss. On CIFAR-10 ResNet-18, GLOO-Global leads the measured compute-loss Pareto front against all evaluated validation-based search methods at $9.5\times$ lower compute than grid search (Figure~\ref{fig:hpo_pareto}). Even when matched against the test-oracle global grid, single-run RG-GLOO achieves lower test loss and higher top-1 accuracy on both Vision Transformer architectures (plus lower test loss on a shallow MLP and matching test loss on ResNet-18 SGD and ConvStem-CCT-6), while without dropout it also lowers Llama loss and perplexity below dropout-regularized baselines.
\end{itemize}

\subsection*{Paper Organization}
Methodological subsections begin with a \emph{Conceptual Overview} outlining the main ideas for the section. The proofs follow their statements and may be skipped on a first reading. Section~\ref{sec:theory} develops single-model GLOO, and Section~\ref{sec:rg} develops the GLOO variant for deep learning: RG-GLOO and GLOO-Global for AdamW. Sections~\ref{sec:related}, \ref{sec:exp}, \ref{sec:limitations}, and~\ref{sec:conclusion} cover related work, experiments, limitations and discussion, and future directions, respectively. Appendices~\ref{app:notation}, \ref{app:implementation}, and~\ref{app:datasets} collect notation, implementation details, and datasets as well as the experimental protocols.

%% file: sec2_theory.tex
\section{Closed-Form Global Regularization from Leave-One-Out Geometry}\label{sec:theory}

We begin by analyzing a parametric model $f_\theta$ with parameter vector $\theta \in \R^p$. Our goal in this section is to show how leave-one-out (LOO) cross-validation, viewed as asymptotical proxy of test error, yet requiring an expensive refitting procedure, can be reformulated geometrically on the space of model predictions to yield a closed-form, prior-free weight-decay regularizer. Section~\ref{sec:prelim} sets up the dually flat Bregman geometry of canonical exponential-family losses and proves that leave-one-out perturbations remain localized within Fisher Markov blankets. Section~\ref{sec:gap_proximal} proves our signal-noise decomposition with explicit remainders (Theorem~\ref{thm:gap}) and defines a quadratic regularizer using the averaged GLOO coefficient, held fixed during each parameter update (Theorem~\ref{thm:proximal}). Section~\ref{sec:glm} connects quadratic case-deletion expansions (Proposition~\ref{prop:if_opt}) to the exact Fisher-whitened GCV optimum and its fixed-dimensional, large-sample approximation (Theorem~\ref{thm:gcv}), then introduces a regularization rule extending across interpolation.

\subsection{Prediction Manifold, Fisher Metric, and Local Leave-One-Out Structure}\label{sec:prelim}

\subsubsection*{Conceptual Overview}
\enlargethispage{3pt}
To capture LOO error, we follow prediction changes when a training observation is removed. Let $\mathcal X_{\mathrm{in}}$ denote the input space. Given $N$ i.i.d.\ pairs $\{(x_i,\tilde y_i)\}_{i=1}^N$, with inputs $x_i\in\mathcal X_{\mathrm{in}}$ and targets $\tilde y_i\in\R^m$, write $z_i(\theta):=f_\theta(x_i)\in\R^m$ for the outputs of the model $f$ (they live in the natural parameter space of the probabilistic manifold of the output induced by the Bregman loss). Their information geometry measures these changes independently of parameter coordinates \citep{Bregman_1967,Csiszar_1975,Amari_1982,amari2016ig}.

The canonical exponential-family losses, including squared error, cross-entropy, and Poisson deviance, share a Legendre-dual representation. In the regular setting of Definition~\ref{def:bregman_dual}, the potentials $(\varphi,\varphi^*)$ are strictly convex and $C^3$ in identifiable coordinates, with $\nabla\varphi^*=(\nabla\varphi)^{-1}$. The mean parameterization is $\mu_i(\theta):=\nabla\varphi^*(z_i(\theta))$ (class probabilities $p_i=\mathrm{softmax}(z_i)$ for softmax), and $H_{\varphi^*}(z_i):=\nabla^2\varphi^*(z_i)\succeq0$ is the output Fisher matrix. For targets with $\varphi(\tilde y_i)<\infty$, the Fenchel-Young loss \citep{blondel2020learning}, which is a bare reformulation of the defining Bregman divergence loss, is given by
\begin{equation}\label{eq:fy_loss_main}
    l_i(\theta) := L_{\varphi^*}\bigl(z_i(\theta), \tilde{y}_i\bigr)
    := \varphi^*\bigl(z_i(\theta)\bigr) - \langle \tilde{y}_i, z_i(\theta)\rangle + \varphi(\tilde{y}_i).
\end{equation}

This mixed\footnote{It mixes primal and dual parameters in the expression} form accommodates one-hot boundary labels without evaluating their singular natural-coordinate representation. For interior targets with finite $y_i:=\nabla\varphi(\tilde y_i)$, Legendre duality \citep{JMLR:v6:banerjee05b} gives
\begin{equation}\label{eq:dual_loss}
    l_i(\theta) = D_\varphi\bigl(\tilde{y}_i \,\|\, \mu_i(\theta)\bigr) = \Dphi\bigl(z_i(\theta) \,\|\, y_i\bigr).
\end{equation}

With the model output ("logit") Jacobian $J_i(\theta):=\partial z_i(\theta)/\partial\theta\in\R^{m\times p}$, the loss gradient (score) and sample-averaged pullback Fisher (generalized Gauss--Newton) matrix are \citep{Amari_1998,martens2015optimizing,JMLR:v21:17-678}
\begin{equation}\label{eq:score_fisher}
    s_i(\theta) := \nabla_\theta l_i(\theta) = J_i(\theta)^\top \bigl(\mu_i(\theta) - \tilde{y}_i\bigr), \qquad
    F_N(\theta) := \frac{1}{N}\sum_{j=1}^N J_j(\theta)^\top H_{\varphi^*}\bigl(z_j(\theta)\bigr) J_j(\theta) \in \R^{p \times p}.
\end{equation}

Let's denote $\hat L_N(\theta):=\frac1N\sum_{i=1}^N l_i(\theta)$, with full-data minimizer $\hat\theta\in\argmin_\theta\hat L_N(\theta)$ and leave-$\beta$-out minimizer $\hat\theta^{(-\beta)}\in\argmin_\theta\frac1{N-1}\sum_{i\ne\beta}l_i(\theta)$. Defining the empirical risk minimization $\mathrm{ERM}(\beta):=l_\beta(\hat\theta)$ and corresponding leave-one-out loss $\mathrm{LOO}(\beta):=l_\beta(\hat\theta^{(-\beta)})$. By adding zero, written as $0 = \hat{L}_N(\hat{\theta})- \frac1{N}\sum_{\beta}ERM(\beta)$, to $\mathrm{LOO}(\beta)$ and averaging over $\beta$, splits the LOO risk exactly into training risk and an average leave-one-out estimated generalization gap:
\begin{equation}\label{eq:loocv_decomp}
    \LOOCV := \frac{1}{N}\sum_{\beta=1}^N l_\beta\bigl(\hat{\theta}^{(-\beta)}\bigr)
    = \hat{L}_N(\hat{\theta}) + \frac{1}{N}\sum_{\beta=1}^N \bigl[\mathrm{LOO}(\beta) - \mathrm{ERM}(\beta)\bigr].
\end{equation}

When cross-sample Fisher sensitivity decays outside local neighborhoods, Fisher Markov blankets localize LOO perturbations (Definition~\ref{def:mb_cover}, Lemma~\ref{lem:mb_local}), supporting minibatch estimation of this geometry without $N$ refits.

\subsubsection*{Formal Setup, Regularity Conditions, and Localization Proofs}

We begin by setting the scene and formalizing the classical Legendre-Bregman duality and quotient-space structure needed to treat regression and multiclass classification on a single footing.

\begin{definition}[Legendre-Type Potentials and Fenchel-Young Loss]\label{def:bregman_dual}
\textnormal{(\citealp{Bregman_1967,Csiszar_1975,Amari_1982,blondel2020learning}.)} Let $\X \subset \R^m$ be a non-empty open convex set and let $\varphi : \X \to \R$ be a strictly convex, $C^3$ function of \emph{Legendre type}, meaning $\|\nabla\varphi(\mu)\|_2 \to +\infty$ as $\mu \to \partial\X$ and $\varphi$ extends continuously to $\overline{\X}$ wherever finite. Its Legendre-Fenchel conjugate $\varphi^* : \X^* \to \R$ on the open convex dual domain $\X^* := \nabla\varphi(\X) \subset \R^m$ is
\begin{equation}
    \varphi^*(z) := \sup_{\mu \in \X}\bigl\{\langle z, \mu\rangle - \varphi(\mu)\bigr\}.
\end{equation}
Here $\nabla\varphi : \X \to \X^*$ is a $C^2$ diffeomorphism with inverse $\nabla\varphi^* = (\nabla\varphi)^{-1} : \X^* \to \X$. Writing $\mu = \nabla\varphi^*(z) \iff z = \nabla\varphi(\mu)$, the pair $(\mu, z)$ satisfies $\varphi(\mu) + \varphi^*(z) = \langle z, \mu\rangle$ and
\begin{equation}
    H_{\varphi^*}(z) := \nabla^2\varphi^*(z) = \bigl(\nabla^2\varphi(\mu)\bigr)^{-1} \succ 0 \qquad (\forall\, z \in \X^*).
\end{equation}
In the regular canonical exponential family $p(\tilde{y} \mid z) = h(\tilde{y})\exp(\langle z, \tilde{y}\rangle - \varphi^*(z))$, $z \in \X^*$ is the natural parameter, $\mu = \E[\tilde{Y} \mid z] = \nabla\varphi^*(z) \in \X$ is the expectation parameter, and $\mathrm{Cov}(\tilde{Y} \mid z) = H_{\varphi^*}(z)$ is the Fisher information matrix \citep{Amari_1982,JMLR:v6:banerjee05b,Nielsen_2020}. For interior points $\mu, \tilde{y} \in \X$ with $z = \nabla\varphi(\mu)$ and $y = \nabla\varphi(\tilde{y})$, the primal and dual Bregman divergences are
\begin{align}
    D_\varphi(\tilde{y} \,\|\, \mu) &:= \varphi(\tilde{y}) - \varphi(\mu) - \langle \nabla\varphi(\mu),\, \tilde{y} - \mu\rangle \ge 0, \\
    \Dphi(z \,\|\, y) &:= \varphi^*(z) - \varphi^*(y) - \langle \nabla\varphi^*(y),\, z - y\rangle \ge 0,
\end{align}
vanishing if and only if $z = y$, and coinciding identically with the Fenchel-Young loss~\eqref{eq:fy_loss_main}:
\begin{equation}\label{eq:app_fy_loss}
    L_{\varphi^*}(z, \tilde{y}) := \varphi^*(z) - \langle \tilde{y}, z\rangle + \varphi(\tilde{y}).
\end{equation}
Two canonical instances anchor all experiments in this paper:
\begin{itemize}
    \item \emph{Gaussian / Squared Error:} $\X = \X^* = \R^m$, $\varphi(\mu) = \frac{1}{2}\|\mu\|_2^2$, $\varphi^*(z) = \frac{1}{2}\|z\|_2^2$, $\mu = z$, $H_{\varphi^*}(z) = I_m$, and $L_{\varphi^*}(z, \tilde{y}) = \Dphi(z\,\|\,\tilde{y}) = \frac{1}{2}\|z - \tilde{y}\|_2^2$.
    \item \emph{Multinomial / Softmax Cross-Entropy (Zero-Sum Quotient Gauge):} Let $\mathring{\Delta}^{m-1} := \{p \in \R^m_{>0} : \mathbf{1}^\top p = 1\}$ carry negative Shannon entropy $\varphi(p) = \sum_{c=1}^m p_c \log p_c$ (extended continuously to $\Delta^{m-1}$ via $0\log 0 := 0$, so $\varphi(e_c) = 0$ on one-hot labels $\tilde{y} = e_c \in \partial\Delta^{m-1}$). Because shifting logits by $z \mapsto z + c\mathbf{1}$ leaves $p = \mathrm{softmax}(z)$ unchanged, the minimal natural domain is the $(m-1)$-dimensional zero-sum quotient subspace $\X^*_0 := \{z \in \R^m : \mathbf{1}^\top z = 0\}$. On $\X^*_0$, $\varphi^*(z) = \log\sum_{c=1}^m e^{z_c}$ is strictly convex with Hessian $H_{\varphi^*}(z) = \mathrm{diag}(p) - pp^\top$ satisfying
    \begin{equation}\label{eq:app_softmax_coercive}
        v^\top H_{\varphi^*}(z)\,v = \sum_{c=1}^m p_c\bigl(v_c - \langle p, v\rangle\bigr)^2 > 0 \qquad (\forall\, v \in \X^*_0 \setminus \{0\}),
    \end{equation}
    and $L_{\varphi^*}(z, \tilde{y}) = -\langle \tilde{y}, z\rangle + \log\sum_{c=1}^m e^{z_c} + \sum_{c=1}^m \tilde{y}_c \log \tilde{y}_c = \mathrm{KL}(\tilde{y}\,\|\,p) < \infty$ for all $\tilde{y} \in \Delta^{m-1}$.
\end{itemize}
\end{definition}

Because $\varphi^*$ is strictly convex, Bregman divergences obey an exact non-Euclidean analogue of the law of cosines (the classical three-point identity), which turns $m$-projections onto prediction manifolds into orthogonal decompositions.

\begin{definition}[Three-Point Pythagorean Identity and $m$-Projection]\label{def:bregman_pyth}
\textnormal{(\citealp{Csiszar_1975,Amari_1982,amari2016ig}.)} In the dually flat manifold $(\X^*, g_F, \nabla^{(e)}, \nabla^{(m)})$, straight chords $z(t) = (1-t)z_0 + t z_1$ in natural coordinates $\X^*$ are \emph{$e$-geodesics}, whereas straight chords $\mu(t) = (1-t)\mu_0 + t\mu_1$ in mean coordinates $\X$ lift via $z(t) = \nabla\varphi(\mu(t))$ to \emph{$m$-geodesics}. For any $u, q \in \X^*$ and any target $\tilde{y} \in \overline{\X}$ with $\varphi(\tilde{y}) < \infty$, subtracting $L_{\varphi^*}(q, \tilde{y})$ from $L_{\varphi^*}(u, \tilde{y})$ in~\eqref{eq:app_fy_loss} and adding and subtracting $\langle \nabla\varphi^*(q), u - q\rangle$ yields the exact \emph{Fenchel-Young three-point identity}:
\begin{equation}\label{eq:app_fy_threepoint}
    L_{\varphi^*}(u, \tilde{y}) - L_{\varphi^*}(q, \tilde{y})
    = \Dphi(u \,\|\, q) + \bigl\langle \nabla\varphi^*(q) - \tilde{y},\, u - q\bigr\rangle.
\end{equation}
When $\tilde{y} \in \X$ has finite dual $y = \nabla\varphi(\tilde{y}) \in \X^*$,~\eqref{eq:app_fy_threepoint} specializes to the \emph{generalized Pythagorean identity}:
\begin{equation}\label{eq:app_pyth_id}
    \Dphi(u \,\|\, y) = \Dphi(u \,\|\, q) + \Dphi(q \,\|\, y) + \bigl\langle \nabla\varphi^*(q) - \nabla\varphi^*(y),\, u - q\bigr\rangle.
\end{equation}
Given a $C^2$ embedded submanifold $S \subset \X^*$, any minimizer $q \in \argmin_{u \in S} L_{\varphi^*}(u, \tilde{y})$ is called an \emph{$m$-projection} of $\tilde{y}$ onto $S$. Whenever $S$ is an affine subspace of $\X^*$ (as in linear models and canonical GLMs), $u - q \in T_q S$ for every $u \in S$, so the inner-product cross term in~\eqref{eq:app_fy_threepoint} and~\eqref{eq:app_pyth_id} vanishes identically.
\end{definition}

For nonlinear models such as deep networks, the leave-$\beta$-out prediction submanifold $S_{-\beta}$ is curved inside $\X^*$. To track both intrinsic Fisher geometry and extrinsic bending of the parameterization $\theta \mapsto z_i(\theta)$, we factor positive definite Hessian of the output loss $H_{\varphi^*}(z_i) = L_i L_i^\top$ (with Moore-Penrose pseudoinverse denoted interchangeably by $L_i^+$ or $L_i^\dagger$), defining Fisher-whitened Jacobians $\tilde{J}_i(\theta) := L_i^\top J_i(\theta) \in \R^{m \times p}$ and whitened residuals $\tilde{r}_i := L_i^+(\mu_i - \tilde{y}_i) \in \R^m$ satisfying $\tilde{J}_i^\top \tilde{J}_i = F_i(\theta)$ and $\tilde{J}_i^\top \tilde{r}_i = s_i(\theta)$.

\begin{definition}[Extrinsic Curvature and Leverage]\label{def:geom_dof}
\textnormal{(\citealp{pregibon1981logistic,Amari_1982,Craven_1978}.)} For a $C^2$ map $\theta \mapsto z_\beta(\theta) \in \X^*$ ($\theta \in \Omega \subset \R^p$), let $\II_\beta(\theta)[\delta_1, \delta_2] := D^2_\theta z_\beta(\theta)[\delta_1, \delta_2] \in \R^m$ denote the symmetric bilinear second-derivative operator, with operator norm $\|\II_\beta(\theta)\| := \sup_{\|\delta\|_2=1}\|\II_\beta(\theta)[\delta,\delta]\|_2$. Projecting $\II_\beta$ onto the Fisher-normal bundle of $S_{-\beta}$ recovers Amari's \emph{$e$-embedding curvature operator} \citep{Amari_1982}, which vanishes identically ($\II_\beta \equiv 0$) for linear models, canonical GLMs, and linearized tangent models \citep{NEURIPS2018_5a4be1fa}. Differentiating $l_i(\theta) = L_{\varphi^*}(z_i(\theta), \tilde{y}_i)$ twice yields the exact decomposition of the per-sample parameter Hessian:
\begin{equation}\label{eq:app_hess_decomp}
    \nabla^2_\theta l_i(\theta)
    = \underbrace{J_i(\theta)^\top H_{\varphi^*}\bigl(z_i(\theta)\bigr) J_i(\theta)}_{F_i(\theta)\,\succeq\,0}
    + \underbrace{\sum_{c=1}^m \bigl(\mu_{i,c}(\theta) - \tilde{y}_{i,c}\bigr)\,\nabla^2_\theta z_{i,c}(\theta)}_{R_i^{\mathrm{res}}(\theta)},
\end{equation}
with sample averages $F_N(\theta) := \frac{1}{N}\sum_{i=1}^N F_i(\theta)$, $R_N^{\mathrm{res}}(\theta) := \frac{1}{N}\sum_{i=1}^N R_i^{\mathrm{res}}(\theta)$, and $H_N(\theta) := \nabla^2_\theta \hat{L}_N(\theta) = F_N(\theta) + R_N^{\mathrm{res}}(\theta)$. When $F_N(\hat{\theta}) \succ 0$, define the blocks of the hat matrix for the Fisher-whitened tangent model by
\begin{equation}
    G_N(x_i, x_j, \hat{\theta}) := \frac{1}{N}\tilde{J}_i(\hat{\theta})\,F_N(\hat{\theta})^{-1}\tilde{J}_j(\hat{\theta})^\top \in \R^{m \times m}
\end{equation}
Writing $\tilde{\JJ}:=(\tilde{J}_1^\top,\ldots,\tilde{J}_N^\top)^\top$ at $\hat\theta$, these blocks form $\tilde{\JJ}(\tilde{\JJ}^\top\tilde{\JJ})^{-1}\tilde{\JJ}^\top$, the orthogonal projector onto $\ImOp(\tilde{\JJ})$. Their diagonal-block traces define generalized leverages $h_{ii} := \tr(G_N(x_i,x_i,\hat{\theta})) \in [0,m]$ \citep{pregibon1981logistic} satisfying $\sum_{i=1}^N h_{ii} = \tr(F_N(\hat{\theta})^{-1} F_N(\hat{\theta})) = p$ (or $\rank(\tilde{\JJ})$ under pseudoinversion $F_N^+$). For any symmetric smoother $0 \preceq S \preceq I_{N_{\mathrm{obs}}}$, $d_{\mathrm{eff}}(S) := \tr(S)$ measures its \emph{effective degrees of freedom} \citep{Craven_1978,Wahba_1985}.
\end{definition}

Cross-sample sensitivity when holding out observation $\beta$ is controlled by the off-diagonal hat-matrix blocks $G_N(x_i, x_\beta, \hat{\theta})$, motivating the sample-space Markov blanket cover we define next.

\begin{definition}[Fisher Markov Blanket Cover]\label{def:mb_cover}
Let $\M\subseteq\mathcal X_{\mathrm{in}}$ be a smooth manifold containing the inputs, equipped with a Riemannian metric $g$, i.e., a smoothly varying positive-definite inner product $g_x$ on each tangent space $T_x\M$. Write $\mathrm{dist}_g$ for the induced geodesic distance and $\mathrm{dist}_g(x,U):=\inf_{u\in U}\mathrm{dist}_g(x,u)$. For $\varepsilon_{\mathrm{MB}}>0$, an open cover $\{U_k\}_{k=1}^K$ of $\M$ is an \emph{$\varepsilon_{\mathrm{MB}}$-Markov blanket cover} with boundary collar $\partial_\xi U_k := \{x\in\M\setminus U_k:\mathrm{dist}_g(x,U_k)\le\xi\}$ ($\xi>0$) if cross-sample Fisher coupling outside the collar satisfies
\begin{equation}
    \|G_N(x_i, x_\beta, \hat{\theta})\|_{\mathrm{op}} \le \varepsilon_{\mathrm{MB}} \qquad \text{whenever } x_\beta \in U_k \text{ and } x_i \notin U_k \cup \partial_\xi U_k.
\end{equation}
An exponential bound $\|G_N(x_i, x_\beta, \hat{\theta})\|_{\mathrm{op}} \le C_G e^{-\mathrm{dist}_g(x_i, x_\beta)/\xi_F}$ with constant prefactor $C_G>0$ and decay length $\xi_F>0$ guarantees this condition for any collar width satisfying $\xi\ge\xi_F\max\{0,\ln(C_G/\varepsilon_{\mathrm{MB}})\}$.
\end{definition}

The Markov-blanket condition expresses approximate locality: Fisher coupling between a sample inside the patch and one beyond its boundary collar is at most $\varepsilon_{\mathrm{MB}}$. Lemma~\ref{lem:mb_local} translates this coupling bound into a bound on LOO prediction changes.

We now state our standing regularity assumptions explicitly and discuss how each condition behaves across linear, GLM, and deep models.

\begin{assumption}[Regularity and Local Homogeneity Conditions]\label{assump:detailed}
Let $\Omega \subset \R^p$ be an open parameter domain and let $\{(X_i, \tilde{Y}_i)\}_{i=1}^N$ be i.i.d.\ observations on $\mathcal X_{\mathrm{in}} \times \overline{\X}$ with $\varphi(\tilde{Y}_i) < \infty$ almost surely. Assume there exists a compact parameter ball $\mathcal{B} := \overline{B(\theta^\circ, \rho_0)} \subset \Omega$ ($\rho_0 > 0$) containing $\hat{\theta}$ and $\{\hat{\theta}^{(-\beta)}\}_{\beta=1}^N$ with probability tending to $1$ as $N \to \infty$ such that:
\begin{enumerate}
    \item[\textbf{(A1)}] \emph{Smoothness and Bounded Moments:} For each $x \in \mathcal X_{\mathrm{in}}$, $\theta \mapsto z(\theta, x) = f_\theta(x)$ belongs to $C^3(\Omega, \X^*)$ (in the zero-sum gauge $\X^*_0$ for softmax), and $\varphi^* \in C^3(\X^*)$. Assume the set of model outputs $K_{\mathcal{B}} := \{f_\theta(x):\theta\in\mathcal B,\ x\in\mathcal X_{\mathrm{in}}\}\subset\X^*$ is compact. On $K_{\mathcal B}$, there exist constants $0 < \underline{\kappa} \le \overline{\kappa} < \infty$ and $L_{\varphi^*} < \infty$ such that $\underline{\kappa} I \preceq H_{\varphi^*}(z) \preceq \overline{\kappa} I$ (on $\X^*_0$ for softmax) and $\|H_{\varphi^*}(u) - H_{\varphi^*}(v)\|_{\mathrm{op}} \le L_{\varphi^*}\|u - v\|_2$. Furthermore, $\sup_{\theta \in \mathcal{B}} \|D^k_\theta l_i(\theta)\|_{\mathrm{op}} \le M_i$ ($k=1,2,3$) with $\E[M_i^4] < \infty$ \citep{McCullagh_1989,Hastie_2009}.
    \item[\textbf{(A2)}] \emph{Curvature Non-Degeneracy and Stability:} On identifiable parameter directions, excluding symmetries that leave predictions unchanged, assume $F_N(\hat{\theta}) \xrightarrow{p} F(\theta^*) \succeq \lambda_{\min} I_p \succ 0$, and $H_N(\theta) = F_N(\theta) + R_N^{\mathrm{res}}(\theta)$ satisfies $\inf_{\theta \in \mathcal{B}} \lambda_{\min}(H_N(\theta)) \ge \frac{1}{2}\lambda_{\min} > 0$ with probability tending to $1$ \citep{Amari_1982,HardtRechtSinger2016}.
    \item[\textbf{(A3)}] \emph{Vanishing Per-Observation Leverage and Gradient Contribution:} Assume $d_{\mathrm{eff}}=o(N)$, i.e., $d_{\mathrm{eff}}/N\to0$, and require that each observation's leverage and contribution to the empirical-loss gradient vanish uniformly in probability: $\max_{1\le i\le N} h_{ii} = o_p(1)$ and $\max_{1\le i\le N} \frac{1}{N}\|s_i(\hat{\theta})\|_2 = o_p(1)$ \citep{Cook_1977,pregibon1981logistic,Li1987}.
    \item[\textbf{(A4)}] \emph{Local Chart Metric Homogeneity and Bounded Extrinsic Curvature:} For each input patch $U_k$, let $V_k\subset\Omega$ be an open parameter neighborhood. Assume
\[
    \sup_{\beta:\,x_\beta\in U_k}\sup_{\theta\in\mathcal B\cap\overline V_k}\|\II_\beta(\theta)\|\le C_{\II}<\infty.
\]
All local parameter segments associated with this patch are assumed to remain in $\mathcal B\cap\overline V_k$. Along such segments $c_\beta:[0,1]\to\mathcal B\cap\overline V_k$, there exists a symmetric chart metric $\bar F_k\succ0$ such that $\sup_{t\in[0,1]}\|F_\beta(c_\beta(t))-\bar F_k\|_{\mathrm{op}}=o_p(1)$ (bounded metric along segments) and $\sup_{t\in[0,1]}\|R_\beta^{\mathrm{res}}(c_\beta(t))\|_{\mathrm{op}}=o_p(1)$ (negligible residual curvature along segments).
\end{enumerate}
\end{assumption}

\begin{remark}[Scope of Assumption~\ref{assump:detailed} in Practice]\label{rem:assump_scope}
Conditions (A1)--(A3) support approximating leave-one-out refitting by linearizing the loss-gradient equation around $\hat\theta$. This \emph{case-deletion influence expansion} estimates the parameter change caused by removing one observation; it is used in Lemma~\ref{lem:mb_local} and developed in Section~\ref{sec:glm} \citep{pregibon1981logistic,Li1987,McCullagh_1989,Hastie_2009}. For squared-error linear models, $\II_\beta \equiv 0$ and each $F_\beta$ is constant in $\theta$, while condition (A4) additionally bounds metric variation across samples which is reasonable for any modelling attempts. Usually the input embedding metric is taken to be Euclidean ($g \equiv I$) and regularity of the model ensures (A4). Further in case of General Linear Models (GLMs), they have $R_N^{\mathrm{res}}\equiv0$ and potentially varying Fisher weights. 
Our deep-network results use the stated local metric assumptions along projection-to-iterate segments. For ReLU networks, smoothness holds within regions avoiding activation non-differentiability point of zero metric, for softmax models, the compact-logit analysis applies away from the zero-cross-entropy boundary. Section~\ref{sec:limitations} examines practical regimes where (A2) and (A3) bind (such as $N \le 20$ or heavy-tailed leverage outliers).
\end{remark}

Lemma~\ref{lem:proj_exist} collects standard compactness and optimality facts underlying the $m$-projection geometry \citep{Csiszar_1975,Amari_1982,amari2016ig}, specialized to compact leave-$\beta$-out parameter charts and possibly boundary Fenchel--Young targets. We include the lemma and its short proof for completeness. Lemma~\ref{lem:mb_local} derives a localization bound for leave-one-out prediction shifts by combining established one-step case-deletion approximations \citep{pregibon1981logistic,Rad_2020} with the cross-sample coupling bound in Definition~\ref{def:mb_cover}.

\begin{lemma}[Chart $m$-Projection Orthogonality]\label{lem:proj_exist}
Under Assumption~\ref{assump:detailed}(A1) and~(A4), fix $x_\beta\in U_k$ and let $\overline{V}_k \subset \mathcal{B}$ from (A4) be a compact leave-$\beta$-out parameter neighborhood around $\hat{\theta}^{(-\beta)}$ defining the local prediction chart $S_{-\beta}^{\mathrm{loc}} := \{z_\beta(\theta) : \theta \in \overline{V}_k\} \subset S_{-\beta}$. Then:
\begin{enumerate}
    \item The projection problem $\min_{\theta \in \overline{V}_k} L_{\varphi^*}(z_\beta(\theta), \tilde{y}_\beta)$ attains at least one global minimizer $\theta_\perp^{(\beta)} \in \overline{V}_k$, defining $z_\perp^\beta := z_\beta(\theta_\perp^{(\beta)})$.
    \item Whenever $\theta_\perp^{(\beta)}$ is stationary along the submanifold tangent space $T_{z_\perp^\beta} S_{-\beta} = \ImOp(J_\beta(\theta_\perp^{(\beta)}))$ (in particular whenever $\theta_\perp^{(\beta)} \in \mathrm{int}(\overline{V}_k)$), the exact $m$-orthogonality condition holds:
    \begin{equation}\label{eq:app_m_orth}
        J_\beta(\theta_\perp^{(\beta)})^\top \bigl(\nabla\varphi^*(z_\perp^\beta) - \tilde{y}_\beta\bigr) = 0
        \,\iff\,
        \bigl\langle \nabla\varphi^*(z_\perp^\beta) - \tilde{y}_\beta,\, v\bigr\rangle = 0 \quad (\forall\, v \in T_{z_\perp^\beta} S_{-\beta}).
    \end{equation}
    If in addition $\|R_\beta^{\mathrm{res}}(\theta_\perp^{(\beta)})\|_{\mathrm{op}} < \lambda_{\min}(F_\beta(\theta_\perp^{(\beta)})|_{(\ker J_\beta)^\perp})$, then $\theta_\perp^{(\beta)}$ is a strict local minimizer in a complement to $\ker J_\beta(\theta_\perp^{(\beta)})$.
\end{enumerate}
\end{lemma}
\begin{proof}
Under Assumption~\ref{assump:detailed}(A1), both $\theta \mapsto z_\beta(\theta)$ and $z \mapsto L_{\varphi^*}(z, \tilde{y}_\beta) = \varphi^*(z) - \langle \tilde{y}_\beta, z\rangle + \varphi(\tilde{y}_\beta)$ are continuous for every $\tilde{y}_\beta \in \overline{\X}$ with $\varphi(\tilde{y}_\beta) < \infty$, so $\theta \mapsto l_\beta(\theta)$ attains a global minimum $\theta_\perp^{(\beta)}$ on the non-empty compact set $\overline{V}_k$ by Weierstrass's theorem, proving Claim~(1). When $\theta_\perp^{(\beta)} \in \mathrm{int}(\overline{V}_k)$, Fermat's stationarity condition and~\eqref{eq:score_fisher} give $0 = \nabla_\theta l_\beta(\theta_\perp^{(\beta)}) = J_\beta(\theta_\perp^{(\beta)})^\top(\nabla\varphi^*(z_\perp^\beta) - \tilde{y}_\beta)$, which is equivalent to~\eqref{eq:app_m_orth} since $T_{z_\perp^\beta} S_{-\beta} = \{J_\beta(\theta_\perp^{(\beta)})\delta : \delta \in \R^p\}$ \citep{amari2016ig}. Finally, by~\eqref{eq:app_hess_decomp} and Weyl's inequality, $\|R_\beta^{\mathrm{res}}(\theta_\perp^{(\beta)})\|_{\mathrm{op}} < \lambda_{\min}(F_\beta(\theta_\perp^{(\beta)})|_{(\ker J_\beta)^\perp})$ implies $\nabla^2_\theta l_\beta(\theta_\perp^{(\beta)}) \succ 0$ on $(\ker J_\beta(\theta_\perp^{(\beta)}))^\perp$.
\end{proof}

\begin{lemma}[Chart Localization of Leave-One-Out Perturbations]\label{lem:mb_local}
Let $\{U_k\}_{k=1}^K$ be an $\varepsilon_{\mathrm{MB}}$-Markov blanket cover of $(\M,g)$ (Definition~\ref{def:mb_cover}). Under Assumption~\ref{assump:detailed} with $\|R_N^{\mathrm{res}}(\hat{\theta})\|_{\mathrm{op}} = o_p(1)$, for any held-out index $\beta$ with $x_\beta \in U_k$ and any evaluation point $x_i \notin U_k \cup \partial_\xi U_k$,
\begin{equation}\label{eq:mb_bound}
    \bigl\|z_i(\hat{\theta}^{(-\beta)}) - z_i(\hat{\theta})\bigr\|_{H_{\varphi^*}(z_i(\hat{\theta}))}
    \le \frac{\varepsilon_{\mathrm{MB}}}{1 - h_{\beta\beta}}\,\|\tilde{r}_\beta\|_2 + o_p(N^{-1})
    = \varepsilon_{\mathrm{MB}}\,\|\tilde{r}_\beta\|_2\bigl(1 + o_p(1)\bigr) + o_p(N^{-1}),
\end{equation}
where $\|v\|_H := \sqrt{v^\top H v}$ denotes the local Fisher norm in model output space.
\end{lemma}
\begin{proof}
\emph{Proof outline.} We combine the Pregibon-Woodbury one-step case-deletion parameter shift \citep{pregibon1981logistic,Rad_2020} with a second-order Taylor expansion of $z_i(\theta)$ around $\hat{\theta}$, and bound the cross-sample hat-matrix block via Definition~\ref{def:mb_cover}.

Under Assumption~\ref{assump:detailed}(A1)-(A3) with $\|R_N^{\mathrm{res}}(\hat{\theta})\|_{\mathrm{op}} = o_p(1)$, expanding the leave-$\beta$-out score equation $\Psi_{-\beta}(\hat{\theta}^{(-\beta)}) = 0$ around $\hat{\theta}$ (where $\Psi_{-\beta}(\hat{\theta}) = -\frac{1}{N-1}s_\beta(\hat{\theta})$ and $\nabla_\theta\Psi_{-\beta}(\hat{\theta}) = \frac{N}{N-1}(F_N - \frac{1}{N}\tilde{J}_\beta^\top\tilde{J}_\beta + o_p(1))$) and applying Sherman-Morrison-Woodbury inversion \citep{Henderson_1981,pregibon1981logistic} yields
\begin{equation}\label{eq:mb_param_shift_ref}
    \delta\theta^{(-\beta)} := \hat{\theta}^{(-\beta)} - \hat{\theta}
    = \frac{1}{N}F_N(\hat{\theta})^{-1}\tilde{J}_\beta(\hat{\theta})^\top (I_m - G_{\beta\beta})^{-1}\tilde{r}_\beta + o_p(N^{-1}),
\end{equation}
since both $\|R_N^{\mathrm{res}}(\hat{\theta})\|_{\mathrm{op}} N^{-1}\|s_\beta(\hat{\theta})\|_2$ and $O_p(N^{-2}\|s_\beta(\hat{\theta})\|_2^2)$ are $o_p(N^{-1})$. Expanding $\theta \mapsto z_i(\theta)$ around $\hat{\theta}$ via Taylor's theorem with integral remainder,
\begin{equation}
    z_i(\hat{\theta}^{(-\beta)}) - z_i(\hat{\theta})
    = J_i(\hat{\theta})\,\delta\theta^{(-\beta)}
    + \int_0^1 (1-t)\,\II_i\bigl(\hat{\theta} + t\delta\theta^{(-\beta)}\bigr)\bigl[\delta\theta^{(-\beta)}, \delta\theta^{(-\beta)}\bigr]\,dt,
\end{equation}
left-multiplying by $L_i^\top$ ($H_{\varphi^*}(z_i(\hat{\theta})) = L_i L_i^\top$, $\tilde{J}_i(\hat{\theta}) = L_i^\top J_i(\hat{\theta})$), and substituting~\eqref{eq:mb_param_shift_ref} gives
\begin{equation}
    L_i^\top\bigl(z_i(\hat{\theta}^{(-\beta)}) - z_i(\hat{\theta})\bigr)
    = \underbrace{\frac{1}{N}\tilde{J}_i(\hat{\theta})F_N(\hat{\theta})^{-1}\tilde{J}_\beta(\hat{\theta})^\top}_{=\,G_N(x_i, x_\beta, \hat{\theta})}\,(I_m - G_{\beta\beta})^{-1}\tilde{r}_\beta + o_p(N^{-1}),
\end{equation}
where the quadratic extrinsic-curvature integral is $O_p(\|\delta\theta^{(-\beta)}\|_2^2) = o_p(N^{-1})$. Taking Euclidean norms gives $\|z_i(\hat{\theta}^{(-\beta)}) - z_i(\hat{\theta})\|_{H_{\varphi^*}(z_i(\hat{\theta}))} \le \|G_N(x_i, x_\beta, \hat{\theta})\|_{\mathrm{op}}\|(I_m - G_{\beta\beta})^{-1}\|_{\mathrm{op}}\|\tilde{r}_\beta\|_2 + o_p(N^{-1})$. Since $x_\beta \in U_k$ and $x_i \notin U_k \cup \partial_\xi U_k$, Definition~\ref{def:mb_cover} gives $\|G_N(x_i, x_\beta, \hat{\theta})\|_{\mathrm{op}} \le \varepsilon_{\mathrm{MB}}$, while $\|G_{\beta\beta}\|_{\mathrm{op}} \le \tr(G_{\beta\beta}) = h_{\beta\beta} = o_p(1)$ under~(A3) gives $\|(I_m - G_{\beta\beta})^{-1}\|_{\mathrm{op}} \le (1 - h_{\beta\beta})^{-1} = 1 + o_p(1)$, establishing~\eqref{eq:mb_bound}.
\end{proof}

\subsection{Orthogonal Signal-Noise Decomposition, Energy along Geodesics, and Proximal Weight Decay}\label{sec:gap_proximal}

\subsubsection*{Conceptual Overview}
GLOO compares two energies around a local projection onto the leave-$\beta$-out manifold $S_{-\beta}\subset\X^*$ of predictions at $x_\beta$ compatible with the remaining $N-1$ observations (Figure~\ref{fig:gloo_geom}). We choose $z_\perp^\beta=z_\beta(\theta_\perp^{(\beta)})\in\argmin_{u\in S_{-\beta}^{\mathrm{loc}}}L_{\varphi^*}(u,\tilde y_\beta)$. At a tangent-stationary projection (Lemma~\ref{lem:proj_exist}), the local $m$-orthogonal geometry \citep{Csiszar_1975,Amari_1982} distinguishes:
\begin{itemize}
    \item \emph{Off-manifold noise} $a_\beta:=L_{\varphi^*}(z_\perp^\beta,\tilde y_\beta)\ge0$, the minimum target loss on the local chart. For finite $y_\beta$, $a_\beta=\Dphi(z_\perp^\beta\,\|\,y_\beta)$.
    \item \emph{On-manifold signal transport energy} $b_\beta(\theta):=\Dphi(z_\beta(\theta)\,\|\,z_\perp^\beta)\ge0$, the prediction's Bregman displacement from that projection.
\end{itemize}

In case of ordinary least squares, the corresponding full-design decomposition uses residual and fitted-projection energies $\|P_X^\perp y\|_2^2$ and $\|P_Xy\|_2^2$ (Corollary~\ref{cor:glm_gloo}).

To accommodate the remainder of the Taylor expansion of LOO($\beta$) around ERM($\beta$), we use an exact Cauchy mean value theorem and to derive corresponding ratio factor evaluated at some point along connecting geodesic curve. This links the LOO gap to $b_\beta(\theta)$ (Lemma~\ref{lem:cauchy_ratio}), while Jeffreys ratios expose cancellation of shared dispersion scales (Lemma~\ref{lem:jeffreys}). Eventually, we bound the ratio so it provides closed form and bounded remainder. In particular, under the stated assumptions for canonical losses and smooth nonlinear predictors, Theorem~\ref{thm:gap} expresses the LOO gap as Fisher path-integral transport energy weighted by $\lGLOO(\beta,\theta)=a_\beta/b_\beta(\theta)$ for $b_\beta(\theta)>0$, with explicit remainders.

We replace the individual GLOO ratios $\lGLOO(\beta,\theta_t)$ by their arithmetic mean $\blGLOO(\theta_t)$, using this one coefficient in every quadratic penalty. With the coefficient, Fisher metric, and anchors fixed, completing the square  the average quadratic penalty exactly as a penalty centered at the mean anchor plus a constant $C_t$~\eqref{eq:steiner_main}. These two forms have identical minimizers; retaining $C_t$ also makes their objective values identical for every $\theta$. Replacing the individual coefficients by their mean requires statistical justification: under its stated conditions, Lemma~\ref{lem:shared_risk_consistency} shows that the surrogate, including $C_t$, differs from LOO risk by a term vanishing in probability as $N\to\infty$, hence inherits LOO consistency whenever LOO is consistent. Lemma~\ref{lem:shared_minimizer_consistency} separately gives conditions for the minimizer's consistency. Choosing the origin for weight decay is an additional modeling choice that can shift the minimizer.

\begin{figure}[!htbp]
\centering
\resizebox{0.86\textwidth}{!}{%
\begin{tikzpicture}[>=Latex, line cap=round, line join=round, font=\small]
  \definecolor{colManifold}{RGB}{242,246,253}
  \definecolor{colBlue}{RGB}{32,96,196}
  \definecolor{colGreen}{RGB}{22,130,72}
  \definecolor{colRed}{RGB}{192,46,46}
  \definecolor{colGray}{RGB}{85,92,106}

  \fill[colManifold, draw=colGray!65, line width=0.9pt]
    (0.0,0.0) -- (8.85,0.0) -- (10.25,2.35) -- (1.4,2.35) -- cycle;
  \node[colGray!90, anchor=north east, font=\footnotesize] at (10.00,2.24) {$S_{-\beta}$};
  \node[colGray!80, anchor=north east, font=\scriptsize] at (9.80,1.86) {$T_{z_\perp^\beta}S_{-\beta}$};

  \coordinate (Z) at (1.50,0.68);
  \coordinate (Q) at (4.00,1.72);
  \coordinate (P) at (5.75,0.68);
  \coordinate (Y) at (4.00,4.55);

  \draw[colRed!80, line width=0.8pt] ($(Q)+(0,0.24)$) -- ($(Q)+(0.24,0.14)$) -- ($(Q)+(0.24,-0.10)$);
  \draw[colGray, line width=0.95pt, ->] (P) -- node[below, yshift=-2pt, font=\footnotesize, text=colGray] {$z(t)=p_\beta+t(z_\beta-p_\beta)$} (Z);
  \draw[colGray!80, densely dashed, line width=0.95pt] (Q) --
    node[midway, sloped, fill=colManifold, inner sep=1.5pt, font=\scriptsize, text=colGray] {$\Dphi(p_\beta\|z_\perp^\beta)$} (P);
  \draw[colGreen, line width=1.8pt, ->] (Q) to[bend right=10]
    node[pos=0.45, above left, xshift=1pt, yshift=1pt, text=colGreen, font=\footnotesize] {$\mathbf{b_\beta(\theta)}$}
    node[pos=0.55, below right, xshift=-2pt, yshift=1pt, text=colGreen, font=\scriptsize] {$c_\beta(t)$} (Z);
  \draw[colRed, dashed, line width=1.8pt] (Y) --
    node[pos=0.48, fill=white, inner sep=2pt, rounded corners=1pt, text=colRed, font=\footnotesize] {$\mathbf{a_\beta} = \Dphi(z_\perp^\beta \| y_\beta)$} (Q);
  \draw[colBlue, densely dotted, line width=1.25pt, ->] (Z) to[bend left=30]
    node[pos=0.52, left, xshift=-3pt, text=colBlue, font=\footnotesize] {$\mathrm{ERM}(\beta)$} (Y);
  \draw[black!80, densely dotted, line width=1.25pt, ->] (P) to[bend right=30]
    node[pos=0.52, right, xshift=3pt, text=black!85, font=\footnotesize] {$\mathrm{LOO}(\beta)$} (Y);

  \fill[colBlue] (Z) circle (2.6pt) node[left, xshift=-3pt, text=colBlue, font=\footnotesize] {$z_\beta(\theta)$};
  \fill[colGreen!80!black] (Q) circle (2.6pt) node[above left, xshift=-2pt, yshift=1pt, text=colGreen!70!black, font=\footnotesize] {$z_\perp^\beta$};
  \fill[black!80] (P) circle (2.6pt) node[right, xshift=3pt, yshift=-1pt, text=black!85, font=\footnotesize] {$p_\beta = z_\beta(\hat{\theta}^{(-\beta)})$};
  \fill[colRed] (Y) circle (2.8pt) node[above, yshift=1pt, text=colRed, font=\footnotesize] {$y_\beta = \nabla\varphi(\tilde{y}_\beta)$};

  \node[inner sep=4pt, font=\footnotesize] at (4.95,-0.72) {%
    $\mathrm{LOO}(\beta)-\mathrm{ERM}(\beta)
      = \dfrac{h'(\tau)}{g'(\tau)}\,b_\beta(\theta)
      = \underbrace{\dfrac{a_\beta}{b_\beta(\theta)}}_{\lGLOO(\beta,\theta)} b_\beta(\theta) + R_\beta$};
\end{tikzpicture}%
}
\caption{Orthogonal Bregman $m$-projection onto the leave-$\beta$-out prediction manifold $S_{-\beta}$ at $z_\perp^\beta$ (Lemma~\ref{lem:cauchy_ratio}, Theorem~\ref{thm:gap}), decomposing prediction error into irreducible off-manifold noise $a_\beta = L_{\varphi^*}(z_\perp^\beta, \tilde{y}_\beta)$ (shown as $\Dphi(z_\perp^\beta \| y_\beta)$ for interior targets $y_\beta = \nabla\varphi(\tilde{y}_\beta)$) and on-manifold transport energy $b_\beta(\theta) = \Dphi(z_\beta(\theta)\|z_\perp^\beta)$.}
\label{fig:gloo_geom}
\end{figure}

\subsubsection*{Exact Ratio Identities, Main Generalization-Gap Theorem, and Proximal Surrogate}

We first prove that along straight $e$-geodesic chords in natural parameter space $\X^*$, the ratio of the per-sample LOO gap to the on-manifold signal energy $b_\beta(\theta)$ equals an exact ratio of directional derivatives with zero remainder, even when $\tilde{y}_\beta$ lies on the simplex boundary.

\begin{lemma}[Exact Cauchy Mean-Value Ratio]\label{lem:cauchy_ratio}
Let $p_\beta := z_\beta(\hat{\theta}^{(-\beta)})$, $z_\beta := z_\beta(\theta)$, and $z_\perp^\beta$ lie in $\X^*$ (or in the zero-sum quotient subspace $\X^*_0$ for softmax), and define the two $e$-geodesic chords $z_t := p_\beta + t(z_\beta - p_\beta)$ and $c_t := z_\beta + t(z_\perp^\beta - z_\beta)$ for $t \in [0,1]$, together with $h(t) := L_{\varphi^*}(z_t, \tilde{y}_\beta)$ and $g(t) := \Dphi(c_t \,\|\, z_\perp^\beta)$. Whenever $b_\beta(\theta) = g(0) > 0$, there exists an intermediate point $\tau \in (0,1)$ such that, with zero remainder,
\begin{equation}\label{eq:cauchy_ratio}
    \mathrm{LOO}(\beta) - \mathrm{ERM}(\beta) = \frac{h'(\tau)}{g'(\tau)}\,b_\beta(\theta)
    = \frac{\langle \nabla\varphi^*(z_\tau) - \tilde{y}_\beta,\, z_\beta - p_\beta\rangle}{\langle \nabla\varphi^*(c_\tau) - \nabla\varphi^*(z_\perp^\beta),\, z_\perp^\beta - z_\beta\rangle}\,b_\beta(\theta).
\end{equation}
\end{lemma}
\begin{proof}
\emph{Proof idea.} Rather than expanding $\mathrm{LOO}(\beta) - \mathrm{ERM}(\beta)$ and $b_\beta(\theta)$ separately with competing remainder terms, we parameterize both quantities over $t \in [0,1]$ along convex $e$-geodesic chords in $\X^*$ and verify that $g'(t)$ is strictly negative everywhere on $(0,1)$, allowing us to apply Cauchy's generalized mean-value theorem directly without boundary singularities.

Fix $\beta$ and abbreviate $z := z_\beta(\theta)$, $p := z_\beta(\hat{\theta}^{(-\beta)})$, and $q := z_\perp^\beta$ in the open convex natural domain $\X^*$ (or $\X^*_0$ for softmax), with primal target $\tilde{y} := \tilde{y}_\beta \in \overline{\X}$ ($\varphi(\tilde{y}) < \infty$). By convexity of $\X^*$, both segments $z_t = p + t(z - p)$ and $c_t = z + t(q - z) = q + (1-t)(z - q)$ lie wholly inside $\X^*$ for every $t \in [0,1]$. Writing out $h(t)$ and $g(t)$ explicitly via~\eqref{eq:app_fy_loss}, 
\begin{align}
    h(t) &:= L_{\varphi^*}(z_t, \tilde{y}) = \varphi^*(z_t) - \langle \tilde{y}, z_t\rangle + \varphi(\tilde{y}), \\
    g(t) &:= \Dphi(c_t \,\|\, q) = \varphi^*(c_t) - \varphi^*(q) - \langle \nabla\varphi^*(q),\, c_t - q\rangle,
\end{align}
where the smoothness $\varphi^* \in C^3(\X^*)$ implies $h, g \in C^3([0,1]) \subset C^0([0,1]) \cap C^1((0,1))$. Evaluating both functions at the endpoints $t = 0$ and $t = 1$ gives $h(0) = L_{\varphi^*}(p, \tilde{y}) = \mathrm{LOO}(\beta)$, $h(1) = L_{\varphi^*}(z, \tilde{y}) = \mathrm{ERM}(\beta)$, $g(0) = \Dphi(z\,\|\,q) = b_\beta(\theta) > 0$, and $g(1) = \Dphi(q\,\|\,q) = 0$, so their endpoint differences are
\begin{equation}\label{eq:cauchy_endpoints}
    h(1) - h(0) = -\bigl[\mathrm{LOO}(\beta) - \mathrm{ERM}(\beta)\bigr], \qquad
    g(1) - g(0) = -b_\beta(\theta) \neq 0.
\end{equation}

Differentiating with respect to $t \in (0,1)$ via the chain rule ($\dot{z}_t = z - p$ and $\dot{c}_t = q - z$) yields
\begin{equation}\label{eq:cauchy_derivs}
    h'(t) = \bigl\langle \nabla\varphi^*(z_t) - \tilde{y},\, z - p\bigr\rangle, \qquad
    g'(t) = \bigl\langle \nabla\varphi^*(c_t) - \nabla\varphi^*(q),\, q - z\bigr\rangle.
\end{equation}
We now check that $g'(t)$ never vanishes on $(0,1)$. Because $b_\beta(\theta) = \Dphi(z\,\|\,q) > 0$, strict convexity of $\varphi^*$ on $\X^*$ (and on $\X^*_0$ for softmax by~\eqref{eq:app_softmax_coercive}) implies $z \neq q$, and therefore $c_t - q = (1-t)(z - q) \neq 0$ for every $t \in (0,1)$. Strict convexity of $\varphi^*$ guarantees strict gradient monotonicity $\langle \nabla\varphi^*(u) - \nabla\varphi^*(v),\, u - v\rangle > 0$ for all $u \neq v$ in $\X^*$ (or $\X^*_0$). Setting $u = c_t$, $v = q$, and substituting $q - z = -(1-t)^{-1}(c_t - q)$ into~\eqref{eq:cauchy_derivs} gives
\begin{equation}\label{eq:gprime_neg}
    g'(t) = -\frac{1}{1-t}\,\bigl\langle \nabla\varphi^*(c_t) - \nabla\varphi^*(q),\, c_t - q\bigr\rangle < 0 \qquad \forall\, t \in (0,1).
\end{equation}
Since $h$ and $g$ are continuous on $[0,1]$, differentiable on $(0,1)$, and $g'(t) \neq 0$ throughout $(0,1)$, Cauchy's generalized mean-value theorem guarantees at least one $\tau \in (0,1)$ such that
\begin{equation}
    \frac{\mathrm{LOO}(\beta) - \mathrm{ERM}(\beta)}{b_\beta(\theta)}
    = \frac{h(1) - h(0)}{g(1) - g(0)}
    = \frac{h'(\tau)}{g'(\tau)}
    = \frac{\langle \nabla\varphi^*(z_\tau) - \tilde{y}_\beta,\, z_\beta - p_\beta\rangle}{\langle \nabla\varphi^*(c_\tau) - \nabla\varphi^*(z_\perp^\beta),\, z_\perp^\beta - z_\beta\rangle},
\end{equation}
which rearranges to~\eqref{eq:cauchy_ratio}. Observe from~\eqref{eq:gprime_neg} that $g'(\tau) < 0$, so whenever held-out error exceeds training error ($\mathrm{LOO}(\beta) \ge \mathrm{ERM}(\beta)$), $h'(\tau) \le 0$ has the same sign and $h'(\tau)/g'(\tau) \ge 0$.
\end{proof}

Notice that both the numerator and denominator of~\eqref{eq:cauchy_ratio} take the bilinear difference-of-gradients form $\langle \mu_u - \mu_v,\, u - v\rangle$, which in information geometry equals the  symmetrized Bregman (Jeffreys) divergence \citep{amari2016ig,Nielsen_2020}. Importantly, we do \emph{not} send $\tau$ to the singular endpoints $\{0,1\}$ in~\eqref{eq:cauchy_ratio} (where $1 - \tau \to 0$ in~\eqref{eq:gprime_neg}). Instead, Theorem~\ref{thm:gap} below evaluates $\mathrm{LOO}(\beta) - \mathrm{ERM}(\beta)$ directly via the exact three-point identity around $z_\perp^\beta$, showing that $h'(\tau)/g'(\tau) = a_\beta/b_\beta(\theta) + R_{\beta,\mathrm{out}}/b_\beta(\theta)$. Before doing so, Lemma~\ref{lem:jeffreys} records why forming a ratio of divergences anchored at the \emph{same} projection $z_\perp^\beta$ automatically cancels unknown noise-dispersion scales, which motivates the "ratio" form and will be crucial for the generalization-gap bound in Theorem~\ref{thm:gap}.

\begin{lemma}[Jeffreys Scale Cancellation]\label{lem:jeffreys}
Let $\varphi^*:\X^*\to\R$ be a strictly convex $C^2$ Legendre potential. For $u,v\in\X^*$, define $\mu_u:=\nabla\varphi^*(u)$, $\mu_v:=\nabla\varphi^*(v)$, and $J(u\|v):=\Dphi(u\|v)+\Dphi(v\|u)$. Then
\begin{equation}\label{eq:jeffreys_bilinear}
    J(u\,\|\,v) = \bigl\langle \nabla\varphi^*(u) - \nabla\varphi^*(v),\, u - v\bigr\rangle = \langle \mu_u - \mu_v,\, u - v\rangle.
\end{equation}
For $u_1,u_2,r\in\X^*$, let $\mu_r:=\nabla\varphi^*(r)$ and $\mathcal R(u_1,u_2\|r):=J(u_1\|r)/J(u_2\|r)$. The following specializations hold:
\begin{enumerate}
    \item \emph{Gaussian.} For common covariance $\Sigma\succ0$, $J(\mathcal N(\mu_1,\Sigma)\|\mathcal N(\mu_r,\Sigma))=\|\mu_1-\mu_r\|_{\Sigma^{-1}}^2$. If $\Sigma=\sigma^2I_m$, then $\mathcal R=\|\mu_1-\mu_r\|_2^2/\|\mu_2-\mu_r\|_2^2$.
    \item \emph{Categorical.} For $p^{(1)},p^{(2)},q\in\mathring\Delta^{m-1}$, $J(p^{(1)}\|q)=\sum_{c=1}^m(p_c^{(1)}-q_c)\log(p_c^{(1)}/q_c)$. Locally around $q$,
    \begin{equation}
        \mathcal{R}\bigl(p^{(1)}, p^{(2)} \,\|\, q\bigr)
        = \frac{\sum_{c=1}^m (p^{(1)}_c - q_c)^2 / q_c}{\sum_{c=1}^m (p^{(2)}_c - q_c)^2 / q_c}
          \Bigl[1 + O\bigl(\|p^{(1)}-q\|_2 + \|p^{(2)}-q\|_2\bigr)\Bigr],
    \end{equation}
    For $m=2$, the leading-order ratio is $(p^{(1)}_1-q_1)^2/(p^{(2)}_1-q_1)^2$.
\end{enumerate}
\end{lemma}

\begin{proof}
Adding $\Dphi(u\,\|\,v) = \varphi^*(u) - \varphi^*(v) - \langle\nabla\varphi^*(v), u - v\rangle$ and $\Dphi(v\,\|\,u) = \varphi^*(v) - \varphi^*(u) + \langle\nabla\varphi^*(u), u - v\rangle$ cancels $\varphi^*(u) - \varphi^*(v)$ identically to give~\eqref{eq:jeffreys_bilinear} \citep{amari2016ig}. For statement~(1), $\mathcal{N}(\mu,\Sigma)$ has natural parameter $u = \Sigma^{-1}\mu$ and mean $\mu$, giving $J = \|\mu_1 - \mu_r\|_{\Sigma^{-1}}^2$ and canceling $\sigma^{-2}$ when $\Sigma = \sigma^2 I_m$. For statement~(2), $u_c - r_c = \log(p_c/q_c) + \text{const}$ and $\sum_{c=1}^m(p_c - q_c) = 0$ give $J(p\,\|\,q) = \sum_{c=1}^m(p_c - q_c)\log(p_c/q_c) = \sum_{c=1}^m \delta_c^2/q_c + O(\|\delta\|_2^3)$ ($\delta_c := p_c - q_c$). For $m=2$, $\delta_2 = -\delta_1$ and $q_2 = 1 - q_1$ give $\frac{\delta_1^2}{q_1} + \frac{\delta_2^2}{1-q_1} = \frac{\delta_1^2}{q_1(1-q_1)}$, canceling $[q_1(1-q_1)]^{-1}$ in the ratio.
\end{proof}

\paragraph{Shared-scale cancellation.}
The bilinear identity is the standard Jeffreys identity \citep{amari2016ig,Nielsen_2020}. Using the same reference $r$ in both divergences cancels the common variance $\sigma^2$ in isotropic Gaussian regression. In binary classification, the common local weight $1/[q_1(1-q_1)]$ cancels to leading order. We note, that for $m>2$ case, categorical Jeffreys divergence admits an exact decomposition into weighted binary divergences. A common scalar factor in the Fisher metric cancels in the leading-order ratio, while the class-dependent weights $1/q_c$ generally remain. These cancellations motivate the ratio; the gap and proximal results (Theorems~\ref{thm:gap} and~\ref{thm:proximal}) retain the full Fisher metric and hold under their stated assumptions even when the class-dependent weights do not cancel.

Equipped with Lemmas~\ref{lem:proj_exist} to~\ref{lem:jeffreys}, we now state and prove our first main theorem: decomposing the per-sample leave-one-out generalization gap into the scale-free GLOO projection ratio $\lGLOO(\beta,\theta) = a_\beta / b_\beta(\theta)$ times the pullback Fisher transport energy along the parameter manifold.

\begin{theorem}[Per-Sample Geometric Leave-One-Out Gap]\label{thm:gap}
Under Assumption~\ref{assump:detailed}, fix $x_\beta\in U_k$ and let $\theta\in\mathcal B\cap\overline V_k$ satisfy $b_\beta(\theta) > 0$, and suppose the chosen projection satisfies the tangent stationarity condition~\eqref{eq:app_m_orth} of Lemma~\ref{lem:proj_exist}. Define the per-sample GLOO ratio
\begin{equation}\label{eq:lambda_beta}
    \lGLOO(\beta, \theta) := \frac{a_\beta}{b_\beta(\theta)}
    = \frac{J(y_\beta \,\|\, z_\perp^\beta)}{J(z_\beta(\theta) \,\|\, z_\perp^\beta)} \cdot \Bigl[1 + O_p\bigl(\|z_\beta(\theta)-z_\perp^\beta\|_2 + \|y_\beta - z_\perp^\beta\|_2\bigr)\Bigr],
\end{equation}
where the second equality holds whenever $\tilde{y}_\beta \in \X$ ($y_\beta = \nabla\varphi(\tilde{y}_\beta)$). Then along the straight parameter segment $c_\beta(t) := \theta_\perp^{(\beta)} + t(\theta - \theta_\perp^{(\beta)})$ ($t \in [0,1]$), with $c_\beta([0,1])\subseteq\mathcal B\cap\overline V_k$,
\begin{equation}\label{eq:gap_identity}
    \mathrm{LOO}(\beta) - \mathrm{ERM}(\beta)
    = \lGLOO(\beta,\theta) \int_0^1 (1-t)\,\dot{c}_\beta(t)^\top F_\beta\bigl(c_\beta(t)\bigr)\,\dot{c}_\beta(t)\,dt + R_\beta,
\end{equation}
with $R_\beta$ defined in~\eqref{eq:gap_rem}. 

On a bounded chart, $R_\beta=o_p(1)$ if training error vanishes, $\|\II_\beta\|=o_p(1)$, $\Dphi(p_\beta\|z_\perp^\beta)=o_p(1)$, $\varepsilon_{\mathrm{MB}}=o_p(1)$, and $\lGLOO(\beta,\theta)\|\II_\beta\|\|\theta-\theta_\perp^{(\beta)}\|_2^3=o_p(1)$. 
Additionally, whenever all ratios are defined, $N^{-1}\sum_\beta\lGLOO(\beta,\theta)b_\beta(\theta)=N^{-1}\sum_\beta a_\beta$.
\end{theorem}
\begin{proof}
\emph{Proof outline.} Fix $\beta$ with $x_\beta \in U_k$ and abbreviate $z := z_\beta(\theta)$, $p := z_\beta(\hat{\theta}^{(-\beta)})$, $q := z_\perp^\beta = z_\beta(\theta_\perp^{(\beta)})$, and $\tilde{y} := \tilde{y}_\beta$, so $a_\beta = L_{\varphi^*}(q, \tilde{y}) \ge 0$ and $b_\beta(\theta) = \Dphi(z\,\|\,q) > 0$. Our proof proceeds in four transparent steps:
(1) we apply the Fenchel-Young three-point identity to split $\mathrm{LOO}(\beta)$ around the $m$-projection $q$,
(2) we use Lemma~\ref{lem:proj_exist} and Lemma~\ref{lem:mb_local} to show that the tangential cross-term vanishes identically while the normal cross-term is bounded by extrinsic curvature $\|\II_\beta\|$ and the cross-sample coupling bound $\varepsilon_{\mathrm{MB}}$,
(3) we pull $b_\beta(\theta) = \Dphi(z_\beta(\theta)\,\|\,q)$ back to parameter space via an exact second-order integral along $c_\beta(t)$, and
(4) we establish the symmetric Jeffreys equivalence~\eqref{eq:lambda_beta} and the overparameterized interpolation limit.

\medskip\noindent\textbf{Step 1: Exact three-point decomposition of $\mathrm{LOO}(\beta)$ at $z_\perp^\beta$.}
Evaluating the Fenchel-Young three-point identity~\eqref{eq:app_fy_threepoint} at $u = p = z_\beta(\hat{\theta}^{(-\beta)})$ and reference $q = z_\perp^\beta$ gives, with zero approximation error,
\begin{equation}\label{eq:app_loo_split}
    \mathrm{LOO}(\beta) = L_{\varphi^*}(p, \tilde{y})
    = \Dphi(p \,\|\, q) + \underbrace{L_{\varphi^*}(q, \tilde{y})}_{=\,a_\beta} + \bigl\langle \nabla\varphi^*(q) - \tilde{y},\, p - q\bigr\rangle.
\end{equation}
If $S_{-\beta}$ is an affine subspace of $\X^*$ (as in any linear model or canonical GLM), then $p - q \in T_q S_{-\beta}$ and Lemma~\ref{lem:proj_exist} immediately forces the inner product in~\eqref{eq:app_loo_split} to zero. Step~2 bounds this inner product when $S_{-\beta}$ is curved.

\medskip\noindent\textbf{Step 2: Tangential-normal separation via $m$-orthogonality and extrinsic curvature.}
Let $\hat{\theta}^{(-\beta)}_{\mathrm{loc}} \in \overline{V}_k$ denote the chart-localized leave-$\beta$-out parameter, whose prediction at $x_\beta$ differs from $p = z_\beta(\hat{\theta}^{(-\beta)})$ by at most $O_p(\varepsilon_{\mathrm{MB}})$ across non-local charts by Lemma~\ref{lem:mb_local}. Writing $\delta_\theta^{(-\beta)} := \hat{\theta}^{(-\beta)}_{\mathrm{loc}} - \theta_\perp^{(\beta)}$ and expanding $z_\beta(\theta_\perp^{(\beta)} + \delta_\theta^{(-\beta)})$ around $\theta_\perp^{(\beta)}$ via Taylor's theorem with integral remainder under Assumption~\ref{assump:detailed}(A1) and~(A4) splits the chord $z_\beta(\hat{\theta}^{(-\beta)}_{\mathrm{loc}}) - q$ into a tangential vector $v_\parallel \in T_q S_{-\beta}$ plus a normal curvature integral:
\begin{equation}
    z_\beta\bigl(\hat{\theta}^{(-\beta)}_{\mathrm{loc}}\bigr) - q
    = \underbrace{J_\beta\bigl(\theta_\perp^{(\beta)}\bigr)\,\delta_\theta^{(-\beta)}}_{v_\parallel \,\in\, T_q S_{-\beta}}
    + \int_0^1 (1-s)\,\II_\beta\bigl(\theta_\perp^{(\beta)} + s\delta_\theta^{(-\beta)}\bigr)\bigl[\delta_\theta^{(-\beta)}, \delta_\theta^{(-\beta)}\bigr]\,ds.
\end{equation}
By the exact $m$-orthogonality condition~\eqref{eq:app_m_orth} of Lemma~\ref{lem:proj_exist}, the tangential inner product vanishes identically: $\langle \nabla\varphi^*(q) - \tilde{y},\, v_\parallel\rangle = 0$. Applying Cauchy-Schwarz to the remaining normal integral with $\|\nabla\varphi^*(q) - \tilde{y}\|_2 = O_p(1)$ and $\|\int_0^1 (1-s)\II_\beta[\delta_\theta^{(-\beta)},\delta_\theta^{(-\beta)}]\,ds\|_2 \le \frac{1}{2}C_{\II}\|\delta_\theta^{(-\beta)}\|_2^2$ reduces~\eqref{eq:app_loo_split} to
\begin{equation}\label{eq:app_loo_pyth}
    \mathrm{LOO}(\beta) = a_\beta + \Dphi(p \,\|\, q) + O_p\Bigl(\|\II_\beta\|\,\bigl\|\hat{\theta}^{(-\beta)}_{\mathrm{loc}} - \theta_\perp^{(\beta)}\bigr\|_2^2 + \varepsilon_{\mathrm{MB}}\Bigr).
\end{equation}

\medskip\noindent\textbf{Step 3: Pulling $b_\beta(\theta)$ back to parameter space along $c_\beta(t)$.}
Let $\Delta\theta_\beta := \theta - \theta_\perp^{(\beta)}$ so that $c_\beta(t) = \theta_\perp^{(\beta)} + t\Delta\theta_\beta$ has constant velocity $\dot{c}_\beta(t) \equiv \Delta\theta_\beta$ and zero acceleration $\ddot{c}_\beta(t) \equiv 0$, i.e.,$c_\beta(t)$ is a geodesic emanating from $\theta_\perp^{(\beta)}$ in the direction of $\Delta\theta_\beta$. Its image curve on the prediction manifold, $\tilde{c}(t) := z_\beta(c_\beta(t)) \in \X^*$, has first and second derivatives
\begin{equation}
    \dot{\tilde{c}}(t) = J_\beta\bigl(c_\beta(t)\bigr)\,\Delta\theta_\beta, \qquad
    \ddot{\tilde{c}}(t) = \II_\beta\bigl(c_\beta(t)\bigr)[\Delta\theta_\beta, \Delta\theta_\beta].
\end{equation}
Define the scalar transport function $\psi(t) := \Dphi(\tilde{c}(t) \,\|\, q)$ for $t \in [0,1]$, which satisfies $\psi(0) = \Dphi(q\,\|\,q) = 0$ and $\psi(1) = \Dphi(z\,\|\,q) = b_\beta(\theta)$. Differentiating $\psi(t)$ twice via the chain rule yields
\begin{align}
    \psi'(t) &= \bigl\langle \nabla\varphi^*(\tilde{c}(t)) - \nabla\varphi^*(q),\, \dot{\tilde{c}}(t)\bigr\rangle
    \qquad \implies \qquad \psi'(0) = 0, \\
    \psi''(t) &= \dot{\tilde{c}}(t)^\top H_{\varphi^*}\bigl(\tilde{c}(t)\bigr)\,\dot{\tilde{c}}(t)
                 + \bigl\langle \nabla\varphi^*(\tilde{c}(t)) - \nabla\varphi^*(q),\, \ddot{\tilde{c}}(t)\bigr\rangle \nonumber\\
              &= \dot{c}_\beta(t)^\top F_\beta\bigl(c_\beta(t)\bigr)\,\dot{c}_\beta(t)
                 + \bigl\langle \nabla\varphi^*(\tilde{c}(t)) - \nabla\varphi^*(q),\, \II_\beta\bigl(c_\beta(t)\bigr)[\Delta\theta_\beta, \Delta\theta_\beta]\bigr\rangle.
\end{align}
Because $\psi(0) = \psi'(0) = 0$, Taylor's theorem with integral remainder around $t = 0$ gives $b_\beta(\theta) = \psi(1) = \int_0^1 (1-t)\psi''(t)\,dt$:
\begin{equation}\label{eq:app_b_integral}
    b_\beta(\theta) = \int_0^1 (1-t)\,\dot{c}_\beta(t)^\top F_\beta\bigl(c_\beta(t)\bigr)\,\dot{c}_\beta(t)\,dt + \rho_{\beta,\mathrm{ext}}(\theta),
\end{equation}
where Lipschitz continuity $\|\nabla\varphi^*(\tilde{c}(t)) - \nabla\varphi^*(q)\|_2 \le \overline{\kappa}\,t\sup_{s\in[0,1]}\|J_\beta(c_\beta(s))\|_{\mathrm{op}}\|\Delta\theta_\beta\|_2$ under~(A1) and $\int_0^1 (1-t)t\,dt = \frac{1}{6}$ bound the cubic extrinsic remainder by $|\rho_{\beta,\mathrm{ext}}(\theta)| \le \frac{\overline{\kappa}}{6}\|J_\beta\|_\infty\|\II_\beta\|\|\theta - \theta_\perp^{(\beta)}\|_2^3$. Since $b_\beta(\theta) > 0$, writing $a_\beta \equiv \lGLOO(\beta,\theta)\,b_\beta(\theta)$ identically, substituting~\eqref{eq:app_b_integral} into~\eqref{eq:app_loo_pyth}, and subtracting $\mathrm{ERM}(\beta)$ from both sides yields~\eqref{eq:gap_identity} with explicit remainder
\begin{align}\label{eq:gap_rem}
    R_\beta &:= \Dphi(p_\beta \,\|\, z_\perp^\beta) - \mathrm{ERM}(\beta) \nonumber\\
    &\quad + O_p\Bigl(\|\II_\beta\|\bigl(\bigl\|\hat{\theta}^{(-\beta)}_{\mathrm{loc}} - \theta_\perp^{(\beta)}\bigr\|_2^2 + \lGLOO(\beta,\theta)\|\theta - \theta_\perp^{(\beta)}\|_2^3\bigr) + \varepsilon_{\mathrm{MB}}\Bigr).
\end{align}

\medskip\noindent\textbf{Step 4: Jeffreys equivalence and overparameterized interpolation limit.}
Whenever $\tilde{y}_\beta \in \X$ has finite dual $y_\beta = \nabla\varphi(\tilde{y}_\beta) \in \X^*$, expanding $\Dphi(u\,\|\,v)$ and $\Dphi(v\,\|\,u)$ to third order around $v$ on $K_{\mathcal{B}}$ under Assumption~\ref{assump:detailed}(A1) ($\underline{\kappa}\|u-v\|_2^2 \le 2\Dphi(u\,\|\,v)$) gives
\begin{align}
    J(u\,\|\,v) = \Dphi(u\,\|\,v) + \Dphi(v\,\|\,u)
    &= (u - v)^\top H_{\varphi^*}(v)(u - v) + O\bigl(\|u - v\|_2^3\bigr) \nonumber\\
    &= 2\Dphi(u\,\|\,v)\bigl[1 + O(\|u - v\|_2)\bigr].
\end{align}
Dividing $J(y_\beta\,\|\,z_\perp^\beta) = 2 a_\beta[1 + O(\|y_\beta - z_\perp^\beta\|_2)]$ by $J(z_\beta(\theta)\,\|\,z_\perp^\beta) = 2 b_\beta(\theta)[1 + O(\|z_\beta(\theta) - z_\perp^\beta\|_2)]$ yields~\eqref{eq:lambda_beta}. The identity $\lGLOO(\beta,\theta)b_\beta(\theta)=a_\beta$ holds by definition. Under the stated limiting conditions, including control of the ratio-weighted curvature term, every term in~\eqref{eq:gap_rem} vanishes in probability.
\end{proof}

Before moving on, let us shortly note that under the limiting conditions of Theorem~\ref{thm:gap}, $R_\beta=o_p(1)$ means that the remainder in~\eqref{eq:gap_rem} converges to zero in probability as the number of training observations $N\to\infty$. Specifically, vanishing training error, $\mathrm{ERM}(\beta)=o_p(1)$, and projection concentration, $\Dphi(p_\beta\|z_\perp^\beta)=o_p(1)$, make the first line of~\eqref{eq:gap_rem} vanish. The quadratic and $\lGLOO$-weighted cubic curvature terms in its second line arise from~\eqref{eq:app_loo_pyth} and~\eqref{eq:app_b_integral}, respectively, and vanish under the theorem's stated curvature conditions. The remaining localization contribution vanishes with $\varepsilon_{\mathrm{MB}}=o_p(1)$. Moreover, the corresponding prediction-shift bound is given in~\eqref{eq:mb_bound}. Consequently, the Fisher-transport expression in~\eqref{eq:gap_identity} recovers the per-sample LOO gap with vanishing absolute error.

For risk estimation, suppose the averaged remainder satisfies $N^{-1}\sum_\beta R_\beta=o_p(1)$, as ensured by $\max_{\beta\le N}|R_\beta|=o_p(1)$. Combining~\eqref{eq:gap_identity} with~\eqref{eq:loocv_decomp}, training risk plus the averaged GLOO Fisher-transport correction then differs from LOO risk by $o_p(1)$. Thus this geometric risk estimate shares LOO's probability limit and inherits its consistency whenever LOO is consistent.

\subsubsection{From a Per-Sample Identity to an Active Proximal Regularizer.}
For each observation, $\lGLOO(\beta,\theta)b_\beta(\theta)\equiv a_\beta$ has zero gradient with respect to $\theta$: changes in the coefficient cancel changes in the energy. To obtain a penalty that affects the parameter update, we first compute $\blGLOO(\theta_t):=N^{-1}\sum_\alpha\lGLOO(\alpha,\theta_t)$, the mean of the per-observation GLOO ratios. We use this same coefficient for every observation. During the update, only $\theta$ varies: the coefficient, the dataset-averaged Fisher matrix $\bar F=F_N(\theta_t)$, and the projection anchors remain fixed. We approximate each transport energy $b_\beta(\theta)$ by $\frac12\|\theta-\theta_\perp^{(\beta)}\|_{\bar F}^2$, with curvature and common-metric approximation errors controlled in~\eqref{eq:app_b_integral} and~\eqref{eq:common_metric_bound}.

Differentiation then acts only on the quadratic energy, giving the penalty in~\eqref{eq:prox_obj} the gradient $\blGLOO(\theta_t)\bar F(\theta-\bar\theta_\perp)$, where $\bar\theta_\perp$ is the mean anchor. For squared-error regression, this metric is proportional to the data term of the Gauss-Newton matrix used for linear unlearning by \citet{Hansen_1996}. Figure~1 therein shows close agreement between approximate and explicitly refitted LOO errors on the sunspot benchmark.

Averaging these quadratic penalties gives a penalty centered at the mean projection anchor, plus a constant independent of the parameters~\eqref{eq:steiner_main}.

\begin{theorem}[Quadratic Surrogate with an Averaged Coefficient]\label{thm:proximal}
Fix anchors $\{\theta_\perp^{(\beta)}\}_{\beta=1}^N$, an iterate with $b_\beta(\theta_t)>0$ for all $\beta$, a finite mean coefficient $\blGLOO(\theta_t)\ge0$ held fixed during the parameter update, and $\bar F:=F_N(\theta_t)\succeq0$. Set $Q_{\beta,t}(\theta):=\frac12\|\theta-\theta_\perp^{(\beta)}\|_{\bar F}^2$. Adding $\blGLOO(\theta_t)$ times the mean of $Q_{\beta,t}$ to $\hat L_N$ gives an objective that differs by a constant independent of $\theta$ from
\begin{equation}\label{eq:prox_obj}
    \hat{\mathcal{L}}_{\mathrm{sur}}(\theta, \theta_t) := \hat{L}_N(\theta) + \frac{\blGLOO(\theta_t)}{2} \bigl\|\theta - \bar{\theta}_\perp(\theta_t)\bigr\|_{\bar{F}}^2,
\end{equation}
where $\bar\theta_\perp:=N^{-1}\sum_\beta\theta_\perp^{(\beta)}$. The two objectives share minimizers. The penalty is convex, and strictly convex on the active metric subspace if $\blGLOO(\theta_t)>0$. The full objective is convex when $\hat L_N$ is convex. If $\bar F^{1/2}\bar\theta_\perp=0$, the penalty reduces to $\frac12\blGLOO(\theta_t)\|\bar F^{1/2}\theta\|_2^2$ (weight decay in average Fisher metric).
\end{theorem}
\begin{proof}
Averaging quadratic penalties uses a standard $\ell_2$-norm identity. We derive the GLOO-specific estimates holding coefficients fixed, approximating the Fisher metric, and replacing individual ratios by their mean.

\medskip\noindent\textbf{Step 1: Changes in GLOO ratios across one update.}
For this additional stability estimate, keep the anchors fixed and let $\theta_t,\theta_{t+1}\in\mathcal B$ satisfy $\theta_{t+1}-\theta_t=-\eta_t\vec g_t$. Under Assumption~\ref{assump:detailed}(A1), the energies $b_\alpha$ are Lipschitz with
\begin{equation}
    L_b := \max_{1\le\alpha\le N}\sup_{\theta \in \mathcal{B}}\bigl\|J_\alpha(\theta)^\top\bigl(\nabla\varphi^*(z_\alpha(\theta)) - \nabla\varphi^*(z_\perp^\alpha)\bigr)\bigr\|_2 < \infty.
\end{equation}
Hence $|\Delta b_\alpha|:=|b_\alpha(\theta_{t+1})-b_\alpha(\theta_t)|\le L_b\eta_t\|\vec g_t\|_2$. If $L_b\eta_t\|\vec g_t\|_2=o(\min_\alpha b_\alpha(\theta_t))$, then uniformly over $\alpha$,
\begin{equation}
    \lGLOO(\alpha,\theta_{t+1})
    = \frac{a_\alpha}{b_\alpha(\theta_t) + \Delta b_\alpha}
    = \lGLOO(\alpha,\theta_t)\left(1 + \frac{\Delta b_\alpha}{b_\alpha(\theta_t)}\right)^{-1}
    = \lGLOO(\alpha,\theta_t)\bigl(1 + o(1)\bigr).
\end{equation}

\medskip\noindent\textbf{Step 2: Fisher approximation and coefficient averaging.}
For $c_\beta(s)=\theta_\perp^{(\beta)}+s(\theta-\theta_\perp^{(\beta)})$, put $e_\beta:=\sup_{s\in[0,1]}\|F_\beta(c_\beta(s))-\bar F\|_{\mathrm{op}}$. The Fisher path integral satisfies
\begin{equation}\label{eq:common_metric_bound}
 \left|\int_0^1(1-s)\dot c_\beta(s)^\top F_\beta(c_\beta(s))\dot c_\beta(s)\,ds-Q_{\beta,t}(\theta)\right|
 \le\frac{e_\beta}{2}\|\theta-\theta_\perp^{(\beta)}\|_2^2.
\end{equation}
For aggregation, apply the Bregman centroid identity in the proof of \citet[Proposition~1]{JMLR:v6:banerjee05b} to the transformed anchors $\bar F^{1/2}\theta_\perp^{(\beta)}$ and squared Euclidean divergence. This gives, including when $\bar F$ is singular,
\begin{equation}\label{eq:steiner_main}
    \frac{1}{2N}\sum_{\beta=1}^N\bigl\|\theta-\theta_\perp^{(\beta)}\bigr\|_{\bar F}^2
    =\frac12\|\theta-\bar\theta_\perp\|_{\bar F}^2
    +\underbrace{\frac{1}{2N}\sum_{\beta=1}^N\bigl\|\theta_\perp^{(\beta)}-\bar\theta_\perp\bigr\|_{\bar F}^2}_{\text{independent of }\theta}.
\end{equation}
Multiplying by $\blGLOO(\theta_t)$ gives~\eqref{eq:prox_obj} up to a constant. The penalty Hessian $\blGLOO(\theta_t)\bar F\succeq0$ is positive definite on $\operatorname{range}(\bar F)$ when the rate is positive; adding a convex empirical loss preserves convexity.

Replacing the individual GLOO ratios by their mean has a separate effect. With $\bar b(\theta):=N^{-1}\sum_\beta b_\beta(\theta)$ and covariance normalized by $1/N$, wherever all $b_\beta(\theta)>0$,
\[
 \frac1N\sum_\beta a_\beta-\blGLOO(\theta_t)\bar b(\theta)
 =\mathrm{Cov}_\beta\!\left(\lGLOO(\beta,\theta),b_\beta(\theta)\right)
  +\left[\blGLOO(\theta)-\blGLOO(\theta_t)\right]\bar b(\theta).
\]
At $\theta=\theta_t$, only the covariance remains; it can have either sign.

\medskip\noindent\textbf{Step 3: Origin centering.}
The condition $\bar F^{1/2}\bar\theta_\perp=0$ gives $\|\theta-\bar\theta_\perp\|_{\bar F}^2=\|\theta\|_{\bar F}^2$ directly.
\end{proof}

As a follow up on Theorem~\ref{thm:proximal}, we note that for fixed $\bar F\succeq0$, $\blGLOO\ge0$, and $\eta_t>0$, the Euclidean proximal subproblem for this quadratic penalty is strongly convex and has solution $\theta_+=\bar\theta_\perp+(I+\eta_t\blGLOO\bar F)^{-1}(\tilde\theta-\bar\theta_\perp)$. Its eigen spaces shrinkage factors lie in $(0,1]$. 
After choosing the origin and making the isotropic trace approximation $\bar F_l\approx\tau_l I_{p_l}$ (SGD) or $D_l^{-1}\bar F_l\approx(\tau_l/\bar d_l)I_{p_l}$ (in case of AdamW, see Section~\ref{sec:adamw}), the scalar quadratic penalty has proximal operator \citep{Rockafellar_1976,Parikh_2014}
\begin{align}\label{eq:prox_contract}
    w_{t+1} &= \argmin_{w \in \R^{p_l}}\left\{\frac{1}{2\eta_t}\|w - \tilde{w}_{t+1}\|_2^2 + \frac{\lWDl}{2}\|w\|_2^2\right\} \nonumber\\
    &= \frac{1}{1 + \eta_t\lWDl}\,\tilde{w}_{t+1}
    = \left(1 - \eta_t\,\frac{\lWDl}{1 + \eta_t\lWDl}\right)\tilde{w}_{t+1}.
\end{align}
The penalty's proximal map has shrinkage factor in $(0,1]$, strictly below one when $\eta_t\lWDl>0$, and effective decay $\lWDl^{\mathrm{prox}}:=\lWDl/(1+\eta_t\lWDl)$. 

In summary, under such isotropic approximations, the proximal map of the quadratic penalty with the averaged GLOO coefficient is equivalent to a weight-decay step with effective decay $\lWDl^{\mathrm{prox}}$.

\paragraph{Centering the penalty at the mean.}
Each observation contributes its quadratic distance to its projection anchor, multiplied by the same GLOO coefficient. Averaging these penalties pulls the parameters toward the average anchor $\bar\theta_\perp$~\eqref{eq:steiner_main}. Weight decay instead pulls them toward zero. This is a separate choice of center: these two penalties agree when $\bar F^{1/2}\bar\theta_\perp=0$. Otherwise, their minimizers can differ. We leave exploring this direction for future work. 

Both lemmas concern the objective in Theorem~\ref{thm:proximal}, with the averaged GLOO coefficient and mean projection anchor $\bar\theta_\perp$. Lemma~\ref{lem:shared_risk_consistency} controls its difference from LOO risk after restoring the constant from completing the square, while Lemma~\ref{lem:shared_minimizer_consistency} controls its minimizer's displacement from the empirical minimizer. Proofs are given in Appendices~\ref{app:shared_risk_proof} and~\ref{app:shared_minimizer_proof}, respectively.

\begin{lemma}[LOO Consistency with an Averaged Coefficient]\label{lem:shared_risk_consistency}
At an iterate $\theta_t$ where the GLOO coefficients are computed, suppose Theorem~\ref{thm:gap} applies to each observation. Form the surrogate~\eqref{eq:prox_obj} by applying Theorem~\ref{thm:proximal} once to all $N$ leave-one-out quadratic penalties. Write $\lambda_\beta:=\lGLOO(\beta,\theta_t)$, $\Lambda_t:=N^{-1}\sum_\beta\lambda_\beta$, and let $I_\beta$ denote the Fisher integral in~\eqref{eq:gap_identity} at $\theta_t$. Bars denote sample averages and $s_v^2:=N^{-1}\sum_\beta(v_\beta-\bar v)^2$. With $e_\beta$ evaluated at $\theta_t$ as in~\eqref{eq:common_metric_bound}, set
\[
 D_t:=\frac1{2N}\sum_\beta e_\beta\|\theta_t-\theta_\perp^{(\beta)}\|_2^2,
 \qquad
 C_t:=\frac{\Lambda_t}{2N}\sum_\beta
       \|\theta_\perp^{(\beta)}-\bar\theta_\perp\|_{\bar F}^2.
\]
Assume, as $N\to\infty$,
\[
 \hat L_N(\theta_t)-\hat L_N(\hat\theta)=o_p(1),\qquad
 \bar R=o_p(1),\qquad
 s_\lambda s_I+\Lambda_t D_t=o_p(1).
\]
Then
\begin{equation}\label{eq:shared_risk_consistency}
 \hat{\mathcal L}_{\mathrm{sur}}(\theta_t,\theta_t)+C_t-\LOOCV=o_p(1).
\end{equation}
Thus the constant-restored surrogate inherits LOO risk consistency whenever LOO is consistent.
\end{lemma}

With the averaged coefficient, Fisher matrix, and anchors fixed, completing the square gives the exact identity
\[
 \hat L_N(\theta)+\frac{\Lambda_t}{N}\sum_\beta Q_{\beta,t}(\theta)
 =\hat{\mathcal L}_{\mathrm{sur}}(\theta,\theta_t)+C_t.
\]
Thus expressing the penalty around $\bar\theta_\perp$ introduces no approximation and preserves every minimizer. Lemma~\ref{lem:shared_risk_consistency} justifies the changes made before this exact rewriting: replacing the observation-specific coefficients by their average and the Fisher path energies by quadratic penalties. Its error bound (derived exactly in the proof in Appendix~\ref{app:shared_risk_proof}) also includes optimization error and the geometric remainder. Vanishing training risk ensures the optimization condition, since $0\le\hat L_N(\theta_t)-\hat L_N(\hat\theta)\le\hat L_N(\theta_t)$. Appendix~\ref{app:shared_risk_proof} also gives weaker sufficient covariance conditions.

\begin{lemma}[Consistency of Consensus-Centered Minimizers]\label{lem:shared_minimizer_consistency}
On the convex ball $\mathcal B$, suppose $\hat L_N$ has a stationary minimizer $\hat\theta$ and
$m_N I\preceq\nabla^2\hat L_N(\theta)\preceq L_N I$ for all $\theta\in\mathcal B$, with $0<m_N\le L_N<\infty$. Fix $\bar\theta_\perp\in\mathcal B$, $\bar F\succeq0$, and any finite coefficient $\Lambda_t\ge0$. For the minimizer $\theta_N^{\mathrm{sur}}$ of~\eqref{eq:prox_obj} over $\mathcal B$,
\begin{equation}\label{eq:shared_minimizer_bound}
 \|\theta_N^{\mathrm{sur}}-\hat\theta\|_2
 \le \sqrt{\frac{L_N}{m_N}}\,
       \|\bar\theta_\perp-\hat\theta\|_2.
\end{equation}
If $L_N/m_N=O_p(1)$ and $\bar\theta_\perp-\hat\theta=o_p(1)$, then $\theta_N^{\mathrm{sur}}-\hat\theta=o_p(1)$. Hence a consistent empirical minimizer yields a consistent surrogate minimizer.
\end{lemma}

\begin{figure}[!htbp]
\centering
\includegraphics[width=0.92\textwidth]{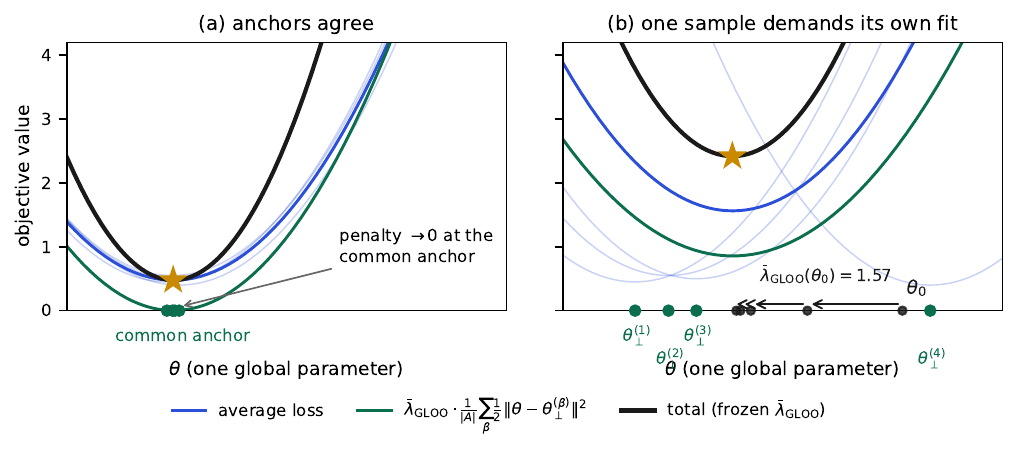}
\caption{Consensus-anchor averaging and proximal pull-back in Theorem~\ref{thm:proximal} for a four-sample 1D model. Thin blue parabolas show per-sample losses $a_\beta + \|\theta - \theta_\perp^{(\beta)}\|^2$ anchored at $\theta_\perp^{(\beta)}$ (green dots), while bold curves show average training loss (blue), frozen-rate GLOO penalty (green), and total surrogate~\eqref{eq:prox_obj} (black, minimizer marked by gold star). \textbf{(a)} Agreeing anchors allow unpenalized simultaneous fit at $\bar{\theta}_\perp$. \textbf{(b)} Overfitting outlier sample~$4$ at $\theta_0$ inflates $\blGLOO(\theta_0)$, pulling successive proximal iterates back to the consensus.}
\label{fig:prop19-averaging}
\end{figure}

\paragraph{Adapting the penalty during training.}
Efficient closed form of the averaged GLOO coefficient $\blGLOO(\theta_t)$ enables its periodic recomputing from the current training predictions and keeping these fixed during each parameter update. Figure~\ref{fig:prop19-averaging} demonstrates this procedure on toy model. Panel (a) shows zero penalty at coincident anchors. In~(b), $b_4(\theta_0)\to0$ with fixed $a_4>0$ increases the coefficient and strengthens the pull toward the mean anchor. At a stationary point of~\eqref{eq:prox_obj}, $\nabla_\theta\hat L_N(\theta)=-\blGLOO(\theta_t)\bar F(\theta-\bar\theta_\perp)$: the training-loss gradient balances this regularization pull.

For $\bar F\succ0$, inverse-Fisher preconditioning cancels $\bar F$ in the penalty gradient. Corollary~\ref{cor:ngd_kfac} in Appendix~\ref{app:impl_kfac} gives the corresponding natural-gradient and K-FAC updates \citep{Amari_1998,martens2015optimizing}.

The surrogate uses the averaged GLOO coefficient across observations. In the next section, we evaluate the signal and noise jointly over the full design, connecting geometric regularization to an explicit Fisher-whitened GCV optimum.

\subsection{Unifying Under- and Over-Parameterized Regimes (\texorpdfstring{$d < N$}{d < N} vs.\ \texorpdfstring{$d \ge N$}{d >= N}): Influence Expansion and Whitened GCV}\label{sec:glm}

\subsubsection*{Conceptual Overview}
For linear models and frozen iteratively reweighted least-squares (IRLS) working problems, the full-design residual energy $a$ and fitted-projection energy $b$ give the reparameterization-invariant ratio $\lGLOO=a/b$ (Corollary~\ref{cor:glm_gloo}). Here, ``frozen'' means holding the IRLS weights and working response fixed while varying the model parameters or regularization strength. Under the positivity condition in Theorem~\ref{thm:gcv}, the exact Fisher-whitened GCV optimum satisfies $\lambda_{\mathrm{GCV}}^*=(d/N)\lGLOO+O(N^{-2})$ as $N\to\infty$ with fixed $d$ and bounded $a/b$.

When the fitted subspace fills the observation space ($d=N$), the unregularized GCV denominator vanishes and the small-leverage expansion no longer applies \citep{Zhang_2021,Hastie_2022}. We show that the bounded prefactor $\min(d/N,1)$ continues the leading-order GLOO rule, retaining the geometric remainder conditions of Theorem~\ref{thm:gap}.

\subsubsection*{Case-Deletion Influence Expansion and Closed-Form Whitened GCV}

To connect GLOO with standard LOO theory, we expand the loss-gradient equation around the full-data fit and use the resulting parameter shift to expand the held-out loss. Both Taylor expansions are exact for quadratic losses. This builds on established first-order M-estimator expansions of $\LOOCV$ \citep{Akaike_1974,Stone_1977,Konishi_1996,pmlr-v89-giordano19a} and one-step Sherman-Morrison-Woodbury case-deletion updates \citep{allen1974press,pregibon1981logistic,Hansen_1996,Rad_2020}. Proposition~\ref{prop:if_opt} gives the second-order correction for fixed-dimensional quadratic losses, including squared-error linear models and iterative reweighted least squares (IRLS) working problems, with the positive $\frac32$ leverage-curvature coefficient. For nonquadratic GLM losses, third derivatives also contribute at order $O_p(N^{-2})$ in the Newton case-deletion expansion.

\begin{proposition}[Quadratic Case-Deletion Expansion]\label{prop:if_opt}
\textnormal{(Restatement of \citealp{Stone_1977,pregibon1981logistic,Konishi_1996,Rad_2020}.)} Let $p$ be fixed and let each per-sample loss be quadratic in $\theta$, with constant positive-semidefinite Hessian $F_i=\tilde J_i^\top\tilde J_i$ and score $s_i=\tilde J_i^\top\tilde r_i$. Assume the curvature stability, moment, and small-leverage conditions in Assumption~\ref{assump:detailed}. Let $G_{\beta\beta}:=G_N(x_\beta,x_\beta,\hat\theta)$ and suppose $\|G_{\beta\beta}\|_{\mathrm{op}}<1$. Then the exact case-deletion parameter shift is
\begin{equation}\label{eq:woodbury_shift_main}
    \hat{\theta}^{(-\beta)} - \hat{\theta}
    = \frac{1}{N} F_N^{-1}\tilde{J}_\beta^\top (I_m - G_{\beta\beta})^{-1}\tilde{r}_\beta.
\end{equation}
The corresponding quadratic-loss LOO excess risk satisfies
\begin{equation}\label{eq:opt_curv}
    \LOOCV - \hat{L}_N(\hat{\theta}) = \Opt + \Curv + o_p(N^{-2}),
\end{equation}
where
\begin{align}
    \Opt &:= \frac{1}{N^2}\sum_{\beta=1}^N s_\beta(\hat{\theta})^\top F_N^{-1} s_\beta(\hat{\theta}) \ge 0, \\
    \Curv &:= \frac{3}{2N^3}\sum_{\beta=1}^N s_\beta(\hat{\theta})^\top F_N^{-1} F_\beta F_N^{-1} s_\beta(\hat{\theta}) \ge 0
\end{align}
are respectively $O_p(N^{-1})$ and $O_p(N^{-2})$. Both vanish if the scores vanish while the inverse factors remain bounded.
\end{proposition}
\begin{proof}[Sketch]
Write $\delta\theta^{(-\beta)}:=\hat\theta^{(-\beta)}-\hat\theta$. Because the losses are quadratic, their score equations are affine and case deletion gives exactly
$[NF_N-F_\beta]\delta\theta^{(-\beta)}=s_\beta(\hat\theta)$.
The rank-$m$ Sherman-Morrison-Woodbury identity \citep{Henderson_1981,Rad_2020}, followed by expansion of $(I_m-G_{\beta\beta})^{-1}$ for small leverage, gives
\begin{align}\label{eq:app_if_shift}
    \delta\theta^{(-\beta)}
    &= \frac{1}{N}\Bigl(F_N^{-1} + \frac{1}{N}F_N^{-1}\tilde{J}_\beta^\top(I_m-G_{\beta\beta})^{-1}\tilde{J}_\beta F_N^{-1}\Bigr)\tilde{J}_\beta^\top\tilde{r}_\beta \nonumber\\
    &= \frac{1}{N}F_N^{-1}\tilde{J}_\beta^\top(I_m-G_{\beta\beta})^{-1}\tilde{r}_\beta \nonumber\\
    &= \frac{1}{N}F_N^{-1}s_\beta+\frac{1}{N^2}F_N^{-1}F_\beta F_N^{-1}s_\beta
       +O_p\!\left(N^{-1}h_{\beta\beta}^2\|s_\beta\|_2\right).
\end{align}
The exact quadratic loss difference is
$l_\beta(\hat\theta^{(-\beta)})-l_\beta(\hat\theta)=s_\beta^\top\delta\theta^{(-\beta)}+\frac12(\delta\theta^{(-\beta)})^\top F_\beta\delta\theta^{(-\beta)}$.
The linear term supplies coefficients $1$ at order $N^{-1}$ and $1$ at order $N^{-2}$ and the quadratic term contributes a further $\frac12$ at order $N^{-2}$. Averaging therefore gives~\eqref{eq:opt_curv}. With fixed $p$, bounded inverse curvature, and the moment bounds in Assumption~\ref{assump:detailed}, the averaged omitted terms are $O_p(N^{-3})=o_p(N^{-2})$. This generalizes the scalar PRESS expansion $\frac12[(1-h_\beta)^{-2}-1]e_\beta^2=h_\beta e_\beta^2+\frac32h_\beta^2e_\beta^2+O(h_\beta^3e_\beta^2)$ \citep{allen1974press}. For nonquadratic losses, the affine score identity is replaced by a Taylor expansion with an additional second-order shift.
\end{proof}
Let's note, that the terms $\Opt$ and $\Curv$ represent score optimism and leverage curvature in the stated small-leverage, nonsingular regime.

We next specialize single-model GLOO to canonical generalized linear models (GLMs) with design matrix $X \in \R^{N\times d}$ ($\rank(X) = d$), diagonal IRLS Fisher weight matrix $W := \mathrm{diag}(\omega_1,\dots,\omega_N) \succ 0$ at natural predictor $\hat{\eta} = X\hat{\theta}$, and working response $\tilde{Y} \in \R^N$ \citep{McCullagh_1989,Hastie_2009}.

\begin{corollary}[Closed-Form GLM Projector Ratio]\label{cor:glm_gloo}
For $W$-orthogonal projectors $P_{W,X} := X(X^\top W X)^{-1}X^\top W$ and $P_{W,X}^\perp := I_N - P_{W,X}$, define in the $W$-norm ($\|u\|_W^2 := u^\top W u$):
\begin{equation}\label{eq:glm_ratio}
    a := \|P_{W,X}^\perp \tilde{Y}\|_W^2, \qquad
    b := \|P_{W,X} \tilde{Y}\|_W^2, \qquad
    \lGLOO := \frac{a}{b},
\end{equation}
where we use the endpoint conventions $\lGLOO=+\infty$ if $b=0<a$ and $\lGLOO=0$ if $a=0<b$; the degenerate $a=b=0$ case supplies no identified ratio. Then $a$, $b$, and $\lGLOO$ are strictly invariant under any full-row-rank linear reparameterization $X \mapsto X R$ ($R \in \R^{d \times k}$, $R R^\dagger = I_d$, including Fisher whitening $R = F_N^{-1/2}$ with $F_N = \frac{1}{N}X^\top W X$). For a redundant transformed design, its projector uses the Moore-Penrose inverse.
\end{corollary}
\begin{proof}
Because $R R^\dagger = I_d$, $\tilde{X} := W^{1/2}X$ and $\tilde{X}R$ span the exact same column space $\ImOp(\tilde{X}R) = \ImOp(\tilde{X}) \subset \R^N$, so their Euclidean orthogonal projectors coincide ($P_{\tilde{X}R} = P_{\tilde{X}}$), leaving $P_{W,XR} = W^{-1/2}P_{\tilde{X}R}W^{1/2} = P_{W,X}$, $a$, $b$, and $\lGLOO$ invariant.
\end{proof}

\paragraph{Fisher ridge and the regularization center.}
Holding the IRLS weights $W$ and working response $\tilde Y$ fixed makes the working loss quadratic, with constant Fisher matrix $F_N=\frac1N X^\top W X$. Choosing the origin as regularization center gives Fisher ridge $\hat L_N(\theta)+\frac\lambda2\|\theta\|_{F_N}^2$, as discussed earlier. The consensus-centered form agrees with this choice when $F_N^{1/2}\bar\theta_\perp=0$. We assume this choice throughout the rest of the section.

General cross validation (GCV) for ridge regression requires numerical search \citep{Golub_1979,Kent_2000}. Fisher whitening makes the fixed quadratic working criterion analytically tractable, yielding an exact optimum related to the plug-in Wiener-Kolmogorov shrinkage. For GLMs, the following theorem holds with the IRLS weights and working response frozen.

\begin{theorem}[Whitened GCV Equivalence]\label{thm:gcv}
For $1\le d<N$, fix $W\succ0$ and $\tilde Y$, and let $\hat L_N^{\mathrm{quad}}(\theta):=\frac1{2N}\|W^{1/2}(X\theta-\tilde Y)\|_2^2$. Define $\tilde X:=W^{1/2}X(X^\top W X)^{-1/2}$, so $\tilde X^\top\tilde X=I_d$, and parameterize $\hat L_N^{\mathrm{quad}}(\theta)+\frac\lambda2\|\theta\|_{F_N}^2$ with response $\tilde y:=W^{1/2}\tilde Y$. Put $a=\|P_{\tilde X}^\perp\tilde y\|_2^2$, $b=\|P_{\tilde X}\tilde y\|_2^2$, $q=d/N$, and $r=a/b$ when $b>0$. Whenever $b(N-d)>da$ and $a>0$, the GCV criterion \citep{Craven_1978,Golub_1979}
\begin{equation}\label{eq:gcv_obj_main}
    \mathrm{GCV}(\lambda) = \frac{N\bigl[a + (\frac{\lambda}{1+\lambda})^2 b\bigr]}{\bigl(N - \frac{d}{1+\lambda}\bigr)^2}
\end{equation}
possesses a unique finite global minimizer on $[0,\infty)$, given by
\begin{equation}\label{eq:gcv_closed}
 \lambda_{\mathrm{GCV}}^*=\frac{da}{b(N-d)-da}
 =\frac{qr}{1-q(1+r)}
 =qr+\frac{q^2r(1+r)}{1-q(1+r)}.
\end{equation}
As the sample size $N\to\infty$ with model dimension $d$ fixed and $r=a/b$ bounded, $\lambda_{\mathrm{GCV}}^*=\frac dN\lGLOO+O(N^{-2})$. For $r=O_p(1)$, the remainder is $O_p(N^{-2})$.
\end{theorem}
\begin{proof}
\emph{Proof outline.} We first express the ridge hat matrix $S_\lambda$ in the orthonormal basis $\tilde{X}$ to obtain~\eqref{eq:gcv_obj_main}, reparameterize $\lambda \in [0,\infty)$ onto the bounded interval $u = \frac{\lambda}{1+\lambda} \in [0,1)$ where the GCV derivative simplifies to a linear numerator, and finally match the resulting global minimizer to the shrinkage optimum.

\medskip\noindent\textbf{Step 1: Exact whitened GCV objective.}
Setting $\beta:=\sqrt N F_N^{1/2}\theta=(X^\top W X)^{1/2}\theta$ gives $\tilde X\beta=W^{1/2}X\theta$ and $\|\beta\|_2^2=N\|\theta\|_{F_N}^2$. Thus minimizing $\frac12\|\tilde X\beta-\tilde y\|_2^2+\frac\lambda2\|\beta\|_2^2$ is exactly equivalent to minimizing $N[\hat L_N^{\mathrm{quad}}(\theta)+\frac\lambda2\|\theta\|_{F_N}^2]$ with the same $\lambda$. Because $\tilde{X}^\top \tilde{X} = I_d$, the orthogonal projectors $P_{\tilde{X}} := \tilde{X}\tilde{X}^\top$ and $P_{\tilde{X}}^\perp := I_N - P_{\tilde{X}}$ have ranks $d$ and $N - d$, and for every $\lambda \ge 0$ the ridge smoother matrix simplifies to
\begin{equation}
    S_\lambda := \tilde{X}\bigl(\tilde{X}^\top\tilde{X} + \lambda I_d\bigr)^{-1}\tilde{X}^\top = \frac{1}{1+\lambda}\,P_{\tilde{X}}.
\end{equation}
Consequently, $I_N - S_\lambda = P_{\tilde{X}}^\perp + \frac{\lambda}{1+\lambda}P_{\tilde{X}}$ has trace $\tr(I_N - S_\lambda) = N - \frac{d}{1+\lambda}$, and Pythagorean orthogonality $P_{\tilde{X}}^\perp P_{\tilde{X}} = 0$ gives $\|(I_N - S_\lambda)\tilde{y}\|_2^2 = \|P_{\tilde{X}}^\perp\tilde{y}\|_2^2 + (\frac{\lambda}{1+\lambda})^2\|P_{\tilde{X}}\tilde{y}\|_2^2 = a + (\frac{\lambda}{1+\lambda})^2 b$, establishing~\eqref{eq:gcv_obj_main}.

\medskip\noindent\textbf{Step 2: Global minimization via bounded shrinkage coordinates.}
Introduce the strictly increasing transformation $u := \frac{\lambda}{1+\lambda} : [0, \infty) \to [0, 1)$ with inverse $\lambda = \frac{u}{1-u}$ ($1 - u = \frac{1}{1+\lambda}$). In terms of $u$,~\eqref{eq:gcv_obj_main} becomes the smooth rational function
\begin{equation}
    \mathrm{GCV}(u) = \frac{N(a + u^2 b)}{(N - d + d\,u)^2}, \qquad u \in [0, 1).
\end{equation}
Since $N - d \ge 1$ and $u \ge 0$, the denominator $(N - d + d\,u)^2 \ge (N - d)^2 > 0$ is strictly positive on $[0,1]$. Differentiating with respect to $u$ via the quotient rule cancels the quadratic $-2 d u^2 b$ and $+2 d u^2 b$ terms identically:
\begin{align}
    \frac{d}{du}\mathrm{GCV}(u)
    &= \frac{N\bigl[2 u b (N - d + d\,u) - 2 d (a + u^2 b)\bigr]}{(N - d + d\,u)^3} \nonumber\\
    &= \frac{2N\bigl[u\,b(N-d) - d\,a\bigr]}{(N - d + d\,u)^3}.
\end{align}
Because $2N/(N - d + d\,u)^3 > 0$ everywhere on $[0,1]$, the sign of $\mathrm{GCV}'(u)$ is determined solely by the affine function $u\,b(N-d) - d\,a$ \citep{Kent_2000}. When $b(N-d) > d\,a$ (with $a > 0$), $u^* := \frac{d\,a}{b(N-d)}$ lies strictly inside $(0,1)$, with $\mathrm{GCV}'(u) < 0$ on $[0, u^*)$ and $\mathrm{GCV}'(u) > 0$ on $(u^*, 1)$. Thus $u^*$ is the unique global minimizer on $[0,1)$, and inverting $\lambda_{\mathrm{GCV}}^* = \frac{u^*}{1 - u^*}$ yields~\eqref{eq:gcv_closed}:
\begin{equation}
 \lambda_{\mathrm{GCV}}^*-\frac dN\lGLOO
 =\frac{(d/N)^2(a/b)(1+a/b)}{1-(d/N)(1+a/b)}
 =O(N^{-2})\quad\text{for fixed $d$ and bounded $a/b$.}
\end{equation}
With $d$ fixed and $N\to\infty$, $q=d/N\to0$ and bounded $r$ makes the denominator tend to one. This proves the $O(N^{-2})$ approximation. For completeness, if $a>0$ and $b(N-d)\le da$, the criterion decreases to its infimum $(a+b)/N$ as $\lambda\to\infty$. If $a=0<b$, its minimum occurs at $\lambda=0$; if $a=b=0$, every $\lambda$ is optimal.

\medskip\noindent\textbf{Step 3: Exact coincidence.}
Under the linear model $\tilde{y} = \tilde{X}\beta^* + \varepsilon$ with $\E[\varepsilon] = 0$ and $\mathrm{Cov}(\varepsilon) = \sigma^2 I_N$, the OLS projection $\hat{\beta}_{\mathrm{OLS}} = \tilde{X}^\top\tilde{y}$ satisfies $\E[b] = \|\beta^*\|_2^2 + d\sigma^2$ and $\E[a] = (N-d)\sigma^2$. Any scalar ridge estimator $\hat{\beta}_\lambda = (1 - u)\hat{\beta}_{\mathrm{OLS}}$ has exact parameter mean-squared error $\E\|(1-u)\hat{\beta}_{\mathrm{OLS}} - \beta^*\|_2^2 = u^2\|\beta^*\|_2^2 + (1-u)^2 d\sigma^2$, which is minimized at $u_{\mathrm{WK}}^* = \frac{d\sigma^2}{\|\beta^*\|_2^2 + d\sigma^2}$, that is $\lambda_{\mathrm{WK}}^* = \frac{d\sigma^2}{\|\beta^*\|_2^2}$ \citep{Golub_1979,Liang_2008}. Substituting the unbiased variance and signal estimators $\hat{\sigma}^2 = \frac{a}{N-d}$ and $\widehat{\|\beta^*\|_2^2} = b - d\hat{\sigma}^2 = \frac{b(N-d) - d\,a}{N-d} > 0$ gives $\hat{\lambda}_{\mathrm{WK}}^* = \frac{d\,a}{b(N-d) - d\,a} = \lambda_{\mathrm{GCV}}^*$ identically.
\end{proof}

\begin{remark}\label{rem:general_spectrum}
Let's note that GCV optimality in Theorem~\ref{thm:gcv} applies to the whitened quadratic criterion. To extend the leading-order rule toward interpolation, we use $\min(d/N,1)(a/b)$, whose scalar prefactor is continuous at $d/N=1$. This algorithmic continuation is evaluated empirically in Figure~\ref{fig:transition}. 
For a general Gramian $K$ with nonzero eigenvalues $\{\sigma_j^2\}_{j=1}^r$, replacing rank by the ridge-smoother trace $d_{\mathrm{eff}}(\delta)=\tr(K(K+\delta I_N)^{-1})=\sum_{j=1}^r\sigma_j^2/(\sigma_j^2+\delta)\in[0,N)$ for $\delta>0$ \citep{Craven_1978,Wahba_1985,Gu_1991} gives the bounded degrees-of-freedom prefactor used in Section~\ref{sec:rg}.
\end{remark}

%% file: sec3_rg_gloo.tex
\section{Layer-Wise Regularization with RG-GLOO}\label{sec:rg}

Previous section~\ref{sec:theory} determined a model's macroscopic regularization coefficient, referred to as $\lambda_{\mathrm{macro}}$ in from the leave-one-out Bregman geometry. In a deep neural network $f_\theta = \phi_L \circ \dots \circ \phi_1$ is composed of $L$ distinct weight matrices $(W_1, \dots, W_L)$. However, early convolutional or token-embedding stems, intermediate residual or self-attention blocks, and wide classification or language-modeling heads play fundamentally different roles and exhibit Fisher curvatures spanning several orders of magnitude. An exhaustive search of layer-specific penalties over a grid of $G$ candidates requires $G^L$ full training runs in general, which already reaches $10^{21}$ runs on ResNet-18 ($L=21$) and $10^{393}$ on Llama-3.2-3B QLoRA ($L=393$), taking an example of two of the range of models used in our experiments.

In this section, we show that extending single-layer GLOO consistently to multi-layer compositions under internal layer rescalings can be done via Wilsonian \textbf{renormalization-group (RG)} coarse-graining, producing our online per-layer algorithm \textbf{RG-GLOO} (Definition~\ref{def:rg}, Algorithm~\ref{alg:rg_gloo}) and its closed-form scalar counterpart \textbf{GLOO-Global} (defined in~\eqref{eq:gloo_global_def}). Further, section~\ref{sec:rg_coarse} motivates conditioning across layers and sets the input-to-output ordering ($l=1,\ldots,L$). Section~\ref{sec:rg_flow} derives the RG flow from local canonical KL quadraticity, radial-gauge Gramian pushforwards - linearization of the model on local tangent spaces using layer-wise Markov blankets. Section~\ref{sec:rg_alg} proves the Harmonic (Ward) Identity conserving $\lambda_{\mathrm{macro}}$ across depth and presents our $O(1)$-VRAM streaming algorithm (with numerical implementation proofs detailed in Appendix~\ref{app:implementation}). Section~\ref{sec:adamw} develops a dedicated theory of decoupled weight decay in AdamW, showing how second-moment preconditioning can align layer regularization scales under stated uniform-backbone assumptions, motivating a single global regularizer (GLOO-Global,~\eqref{eq:gloo_global_def}). Finally, Section~\ref{sec:angular_dynamics} analyzes angular learning-rate dynamics on scale-invariant normalized layers under SGD and AdamW, providing the theoretical basis for the architectural discussion in Section~\ref{sec:limitations}.

\subsection{Coarse-Graining Across Depth} \label{sec:rg_coarse}

\subsubsection*{Conceptual Overview}
In a single-block model $f_\theta$ ($\theta \in \R^p$), as considered in Section~\ref{sec:theory}, one projection separates the explained signal from the residual noise. In a deep network $f_\theta = \phi_L \circ \dots \circ \phi_1$, by contrast, all $L$ weight matrices $(W_1, \dots, W_L)$ shape the same final output through composition. Just as IRLS in Section~\ref{sec:theory} pulls the output Fisher metric back through the logit Jacobian, linearizing $f_\theta$ around the current iterate $\theta_t$ in layer $l$ uses backpropagation through subsequent layers ($l+1, \dots, L$) to push tangent perturbations $w_l \in \R^{p_l}$ ($p_l := |W_l|$) of every layer $W_l$ into one shared whitened output space. 

Concretely, on a minibatch of $B_{\mathrm{eff}}$ examples with $m_{\mathrm{eff}}$ retained output coordinates per example, 
stacking the per-sample Fisher-whitened residuals $\tilde{r}_i$ and layer-$l$ whitened Jacobians $\tilde{J}_{i,l}$ across the $N_{\mathrm{obs}} := m_{\mathrm{eff}} B_{\mathrm{eff}}$ scalar outputs yields a shared residual $\tilde{r} \in \R^{N_{\mathrm{obs}}}$ and per-layer Jacobians $\tilde{\JJ}_l \in \R^{N_{\mathrm{obs}} \times p_l}$. Writing $P_A := A A^+$ for the Euclidean orthogonal projector onto $\ImOp(A)$ and $P_A^\perp := I_{N_{\mathrm{obs}}} - P_A$, applying single-layer GLOO to each layer's pullback geometry on its own gives the isolated layer $l$ bare ratio
\begin{equation}\label{eq:bare_layer}
    \lambda_l^{\mathrm{bare}} := \frac{\|P_{\tilde{\JJ}_l}^\perp \tilde{r}\|_2^2}{\|P_{\tilde{\JJ}_l} \tilde{r}\|_2^2}.
\end{equation}

\noindent Now let's consider implementing GLOO naively in every layer separately, considering linearization (a first order Taylor approximation using per-layer Jacobians $\tilde{\JJ}_l$) of the model from that respective layer $l$ to the output. Even though $\tilde{\JJ}_l$ already incorporates backpropagation sensitivities, tangent space perturbations $w_l \in \R^{p_l}$ from all layers enter the same whitened output space additively as $\sum_{l=1}^L \tilde{\JJ}_l w_l$. Writing $\tilde{\JJ}_{\le l} := [\tilde{\JJ}_1, \dots, \tilde{\JJ}_l]$ for the cumulative Jacobian up to layer $l$ (spanning $\T_{\le l} := \ImOp(\tilde{\JJ}_{\le l}) = \sum_{k=1}^l \ImOp(\tilde{\JJ}_k)$, with subspace projector $P_{\T_{\le l}} := P_{\tilde{\JJ}_{\le l}}$), the individual column spaces $\ImOp(\tilde{\JJ}_l)$ overlap non-orthogonally inside the full-network tangent space $\ImOp(\tilde{\JJ}_{\le L})$. Because $\ImOp(\tilde{\JJ}_l) \subseteq \ImOp(\tilde{\JJ}_{\le L})$, the isolated numerator in~\eqref{eq:bare_layer} splits orthogonally as
\begin{equation}\label{eq:bare_inflation}
    \|P_{\tilde{\JJ}_l}^\perp \tilde{r}\|_2^2 = \underbrace{\|P_{\tilde{\JJ}_{\le L}}^\perp \tilde{r}\|_2^2}_{\text{macroscopic noise}} + \underbrace{\bigl\|(P_{\tilde{\JJ}_{\le L}} - P_{\tilde{\JJ}_l})\tilde{r}\bigr\|_2^2}_{\text{signal of other layers}}.
\end{equation}
Only the first term is true off-manifold noise unexplained by the full network. The second term is the predictive (forward propagated) signal captured by the remaining layers outside $\ImOp(\tilde{\JJ}_l)$, which $\lambda_l^{\mathrm{bare}}$ miscounts as noise. Narrow early feature layers span only a small subspace $\ImOp(\tilde{\JJ}_l) \subsetneq \ImOp(\tilde{\JJ}_{\le L})$ by themselves and are therefore severely over-penalized through an inflated ``off-manifold'' energy, whereas overlapping wide layers repeatedly claim shared components of $P_{\tilde{\JJ}_{\le L}}\tilde{r}$ in their denominators $\|P_{\tilde{\JJ}_l}\tilde{r}\|_2^2$ and fail to conserve the macroscopic GLOO ratio $\lambda_{\mathrm{macro}}$ when layers are grouped. This overregularization imposed by isolated $\lambda_l^{\mathrm{bare}}$ is confirmed experimentally across architectures in Table~\ref{tab:deep_results}.

\paragraph{Renormalization RG-GLOO.}
Avoiding both aforementioned noise inflation and signal double-counting requires sharing the full network's unexplained noise $a_{\mathrm{macro}}$ globally while conditioning across depth so that layer contributions sum back to the total explained signal $b_{\mathrm{macro}}$. The conditioning order also matters: starting at the output ($l = L \downarrow 1$) can let a wide readout layer $W_L$ span most of the calibration output space first and absorb nearly all explained signal, starving upstream feature layers. RG-GLOO (defined in Definition~\ref{def:rg}) instead sweeps \emph{from input to output} ($l = 1 \uparrow L$, from fine input features toward coarse predictions, analogous to ultraviolet-to-infrared coarse-graining in physics), letting early representations claim the signal they genuinely explain first and crediting each deeper layer only with the additional signal left unexplained by upstream layers $1, \dots, l-1$.

\subsection{Wilsonian RG Flow and Schur Marginalization}\label{sec:rg_flow}

\subsubsection*{Conceptual Overview}
To construct the layer-wise RG-GLOO couplings (defined formally in Definition~\ref{def:rg}), we allocate signal across layers so as to respect function-preserving rescalings $W_l\mapsto c_lW_l$ and recover single-layer GLOO, $\lambda_{\mathrm{macro}}=a_{\mathrm{macro}}/b_{\mathrm{macro}}$, when all layers are grouped. Following Wilsonian coarse-graining \citep{Wilson_1974,delamotte2004}, this construction proceeds in two steps.

\paragraph{1. Local Fisher Geometry in Output Space.}
Expanding the loss on the linearized predictor around $\theta_t$ (where the canonical Bregman divergence coincides locally with KL divergence, \citealp{Csiszar_1975,amari2016ig}) yields a Fisher-whitened least-squares problem in output space with zero residual-Hessian term and a cubic remainder (Proposition~\ref{prop:dual_loop}). Because layers have different parameter counts $p_l$, their perturbations cannot be compared directly in parameter space, so we push each layer forward into the shared output space via its Gramian $K_l := \tilde{\JJ}_l \tilde{\JJ}_l^\top \in \R^{N_{\mathrm{obs}} \times N_{\mathrm{obs}}}$, which carries the exact nonzero eigenvalues and trace of the layer's scaled parameter-space Fisher matrix (Proposition~\ref{prop:dual_loop}). To prevent function-preserving weight rescalings $W_l \mapsto c_l W_l$ (such as rescalings before normalization layers or across homogeneous layer pairs) from distorting $K_l$, we normalize each layer's Jacobian by its relative weight norm to remove this arbitrary scale freedom (Lemma~\ref{lem:rg_scale_invariance}, Lemma~\ref{lem:norm_null}, and Proposition~\ref{prop:radial_gauge} in Appendix~\ref{app:impl_gauge}). Writing $K_l$ for these scale-normalized Gramians below, all cross-layer conditioning takes place in the shared $N_{\mathrm{obs}}$-dimensional output space, after which each layer's average Fisher curvature converts its dimensionless coupling back into a parameter-space weight decay (Definition~\ref{def:rg}).

\paragraph{2. Sequential Schur Marginalization.}
To condition across the Gramians $K_1, \dots, K_L$ sequentially from input to output, define the cumulative Gramians $K_{\le l} := \sum_{k=1}^l K_k$ for $l = 1, \dots, L$, and fix the positive ridge damping $\delta_{\mathrm{eff}} := \max\bigl(\delta_0,\, c_\delta\tr(K_{\le L})/N_{\mathrm{obs}}\bigr) > 0$ across the sweep using small constants $\delta_0, c_\delta > 0$\footnote{setting $K_{\le 0} := 0$ and writing the subscript $<l$ as shorthand for $\le l-1$, so $K_{<1} = 0$}. We stress that the Gaussian form in Wilsonian shell coarse-graining (Table~\ref{tab:rg_nn_map}) is neither an ad-hoc probability model nor an external prior over weights. By the exact bijection between regular Bregman divergences and regular exponential families \citep{Amari_1982,JMLR:v6:banerjee05b,amari2016ig}, every canonical loss $L_{\varphi^*}$ corresponds one-to-one to an exponential-family density $\propto \exp(-L_{\varphi^*}(z,\tilde{y}))$ relative to its base measure (the statistical counterpart of the Gibbs or Boltzmann weight $\exp(-S)$). Because the pullback Bregman divergence reduces on the local tangent space around $\theta_t$ to the quadratic form $\frac{1}{2}\|\tilde{r} - \sum_{k=1}^L \tilde{\JJ}_k w_k\|_2^2$ up to cubic remainder (Theorems~\ref{thm:gap} and~\ref{thm:proximal}, Proposition~\ref{prop:dual_loop}), this bijection maps the local tangent model canonically to a Gaussian family. Scaling the residual variance by $\delta_{\mathrm{eff}}$ in standardized tangent coordinates $w_{1:L} := (w_1, \dots, w_L)$, where $w_k \sim \mathcal{N}(0, I_{p_k})$ pushes forward to $\tilde{\JJ}_k w_k \sim \mathcal{N}(0, K_k)$ and $\varepsilon \sim \mathcal{N}(0, \delta_{\mathrm{eff}}I_{N_{\mathrm{obs}}})$ in $\tilde{r} = \sum_{k=1}^L \tilde{\JJ}_k w_k + \varepsilon$, yields the quadratic action
\begin{equation}\label{eq:gauss_action}
    S(\tilde{r}, w_{1:L}) = \frac{1}{2\delta_{\mathrm{eff}}}\Bigl\|\tilde{r} - \sum_{k=1}^L \tilde{\JJ}_k w_k\Bigr\|_2^2 + \frac{1}{2}\sum_{k=1}^L \|w_k\|_2^2.
\end{equation}
At fixed Jacobians, integrating out the upstream fluctuations $w_{1:l} := (w_1, \dots, w_l)$ produces an exact Gaussian Schur complement \citep{Henderson_1981,Ouellette_1981} forming the Gaussian marginals. Writing $\Sigma_{\le l} := K_{\le l} + \delta_{\mathrm{eff}}I_{N_{\mathrm{obs}}} \succ 0$, upstream layers renormalize the output precision from $\delta_{\mathrm{eff}}^{-1}I_{N_{\mathrm{obs}}}$ to $\Sigma_{\le l}^{-1}$, giving the effective action for the downstream fluctuations $w_{l+1:L} := (w_{l+1}, \dots, w_L)$ (up to a term independent of $\tilde{r}$ and $w_{l+1:L}$):
\begin{equation}\label{eq:eff_action}
    S_{\mathrm{eff},\le l}(\tilde{r}, w_{l+1:L})
    = \frac{1}{2}\Bigl\|\tilde{r} - \sum_{k=l+1}^L \tilde{\JJ}_k w_k\Bigr\|_{\Sigma_{\le l}^{-1}}^2 + \frac{1}{2}\sum_{k=l+1}^L \|w_k\|_2^2.
\end{equation}
Accordingly, for each $l \in \{0, \dots, L\}$, the cumulative fit of layers up to $l$ is governed by the ridge smoother
\begin{equation}\label{eq:smoother}
    S_{\le l,\delta} := K_{\le l}\bigl(K_{\le l} + \delta_{\mathrm{eff}}I_{N_{\mathrm{obs}}}\bigr)^{-1} = I_{N_{\mathrm{obs}}} - \delta_{\mathrm{eff}}\Sigma_{\le l}^{-1}.
\end{equation}
Before layer $l$ is evaluated, upstream layers $1, \dots, l-1$ act as a Markov blanket that subtracts their fitted component $S_{<l,\delta}\tilde{r}$, leaving only the conditioned residual $\tilde{r}^{(l)} := (I_{N_{\mathrm{obs}}} - S_{<l,\delta})\tilde{r}$. Writing $E_{\le l} := \tilde{r}^\top S_{\le l,\delta}\tilde{r}$ for the signal explained up to layer $l$ (with $E_{<1} = 0$), layer $l$ adds the nonnegative contribution $E_{\le l} - E_{<l} = \tilde{r}^\top(S_{\le l,\delta} - S_{<l,\delta})\tilde{r} \ge 0$ (derived explicitly in~\eqref{eq:schur_flow}), while all layers share the remaining macroscopic noise $a_{\mathrm{macro}} := \|\tilde{r}\|_2^2 - E_{\le L}$.

Since the incremental smoothers telescope across depth, $\sum_{l=1}^L(S_{\le l,\delta} - S_{<l,\delta}) = S_{\le L,\delta}$, adding a small floor $\epsilon_{\mathrm{floor}} > 0$ defines each layer's signal contribution $b_l^{\mathrm{eff}}$ and RG coupling $\lRG_l$ (completed with degrees-of-freedom and optimizer scaling in Definition~\ref{def:rg}):
\[
    b_l^{\mathrm{eff}} := (E_{\le l} - E_{<l}) + \epsilon_{\mathrm{floor}}, \qquad
    b_{\mathrm{macro}} := \sum_{l=1}^L b_l^{\mathrm{eff}} = E_{\le L} + L\epsilon_{\mathrm{floor}}, \qquad
    \lRG_l := \frac{a_{\mathrm{macro}}}{b_l^{\mathrm{eff}}}.
\]
Dividing the telescoping sum of $b_l^{\mathrm{eff}}$ by the shared noise $a_{\mathrm{macro}} > 0$ immediately gives the Harmonic Ward Identity $\sum_{l=1}^L (\lRG_l)^{-1} = b_{\mathrm{macro}}/a_{\mathrm{macro}} = \lambda_{\mathrm{macro}}^{-1}$, recovering the macroscopic GLOO coefficient across layer groupings (Proposition~\ref{prop:rg_consistency}, Theorem~\ref{thm:rg}).

\begin{table}[!htbp]
\centering
\caption{Structural correspondence between Wilsonian Fourier-shell RG, layer-wise Markov blankets, and RG-GLOO.}
\label{tab:rg_nn_map}
\footnotesize
\setlength{\tabcolsep}{5pt}
\begin{tabularx}{\textwidth}{@{} >{\raggedright\arraybackslash}p{0.19\textwidth} >{\raggedright\arraybackslash}p{0.25\textwidth} >{\raggedright\arraybackslash}X >{\raggedright\arraybackslash}p{0.24\textwidth} @{}}
\toprule
\textbf{Wilsonian Step} & \textbf{Continuum Field Form} & \textbf{Neural / RG-GLOO Form} & \textbf{Role in Consistency} \\
\midrule
Shell split ($\phi_< + \phi_>$) & Slow $|k| \le \Lambda/b$ vs.\ fast shell $\Lambda/b < |k| \le \Lambda$ & Downstream $w_{\ge l}$ vs.\ upstream Markov blanket $w_{<l}$ & Separates fine input shells from coarse deeper layers \\
\addlinespace[3pt]
Shell decimation ($\mathcal{I}_b$) & $e^{-S_{\mathrm{eff}}[\phi_<]} = \int \mathcal{D}\phi_>\,e^{-S[\phi_<+\phi_>]}$ & Schur marginalization with smoother $S_{<l,\delta} = K_{<l}^{\mathrm{gauge}}\Sigma_{<l}^{-1}$ & Accounts for upstream layers: $\tilde{r}^{(l)} = (I - S_{<l,\delta})\tilde{r}$ \\
\addlinespace[3pt]
Field rescaling ($\mathcal{D}_b$) & $\phi'(x') = Z_b^{1/2}\phi_<(bx')$ & Radial gauge $\hat{W}_l = \frac{r_{0,l}}{\|W_l\|_F}W_l$ and BN/LN/RMSNorm & Eliminates internal scale gauge $W_l \mapsto c_l W_l$ \\
\addlinespace[3pt]
Ward conservation & Telescoping shell partition across scales & $S_{\le L,\delta} = \sum_{l=1}^L (S_{\le l,\delta}-S_{<l,\delta}) \implies \sum_{l=1}^L (\lRG_l)^{-1} = \lambda_{\mathrm{macro}}^{-1}$ & Conserves global GLOO $\lambda_{\mathrm{macro}} = a_{\mathrm{macro}}/b_{\mathrm{macro}}$ \\
\bottomrule
\end{tabularx}
\end{table}

\subsubsection*{Local Quadratic Action and RG Consistency}

Combining the classical KL-Bregman duality $\Dphi(u\,\|\,z_i) = \mathrm{KL}(p_{z_i}\,\|\,p_u)$ \citep{Csiszar_1975,amari2016ig} and singular-value duality between $\tilde{\JJ}_l\tilde{\JJ}_l^\top$ and $\tilde{\JJ}_l^\top\tilde{\JJ}_l$, Proposition~\ref{prop:dual_loop} gives a local quadratic action on the tangent predictor, with zero residual-Hessian term, an explicit cubic remainder, and a Gramian pushforward-pullback identity.

\begin{proposition}[Local Quadratic Action and Gramian Duality]\label{prop:dual_loop}
At iterate $\theta_t$, let $\varphi^*$ be a $C^3$ canonical exponential-family potential satisfying Assumption~\ref{assump:detailed}(A1). For $B_{\mathrm{eff}}$ observations, define $z_i:=z_i(\theta_t)$, $\mu_i:=\nabla\varphi^*(z_i)$, $H_{\varphi^*}(z_i)=L_iL_i^\top$, $\tilde r_i:=L_i^+(\mu_i-\tilde y_i)$, and $\tilde J_{i,l}:=L_i^\top J_{i,l}(\theta_t)$. Further, stack these as $\tilde r$ and $\tilde{\JJ}_l$, and put $\mathcal J(w_{1:L}):=\sum_l\tilde{\JJ}_lw_l$. Then the following hold:
\begin{enumerate}
    \item For sufficiently small $\delta\theta$ whose output segments remain in the regularity domain, the tangent predictor satisfies
\begin{equation}\label{eq:app_bregman_quad}
        \sum_{i=1}^{B_{\mathrm{eff}}} L_{\varphi^*}\Bigl(z_i(\theta_t) - \sum_{k=1}^L J_{i,k}(\theta_t)\delta\theta_k,\, \tilde{y}_i\Bigr)
        = \frac{1}{2}\Bigl\|\tilde{r} - \sum_{k=1}^L \tilde{\JJ}_k \delta\theta_k\Bigr\|_2^2 + C(\theta_t) + R_3(\delta\theta),
    \end{equation}
    where $C(\theta_t)=\sum_i l_i(\theta_t)-\frac12\|\tilde r\|_2^2$, its residual-Hessian term is zero, and
    \[
      |R_3(\delta\theta)|\le\frac{L_{\varphi^*}}6\sum_i
          \Bigl\|\sum_kJ_{i,k}\delta\theta_k\Bigr\|_2^3
          =O(\|\delta\theta\|_2^3).
    \]
    The expansion is exactly quadratic when $\varphi^*$ is quadratic.
    \item If $w_l\sim\mathcal N(0,I_{p_l})$ independently, then $\phi_l:=\tilde{\JJ}_lw_l\sim\mathcal N(0,K_l)$ independently, where $K_l:=\tilde{\JJ}_l\tilde{\JJ}_l^\top$, and $\mathrm{Cov}(\sum_{k\le l}\phi_k)=K_{\le l}$. The matrices $K_l$ and $B_{\mathrm{eff}}F_l=\tilde{\JJ}_l^\top\tilde{\JJ}_l$ have identical nonzero eigenvalues and, with $\tau_l := \tr(F_l)/p_l$, satisfy
\begin{equation}\label{eq:app_trace_duality}
        \tr(K_l) = \tr(\tilde{\JJ}_l\tilde{\JJ}_l^\top) = \tr(\tilde{\JJ}_l^\top\tilde{\JJ}_l) = B_{\mathrm{eff}}\tr(F_l) = B_{\mathrm{eff}}\,p_l\,\tau_l.
    \end{equation}
\end{enumerate}
\end{proposition}
\begin{proof}
Strategy of the proof: Part~(1) expands the loss via the information-geometric three-point identity and second-order Taylor remainder, after which Part~(2) follows from standard linear Gaussian covariance and singular-value identities.

\emph{Part (1):} By $\E_{p_{z_i}}[\tilde{Y}] = \nabla\varphi^*(z_i) = \mu_i$, $\mathrm{KL}(p_{z_i}\,\|\,p_u) = \varphi^*(u) - \varphi^*(z_i) - \langle\nabla\varphi^*(z_i), u - z_i\rangle = \Dphi(u\,\|\,z_i)$ \citep{Csiszar_1975}. Setting $\Delta z_i := -\sum_{k=1}^L J_{i,k}(\theta_t)\delta\theta_k$ in the Fenchel-Young three-point identity~\eqref{eq:app_fy_threepoint} at $u = z_i + \Delta z_i$ and $q = z_i$ gives
\begin{equation}\label{eq:kl_quad_step1}
    L_{\varphi^*}(z_i + \Delta z_i, \tilde{y}_i) - l_i(\theta_t)
    = \langle \mu_i - \tilde{y}_i,\, \Delta z_i\rangle + \Dphi(z_i + \Delta z_i \,\|\, z_i).
\end{equation}
Because $\mu_i - \tilde{y}_i \in \ImOp(L_i)$ (verified explicitly for softmax in Proposition~\ref{prop:gram} in Appendix~\ref{app:implementation}, and immediate when $L_i$ is invertible), $L_i \tilde{r}_i = \mu_i - \tilde{y}_i$, so $\langle \mu_i - \tilde{y}_i, \Delta z_i\rangle = -\langle \tilde{r}_i, \sum_{k=1}^L \tilde{J}_{i,k}\delta\theta_k\rangle$. Expanding $\Dphi(z_i + \Delta z_i \,\|\, z_i) = \int_0^1 (1-t)\Delta z_i^\top H_{\varphi^*}(z_i + t\Delta z_i)\Delta z_i\,dt$ around $z_i$ gives $\frac{1}{2}\|\sum_{k=1}^L \tilde{J}_{i,k}\delta\theta_k\|_2^2$ plus a cubic remainder bounded by $\frac{L_{\varphi^*}}{6}\|\Delta z_i\|_2^3$ under~(A1) ($\int_0^1(1-t)t\,dt = \frac{1}{6}$). Summing over $i = 1,\dots,B_{\mathrm{eff}}$ and completing the square $-\langle \tilde{r}, v\rangle + \frac{1}{2}\|v\|_2^2 = \frac{1}{2}\|\tilde{r} - v\|_2^2 - \frac{1}{2}\|\tilde{r}\|_2^2$ for $v = \sum_{k=1}^L \tilde{\JJ}_k\delta\theta_k$ proves~\eqref{eq:app_bregman_quad}, with $\nabla^2_{\delta\theta} u_i \equiv 0 \implies R^{\mathrm{res}} \equiv 0$.

\medskip\noindent\emph{Part (2):} Independence of $w_l \sim \mathcal{N}(0, I_{p_l})$ implies independence of $\phi_l = \tilde{\JJ}_l w_l \sim \mathcal{N}(0, K_l)$ and $\mathrm{Cov}(\sum_{k=1}^l \phi_k) = K_{\le l}$, while the thin SVD $\tilde{\JJ}_l = U_l \Sigma_l V_l^\top$ gives $K_l = U_l \Sigma_l^2 U_l^\top$ and $B_{\mathrm{eff}}F_l = V_l \Sigma_l^2 V_l^\top$ with identical non-zero eigenvalues $\mathrm{diag}(\Sigma_l^2)$ and trace~\eqref{eq:app_trace_duality}.
\end{proof}

Following Proposition~\ref{prop:dual_loop}, let's note that linearizing the predictor removes the residual-Hessian term, while the nonquadratic potential still contributes $R_3$. The resulting quadratic action is therefore local and applies in practice under stated regularity conditions and small enough perturbations/learning rates, i.e. training hyperparameter choices. The trace identity is useful in implementation as it converts output-space Gramians to layer coefficients through $\tau_l=\tr(K_l)/(B_{\mathrm{eff}}p_l)$ without forming parameter-space cross-layer matrices.

\paragraph{Wilsonian Action and Exact Gaussian Schur Flow.}
To make the correspondence in Table~\ref{tab:rg_nn_map} self-contained, let's briefly outline how the Wilsonian action arises in continuum field theory \citep{Wilson_1974,delamotte2004} and how it specializes to deep networks in our framework. 

In the continuum, a field $\phi : \R^d \to \R$ is a function over $d$-dimensional space, and its action $S[\phi]$ is a functional that assigns a real number to each field configuration. The partition function $Z = \int \mathcal{D}\phi\,e^{-S[\phi]}$ integrates over all possible field configurations, weighted by their action. In practice, this integral is often intractable, so one resorts to approximations or numerical methods.
\begin{enumerate}
    \item \emph{From position space to Fourier shells:} Coarse-graining a lattice system with minimum spacing $a_0 > 0$ into a real field $\phi : \R^d \to \R$ distributed as $p[\phi] = Z^{-1}\exp(-S[\phi])$ splits the Ginzburg-Landau-Wilson derivative expansion into a quadratic free action $S_0[\phi] := \frac{1}{2}\int_{\R^d} d^d x\,[\|\nabla_x\phi(x)\|_2^2 + r\,\phi(x)^2]$ and an anharmonic interaction functional $S_{\mathrm{int}}[\phi] := \int_{\R^d} d^d x\,[\frac{g_4}{4!}\phi(x)^4 + \frac{g_6}{6!}\phi(x)^6 + \dots]$. Because no wavelengths exist below $a_0$, Fourier modes $\phi(k) = \int_{\R^d} d^d x\,\phi(x)e^{-ik\cdot x}$ vanish above the UV cutoff $\Lambda \sim \pi/a_0$. Applying Parseval's identity converts $S[\phi]$ into momentum space:
    \begin{equation}\label{eq:app_fourier_field}
        S[\phi] = \underbrace{\frac{1}{2}\int_{|k| \le \Lambda} \frac{d^d k}{(2\pi)^d}\,(k^2 + r)\,|\phi(k)|^2}_{S_0[\phi]} + S_{\mathrm{int}}[\phi].
    \end{equation}
    For the neural-network tangent predictor around $\theta_t$, Proposition~\ref{prop:dual_loop}, Part 1, identifies the quadratic action $S_0$ with~\eqref{eq:gauss_action}, with remainder $R_3(\delta\theta)=O(\|\delta\theta\|_2^3)$ for sufficiently small perturbations in the regularity domain. The Schur marginalization below is exact for this quadratic surrogate. For the nonlinear predictor (e.g., out of locality of Markov blanket cover), second-order terms additionally include the residual-Hessian contribution in~\eqref{eq:app_hess_decomp} \citep{Roberts_2022}. Refreshing $\{K_l(\theta_t)\}_{l=1}^L$ every $K$ steps updates the local quadratic approximation as features evolve.
    \item \emph{Exact Gaussian Schur marginalization:} Unlike a translation-invariant free field where disjoint Fourier shells are orthogonal in $S_0$, neural layer shells $w_{\le l} \in \R^{p_{\le l}}$ ($p_{\le l} := \sum_{k=1}^l p_k$, $\tilde{\JJ}_{\le l} := [\tilde{\JJ}_1,\dots,\tilde{\JJ}_l]$) and $w_{>l} \in \R^{p_{>l}}$ map into the \emph{same} observation space $\R^{N_{\mathrm{obs}}}$ and couple bilinearly through $\tilde{r}_{>l} := \tilde{r} - \sum_{k=l+1}^L \tilde{\JJ}_k w_k$. Writing the upstream quadratic terms in partitioned block form,
    \begin{equation}
        S_{\mathrm{up}}(\tilde{r}_{>l}, w_{\le l})
        = \frac{1}{2}\begin{pmatrix}\tilde{r}_{>l}^\top & w_{\le l}^\top\end{pmatrix}
        \begin{pmatrix} \delta_{\mathrm{eff}}^{-1} I_{N_{\mathrm{obs}}} & -\delta_{\mathrm{eff}}^{-1}\tilde{\JJ}_{\le l} \\[4pt] -\delta_{\mathrm{eff}}^{-1}\tilde{\JJ}_{\le l}^\top & I_{p_{\le l}} + \delta_{\mathrm{eff}}^{-1}\tilde{\JJ}_{\le l}^\top \tilde{\JJ}_{\le l} \end{pmatrix}
        \begin{pmatrix}\tilde{r}_{>l} \\ w_{\le l}\end{pmatrix},
    \end{equation}
    completing the square in $w_{\le l}$, integrating out the Gaussian factor over $w_{\le l}$, and simplifying the resulting Schur complement via the standard matrix-inversion (Sherman-Morrison-Woodbury) formula \citep{Henderson_1981,Ouellette_1981} yields the exact renormalized observation precision:
    \begin{align}
        A_{\mathrm{eff},\le l}
        &= \delta_{\mathrm{eff}}^{-1} I_{N_{\mathrm{obs}}} - \delta_{\mathrm{eff}}^{-2}\tilde{\JJ}_{\le l}\Bigl(I_{p_{\le l}} + \delta_{\mathrm{eff}}^{-1}\tilde{\JJ}_{\le l}^\top\tilde{\JJ}_{\le l}\Bigr)^{-1}\tilde{\JJ}_{\le l}^\top \nonumber\\
        &= \bigl(\delta_{\mathrm{eff}} I_{N_{\mathrm{obs}}} + \tilde{\JJ}_{\le l}\tilde{\JJ}_{\le l}^\top\bigr)^{-1}
         = \Sigma_{\le l}^{-1},
    \end{align}
    establishing~\eqref{eq:eff_action} with zero perturbative approximation. Applying the same matrix-inversion identity to $\Sigma_{\le l}^{-1} = (\Sigma_{<l} + \tilde{\JJ}_l\tilde{\JJ}_l^\top)^{-1}$ gives $\Sigma_{<l}^{-1} - \Sigma_{\le l}^{-1} = \Sigma_{<l}^{-1}\tilde{\JJ}_l(I_{p_l} + \tilde{\JJ}_l^\top\Sigma_{<l}^{-1}\tilde{\JJ}_l)^{-1}\tilde{\JJ}_l^\top\Sigma_{<l}^{-1} \succeq 0$, so substituting $\tilde{r}^{(l)} = \delta_{\mathrm{eff}}\Sigma_{<l}^{-1}\tilde{r}$ into $E_{\le l} - E_{<l} = \delta_{\mathrm{eff}}\tilde{r}^\top(\Sigma_{<l}^{-1} - \Sigma_{\le l}^{-1})\tilde{r}$ yields the formula for layer $l$'s signal contribution:
    \begin{equation}\label{eq:schur_flow}
        E_{\le l} - E_{<l}
        = \frac{1}{\delta_{\mathrm{eff}}}\bigl(\tilde{r}^{(l)}\bigr)^\top \tilde{\JJ}_l\bigl(I_{p_l} + \tilde{\JJ}_l^\top \Sigma_{<l}^{-1}\tilde{\JJ}_l\bigr)^{-1}\tilde{\JJ}_l^\top \tilde{r}^{(l)} \ge 0.
    \end{equation}
\end{enumerate}

Before defining the RG-GLOO layer couplings, Lemma~\ref{lem:rg_scale_invariance} establishes that normalizing each layer's Jacobian by its relative Frobenius norm fixes internal rescaling gauges, and records how proportional damping and floor scales transform under global scale changes.

\begin{lemma}[Gauge-Normalized Gramians and Proportional Floors]\label{lem:rg_scale_invariance}
For nonzero weight matrices $W_l \neq 0$ ($l = 1,\dots,L$) with output dimensions $d_{\mathrm{out},l}$ and canonical fan-out radii $r_{0,l} := \sqrt{2d_{\mathrm{out},l}}$, define the radial-gauge Jacobians $\tilde{\JJ}_l^{\mathrm{gauge}} := (\|W_l\|_F/r_{0,l})\tilde{\JJ}_l$, output Gramians $K_l^{\mathrm{gauge}} := \tilde{\JJ}_l^{\mathrm{gauge}}(\tilde{\JJ}_l^{\mathrm{gauge}})^\top$, layer Fisher matrices $F_l^{\mathrm{gauge}} := \frac{1}{B_{\mathrm{eff}}}(\tilde{\JJ}_l^{\mathrm{gauge}})^\top\tilde{\JJ}_l^{\mathrm{gauge}}$, and mean curvatures $\tau_l^{\mathrm{gauge}} := \tr(F_l^{\mathrm{gauge}})/p_l = (\|W_l\|_F/r_{0,l})^2\tau_l$.

Further, for damping $\delta_{\mathrm{eff}} > 0$ and cumulative Gramians $K_{\le l}^{\mathrm{gauge}} := \sum_{k=1}^l K_k^{\mathrm{gauge}}$ ($K_{<1}^{\mathrm{gauge}} := 0$), set $\Sigma_{\le l} := K_{\le l}^{\mathrm{gauge}} + \delta_{\mathrm{eff}}I_{N_{\mathrm{obs}}}$, $S_{\le l,\delta} := K_{\le l}^{\mathrm{gauge}}\Sigma_{\le l}^{-1}$ ($S_{<1,\delta} := 0$), and $E_{\le l} := \tilde{r}^\top S_{\le l,\delta}\tilde{r}$ ($E_{<1} := 0$). Then the following hold:
\begin{enumerate}
    \item Under any function-preserving rescaling $\mathcal{T}_c:(W_1,\ldots,W_L)\mapsto(c_1W_1,\ldots,c_LW_L)$ ($c_l>0$), $\tilde{r}$, $\tilde{\JJ}_l^{\mathrm{gauge}}$, $K_l^{\mathrm{gauge}}$, $F_l^{\mathrm{gauge}}$, and $\tau_l^{\mathrm{gauge}}$ are invariant.
    \item Assume $\tilde{r} \neq 0$ and $\tr(K_{\le L}^{\mathrm{gauge}}) > 0$, and set $\delta_{\mathrm{eff}} = c_\delta\tr(K_{\le L}^{\mathrm{gauge}})/N_{\mathrm{obs}}$ ($c_\delta > 0$) and $\epsilon_{\mathrm{floor}} = c_\epsilon\|\tilde{r}\|_2^2$ ($c_\epsilon > 0$). Under a common global rescaling $\tilde{r}\mapsto\alpha\tilde{r}$ ($\alpha\neq 0$) and $\tilde{\JJ}_k^{\mathrm{gauge}}\mapsto\gamma\tilde{\JJ}_k^{\mathrm{gauge}}$ for all $k = 1,\dots,L$ ($\gamma > 0$), every $K_k^{\mathrm{gauge}}$, every cumulative sum $K_{\le l}^{\mathrm{gauge}}$, and $\delta_{\mathrm{eff}}$ scale by $\gamma^2$ (leaving $S_{\le l,\delta}$ invariant for all $l = 1,\dots,L$), while $\|\tilde{r}\|_2^2 - E_{\le L}$, $E_{\le l} - E_{<l}$, and $\epsilon_{\mathrm{floor}}$ all scale by $\alpha^2$.
\end{enumerate}
\end{lemma}
\begin{proof}
\emph{Outline.} Part~(1) differentiates the scale-invariant predictor by the chain rule to cancel $c_l^{-1}$ against the Frobenius-norm factor, while Part~(2) proceeds by tracking homogeneous powers of $\gamma^2$ and $\alpha^2$ across the smoother and residual quadratic forms.

\emph{Part (1):} Because $\mathcal{T}_c$ preserves the predictor, $f_{\mathcal{T}_c(\theta)}(x_i) \equiv f_\theta(x_i)$ for every observation $x_i$, leaving the outputs $z_i$, mean predictions $\mu_i = \nabla\varphi^*(z_i)$, output Fisher factors $L_i$, and whitened residual $\tilde{r}$ unchanged. 

Writing $W_l' := c_l W_l$ ($c_l > 0$) and differentiating $z_i(\mathcal{T}_c(\theta)) = z_i(\theta)$ with respect to $W_l$ via the chain rule gives $\partial z_i(\theta)/\partial W_l = c_l\,\partial z_i(\mathcal{T}_c(\theta))/\partial W_l'$, so left-multiplying by $L_i^\top$ and stacking across the batch yields $\tilde{\JJ}_l(\mathcal{T}_c(\theta)) = c_l^{-1}\tilde{\JJ}_l(\theta)$. 

Since $\|W_l'\|_F/r_{0,l} = c_l\|W_l\|_F/r_{0,l}$, multiplying the two factors cancels $c_l$ and $c_l^{-1}$ identically:
\[
    \tilde{\JJ}_l^{\mathrm{gauge}}\bigl(\mathcal{T}_c(\theta)\bigr) = \frac{c_l\|W_l\|_F}{r_{0,l}}\,c_l^{-1}\tilde{\JJ}_l(\theta) = \tilde{\JJ}_l^{\mathrm{gauge}}(\theta).
\]
Consequently, $K_l^{\mathrm{gauge}} = \tilde{\JJ}_l^{\mathrm{gauge}}(\tilde{\JJ}_l^{\mathrm{gauge}})^\top$, $F_l^{\mathrm{gauge}} = \frac{1}{B_{\mathrm{eff}}}(\tilde{\JJ}_l^{\mathrm{gauge}})^\top\tilde{\JJ}_l^{\mathrm{gauge}}$, and $\tau_l^{\mathrm{gauge}} = \tr(F_l^{\mathrm{gauge}})/p_l$ are invariant under $\mathcal{T}_c$.

\medskip\noindent\emph{Part (2):} Under the common rescaling $\tilde{\JJ}_k^{\mathrm{gauge}} \mapsto \gamma\tilde{\JJ}_k^{\mathrm{gauge}}$ across all layers $k = 1,\dots,L$ ($\gamma > 0$), each $K_k^{\mathrm{gauge}}$ multiplies by $\gamma^2$, so factoring $\gamma^2$ out of the sum gives $K_{\le l}^{\mathrm{gauge}} = \sum_{k=1}^l K_k^{\mathrm{gauge}} \mapsto \gamma^2 K_{\le l}^{\mathrm{gauge}}$ for every $l = 1,\dots,L$. By trace linearity at $l = L$, $\delta_{\mathrm{eff}} = c_\delta\tr(K_{\le L}^{\mathrm{gauge}})/N_{\mathrm{obs}} > 0$ also scales by $\gamma^2$, so $\Sigma_{\le l} = K_{\le l}^{\mathrm{gauge}} + \delta_{\mathrm{eff}}I_{N_{\mathrm{obs}}}$ scales by $\gamma^2$ and $\gamma^2\gamma^{-2} = 1$ cancels inside $S_{\le l,\delta} = K_{\le l}^{\mathrm{gauge}}\Sigma_{\le l}^{-1}$. 

With $S_{\le l,\delta}$ unchanged, rescaling $\tilde{r} \mapsto \alpha\tilde{r}$ ($\alpha \neq 0$) multiplies $E_{\le l} = \tilde{r}^\top S_{\le l,\delta}\tilde{r}$, $\|\tilde{r}\|_2^2$, and $\epsilon_{\mathrm{floor}} = c_\epsilon\|\tilde{r}\|_2^2$ all by $\alpha^2 > 0$, scaling $\|\tilde{r}\|_2^2 - E_{\le L}$ and $E_{\le l} - E_{<l}$ by the same factor $\alpha^2$.
\end{proof}

Using the gauge-fixed Gramians and curvatures from Lemma~\ref{lem:rg_scale_invariance} together with the sequential Schur smoothers above yields the closed-form RG-GLOO layer couplings.

\begin{definition}[RG-GLOO Layer-Wise Couplings]\label{def:rg}
In the radial-gauge setting of Lemma~\ref{lem:rg_scale_invariance}, denoting the signal floor by $\epsilon_{\mathrm{floor}} > 0$, define layer $l$'s explained signal contribution $b_l^{\mathrm{eff}}$, network-wide unexplained noise $a_{\mathrm{macro}}$, macroscopic explained signal $b_{\mathrm{macro}}$, and macroscopic effective degrees of freedom $d_{\mathrm{macro}}$ as follows:
\begin{align}
    b_l^{\mathrm{eff}} &:= (E_{\le l} - E_{<l}) + \epsilon_{\mathrm{floor}}
    = \tilde{r}^\top (S_{\le l,\delta} - S_{<l,\delta})\tilde{r} + \epsilon_{\mathrm{floor}}, \label{eq:b_eff}\\
    a_{\mathrm{macro}} &:= \|\tilde{r}\|_2^2 - E_{\le L} = \delta_{\mathrm{eff}}\tilde{r}^\top \Sigma_{\le L}^{-1}\tilde{r}, \qquad
    b_{\mathrm{macro}} := \sum_{l=1}^L b_l^{\mathrm{eff}} = E_{\le L} + L\epsilon_{\mathrm{floor}}, \label{eq:a_macro}\\
    d_{\mathrm{macro}} &:= \tr(S_{\le L,\delta}) = N_{\mathrm{obs}} - \delta_{\mathrm{eff}}\tr(\Sigma_{\le L}^{-1}). \label{eq:d_macro}
\end{align}
With gauge-fixed mean curvature $\tau_l^{\mathrm{gauge}} = \tr(F_l^{\mathrm{gauge}})/p_l$ from Lemma~\ref{lem:rg_scale_invariance}, Part 1, and gauge-fixed mean AdamW preconditioner $\bar{d}_l^{\mathrm{gauge}} := \frac{\|W_l\|_F}{r_{0,l}}\bar{d}_l$ where $\bar{d}_l := \frac{1}{p_l}\sum_{j=1}^{p_l}(\sqrt{\hat{v}_{l,j}} + \epsilon_{\mathrm{adam}})$ from bias-corrected second moments $\hat{v}_l$ (Proposition~\ref{prop:adamw_exact}, Part 2), the macroscopic GLOO coefficient $\lambda_{\mathrm{macro}}$, bare layer coupling $\lRG_l$, dimensionless Fisher penalty $\lambda_l^{\mathrm{RG\text{-}GCV}}$, and decoupled Euclidean weight decay $\lWDl$ are
\begin{align}\label{eq:rg_lambda}
    \lambda_{\mathrm{macro}} &:= \frac{a_{\mathrm{macro}}}{b_{\mathrm{macro}}}, \qquad
    \lRG_l := \frac{a_{\mathrm{macro}}}{b_l^{\mathrm{eff}}}, \qquad
    \lambda_l^{\mathrm{RG\text{-}GCV}} := \frac{d_{\mathrm{macro}}}{N_{\mathrm{obs}}}\,\lRG_l, \nonumber\\
    \lWDl &:= \lambda_l^{\mathrm{RG\text{-}GCV}}\,\mu_l, \qquad
    \mu_l := \begin{cases} \tau_l^{\mathrm{gauge}} & (\text{SGD}), \\ \tau_l^{\mathrm{gauge}} / \bar{d}_l^{\mathrm{gauge}} & (\text{AdamW, Section~\ref{sec:adamw}}). \end{cases}
\end{align}
When the radial gauge is fixed (as in Theorem~\ref{thm:rg}, Algorithm~\ref{alg:rg_gloo}, and~\eqref{eq:gloo_global_def}), we omit the superscript ``$\mathrm{gauge}$'' on $K_l$, $\tau_l$, and $\bar{d}_l$ unless comparing raw and gauge-normalized quantities explicitly.
\end{definition}

Building on Lemma~\ref{lem:rg_scale_invariance} and Definition~\ref{def:rg}, Proposition~\ref{prop:rg_consistency} proves our central structural result: fixing layer scale gauges and coarse-graining via Markov-blanket smoothers renders every layer coupling strictly invariant to internal parameter rescalings. It also explains why $1/\lRG_l$ satisfies the Ward identity, and guarantees associative consistency across arbitrary block groupings down to a single block ($M=L=1$ single-layer GLOO).

\begin{proposition}[Rescaling and Ward Consistency]\label{prop:rg_consistency}
In the setting of Lemma~\ref{lem:rg_scale_invariance} and Definition~\ref{def:rg} with $\tilde{r} \neq 0$ and $\tr(K_{\le L}^{\mathrm{gauge}}) > 0$, the RG-GLOO couplings satisfy:
\begin{enumerate}
    \item \emph{Rescaling invariance.}
    \begin{enumerate}
        \item[(a)] Under any function-preserving rescaling $\mathcal{T}_c:(W_1,\ldots,W_L)\mapsto(c_1W_1,\ldots,c_LW_L)$ ($c_l>0$), the matrices $\Sigma_{\le l}, S_{\le l,\delta}$ and scalars $d_{\mathrm{macro}}$, $\lambda_{\mathrm{macro}}$, $\lRG_l$, $\lambda_l^{\mathrm{RG\text{-}GCV}}$, and SGD decays $\lWDl$ are invariant (and likewise AdamW decays under the zero-stabilizer condition of Proposition~\ref{prop:adamw_exact}, Part 2).
        \item[(b)] Under the proportional damping and floor of Lemma~\ref{lem:rg_scale_invariance}, Part 2, $S_{\le l,\delta}$, $d_{\mathrm{macro}}$, $\lambda_{\mathrm{macro}}$, $\lRG_l$, and $\lambda_l^{\mathrm{RG\text{-}GCV}}$ are invariant under $\tilde{r}\mapsto\alpha\tilde{r}$ ($\alpha\neq 0$) and the common rescaling $\tilde{\JJ}_k^{\mathrm{gauge}}\mapsto\gamma\tilde{\JJ}_k^{\mathrm{gauge}}$ for all $k = 1,\dots,L$ ($\gamma > 0$).
    \end{enumerate}
    \item \emph{Incremental smoother factorization.} With $P_{<l,\delta}^{\perp} := I_{N_{\mathrm{obs}}} - S_{<l,\delta} = \delta_{\mathrm{eff}}\Sigma_{<l}^{-1}$ and $\widehat{K}_l := (P_{<l,\delta}^{\perp})^{1/2}K_l^{\mathrm{gauge}}(P_{<l,\delta}^{\perp})^{1/2}$,
\begin{equation}\label{eq:app_mb_smoother}
        S_{\le l,\delta} - S_{<l,\delta}
        \,=\, \bigl(P_{<l,\delta}^{\perp}\bigr)^{1/2}\,\widehat{K}_l\bigl(\widehat{K}_l + \delta_{\mathrm{eff}}I_{N_{\mathrm{obs}}}\bigr)^{-1}\bigl(P_{<l,\delta}^{\perp}\bigr)^{1/2} \succeq 0.
    \end{equation}
    For every $\delta_{\mathrm{eff}} > 0$, $\sum_{l=1}^L(\lRG_l)^{-1}=\lambda_{\mathrm{macro}}^{-1}$, and as $\delta_{\mathrm{eff}}\to 0^+$, $S_{\le l,\delta} - S_{<l,\delta} \to P_{\T_{\le l}}-P_{\T_{<l}}=P_{P_{\T_{<l}}^\perp\ImOp(\tilde{\JJ}_l^{\mathrm{gauge}})}$, where $\T_{\le l}:=\sum_{k=1}^l\ImOp(\tilde{\JJ}_k^{\mathrm{gauge}})$ ($\T_{<1}:=\{0\}$).
    \item \emph{Block consistency.} Partition $\{1,\ldots,L\}$ into contiguous blocks $B_m=\{l_{m-1}+1,\ldots,l_m\}$ ($0=l_0<\cdots<l_M=L$) with $K_{B_m}^{\mathrm{gauge}} := \sum_{l\in B_m}K_l^{\mathrm{gauge}}$ and floor $|B_m|\epsilon_{\mathrm{floor}}$. Then
\begin{equation}\label{eq:app_block_consist}
        \left(\sum_{l \in B_m} \frac{1}{\lRG_l}\right)^{-1} = \lRG_{B_m}, \qquad
        \left(\sum_{l \in B_m} \frac{1}{\lambda_l^{\mathrm{RG\text{-}GCV}}}\right)^{-1} = \lambda_{B_m}^{\mathrm{RG\text{-}GCV}},
    \end{equation}
    recovering $\lRG_{B_1}=\lambda_{\mathrm{macro}}=a_{\mathrm{macro}}/b_{\mathrm{macro}}$ and $\lambda_{B_1}^{\mathrm{RG\text{-}GCV}}=(d_{\mathrm{macro}}/N_{\mathrm{obs}})\lambda_{\mathrm{macro}}$ at $M=1$.
    \item \emph{Variational characterization.} With $\tilde{\JJ}_{\le l}^{\mathrm{gauge}} := [\tilde{\JJ}_1^{\mathrm{gauge}},\ldots,\tilde{\JJ}_l^{\mathrm{gauge}}]$ and $p_{\le l} := \sum_{k=1}^l p_k$, $U_{\le l}(\tilde{r}):=\delta_{\mathrm{eff}}\tilde{r}^\top\Sigma_{\le l}^{-1}\tilde{r}$ satisfies
\begin{equation}\label{eq:app_var_ul}
        U_{\le l}(\tilde{r}) = \min_{w_{\le l} \in \R^{p_{\le l}}}\Bigl\{\bigl\|\tilde{r} - \tilde{\JJ}_{\le l}^{\mathrm{gauge}} w_{\le l}\bigr\|_2^2 + \delta_{\mathrm{eff}}\|w_{\le l}\|_2^2\Bigr\},
    \end{equation}
    with a unique minimizer.
\end{enumerate}
\end{proposition}
\begin{proof}
\emph{Outline.} Part~(1) combines the invariance and scaling laws of Lemma~\ref{lem:rg_scale_invariance} with the ratio formulas in Definition~\ref{def:rg}. Part~(2) proceeds by factoring the smoother increment $S_{\le l,\delta} - S_{<l,\delta}$ through $\Sigma_{<l}^{-1/2}$, taking its ridgeless limit via spectral decomposition as $\delta_{\mathrm{eff}} \to 0^+$, and summing the reciprocal couplings across depth. Part~(3) then telescopes consecutive smoother increments within each contiguous block so block signal contributions add, and Part~(4) solves the strongly convex ridge subproblem in parameter space and evaluates its minimum.

\emph{Part (1):} For~(a), Lemma~\ref{lem:rg_scale_invariance}(1) shows that any function-preserving rescaling $\mathcal{T}_c$ leaves the whitened residual $\tilde{r}$, each layer's gauge Gramian $K_l^{\mathrm{gauge}}$, and the mean curvature $\tau_l^{\mathrm{gauge}}$ unchanged. Because $\Sigma_{\le l} = K_{\le l}^{\mathrm{gauge}} + \delta_{\mathrm{eff}}I_{N_{\mathrm{obs}}}$ and $S_{\le l,\delta} = K_{\le l}^{\mathrm{gauge}}\Sigma_{\le l}^{-1}$ depend on the parameters solely through $\{K_k^{\mathrm{gauge}}\}_{k=1}^L$, both matrices remain invariant whether $\delta_{\mathrm{eff}}$ and $\epsilon_{\mathrm{floor}}$ use fixed constants or proportional rules. Consequently, every derived scalar in Definition~\ref{def:rg}, including $d_{\mathrm{macro}}$, $E_{\le l}$, $a_{\mathrm{macro}}$, $b_l^{\mathrm{eff}}$, $b_{\mathrm{macro}}$, $\lambda_{\mathrm{macro}}$, $\lRG_l$, $\lambda_l^{\mathrm{RG\text{-}GCV}}$, and the SGD decays $\lWDl = \lambda_l^{\mathrm{RG\text{-}GCV}}\tau_l^{\mathrm{gauge}}$, is invariant under $\mathcal{T}_c$ (and Proposition~\ref{prop:adamw_exact}(2) establishes the corresponding invariance of $\tau_l^{\mathrm{gauge}}/\bar{d}_l^{\mathrm{gauge}}$ for AdamW as $\epsilon_{\mathrm{adam}} \to 0$).

For~(b), under $\tilde{r} \mapsto \alpha\tilde{r}$ ($\alpha \neq 0$) and the common rescaling $\tilde{\JJ}_k^{\mathrm{gauge}} \mapsto \gamma\tilde{\JJ}_k^{\mathrm{gauge}}$ for all $k = 1,\dots,L$ ($\gamma > 0$) with proportional $\delta_{\mathrm{eff}}$ and $\epsilon_{\mathrm{floor}}$, Lemma~\ref{lem:rg_scale_invariance}(2) keeps $S_{\le l,\delta}$ unchanged, which preserves $d_{\mathrm{macro}} = \tr(S_{\le L,\delta})$. At the same time, $a_{\mathrm{macro}} = \|\tilde{r}\|_2^2 - E_{\le L}$ and every $b_l^{\mathrm{eff}} = (E_{\le l} - E_{<l}) + \epsilon_{\mathrm{floor}}$ multiply by the same positive factor $\alpha^2 > 0$, so $b_{\mathrm{macro}} = \sum_{l=1}^L b_l^{\mathrm{eff}}$ also multiplies by $\alpha^2$. Taking ratios cancels $\alpha^2$ identically in $\lRG_l = a_{\mathrm{macro}}/b_l^{\mathrm{eff}}$, $\lambda_{\mathrm{macro}} = a_{\mathrm{macro}}/b_{\mathrm{macro}}$, and $\lambda_l^{\mathrm{RG\text{-}GCV}} = (d_{\mathrm{macro}}/N_{\mathrm{obs}})\lRG_l$.

\medskip\noindent\emph{Part (2):} Since $K_{<l}^{\mathrm{gauge}} \succeq 0$ and $\delta_{\mathrm{eff}} > 0$, the cumulative covariance $\Sigma_{<l} = K_{<l}^{\mathrm{gauge}} + \delta_{\mathrm{eff}}I_{N_{\mathrm{obs}}}$ is symmetric positive definite, and $P_{<l,\delta}^\perp = I_{N_{\mathrm{obs}}} - K_{<l}^{\mathrm{gauge}}\Sigma_{<l}^{-1} = \delta_{\mathrm{eff}}\Sigma_{<l}^{-1} \succ 0$ has symmetric square root $(P_{<l,\delta}^\perp)^{1/2} = \delta_{\mathrm{eff}}^{1/2}\Sigma_{<l}^{-1/2}$. Substituting $\widehat{K}_l = \delta_{\mathrm{eff}}\Sigma_{<l}^{-1/2}K_l^{\mathrm{gauge}}\Sigma_{<l}^{-1/2}$ and factoring $\Sigma_{<l}^{-1/2}$ out of $I_{N_{\mathrm{obs}}} = \Sigma_{<l}^{-1/2}\Sigma_{<l}\Sigma_{<l}^{-1/2}$ gives
\begin{equation}
    \widehat{K}_l + \delta_{\mathrm{eff}}I_{N_{\mathrm{obs}}}
    = \delta_{\mathrm{eff}}\Sigma_{<l}^{-1/2}\bigl(K_l^{\mathrm{gauge}} + \Sigma_{<l}\bigr)\Sigma_{<l}^{-1/2}
    = \delta_{\mathrm{eff}}\Sigma_{<l}^{-1/2}\Sigma_{\le l}\Sigma_{<l}^{-1/2}.
\end{equation}
Inverting this product yields $(\widehat{K}_l + \delta_{\mathrm{eff}}I_{N_{\mathrm{obs}}})^{-1} = \delta_{\mathrm{eff}}^{-1}\Sigma_{<l}^{1/2}\Sigma_{\le l}^{-1}\Sigma_{<l}^{1/2}$. Multiplying on the left by $(P_{<l,\delta}^\perp)^{1/2}\widehat{K}_l = \delta_{\mathrm{eff}}^{3/2}\Sigma_{<l}^{-1}K_l^{\mathrm{gauge}}\Sigma_{<l}^{-1/2}$ and on the right by $(P_{<l,\delta}^\perp)^{1/2} = \delta_{\mathrm{eff}}^{1/2}\Sigma_{<l}^{-1/2}$ cancels all half-powers of $\Sigma_{<l}$:
\begin{align}
    \bigl(P_{<l,\delta}^\perp\bigr)^{1/2}\widehat{K}_l\bigl(\widehat{K}_l + \delta_{\mathrm{eff}}I_{N_{\mathrm{obs}}}\bigr)^{-1}\bigl(P_{<l,\delta}^\perp\bigr)^{1/2}
    &= \delta_{\mathrm{eff}}\,\Sigma_{<l}^{-1} K_l^{\mathrm{gauge}} \Sigma_{\le l}^{-1}
    = \delta_{\mathrm{eff}}\,\Sigma_{<l}^{-1}(\Sigma_{\le l} - \Sigma_{<l})\Sigma_{\le l}^{-1} \nonumber\\
    &= \delta_{\mathrm{eff}}(\Sigma_{<l}^{-1} - \Sigma_{\le l}^{-1})
    = S_{\le l,\delta} - S_{<l,\delta},
\end{align}
where the last equality uses $S_{\le k,\delta} = I_{N_{\mathrm{obs}}} - \delta_{\mathrm{eff}}\Sigma_{\le k}^{-1}$. Because $\widehat{K}_l \succeq 0$ and $\delta_{\mathrm{eff}} > 0$, the middle factor $\widehat{K}_l(\widehat{K}_l + \delta_{\mathrm{eff}}I_{N_{\mathrm{obs}}})^{-1}$ has nonnegative eigenvalues, and symmetric conjugation by $(P_{<l,\delta}^\perp)^{1/2}$ preserves positive semidefiniteness, proving~\eqref{eq:app_mb_smoother}.

For any fixed $\delta_{\mathrm{eff}} > 0$, because $\tilde{r} \neq 0$ and $\Sigma_{\le L}^{-1} \succ 0$, the unexplained noise $a_{\mathrm{macro}} = \delta_{\mathrm{eff}}\tilde{r}^\top\Sigma_{\le L}^{-1}\tilde{r}$ is strictly positive, while $S_{\le l,\delta} - S_{<l,\delta} \succeq 0$ and $\epsilon_{\mathrm{floor}} > 0$ ensure $b_l^{\mathrm{eff}} \ge \epsilon_{\mathrm{floor}} > 0$. Summing the reciprocals $(\lRG_l)^{-1} = b_l^{\mathrm{eff}}/a_{\mathrm{macro}}$ across $l = 1,\dots,L$ telescopes $\sum_{l=1}^L (E_{\le l} - E_{<l}) = E_{\le L} - E_{<1} = E_{\le L}$, yielding $\sum_{l=1}^L (\lRG_l)^{-1} = b_{\mathrm{macro}}/a_{\mathrm{macro}} = \lambda_{\mathrm{macro}}^{-1}$.

To obtain the ridgeless limit $\delta_{\mathrm{eff}} \to 0^+$, observe that $K_{\le l}^{\mathrm{gauge}} = \tilde{\JJ}_{\le l}^{\mathrm{gauge}}(\tilde{\JJ}_{\le l}^{\mathrm{gauge}})^\top$ has column space $\ImOp(K_{\le l}^{\mathrm{gauge}}) = \ImOp(\tilde{\JJ}_{\le l}^{\mathrm{gauge}}) = \T_{\le l}$. In the eigenbasis of any symmetric positive-semidefinite matrix $K$, each positive eigenvalue $\mu_j > 0$ satisfies $\mu_j/(\mu_j + \delta_{\mathrm{eff}}) \to 1$ as $\delta_{\mathrm{eff}} \to 0^+$ whereas zero eigenvalues remain zero, so $K(K + \delta_{\mathrm{eff}}I_{N_{\mathrm{obs}}})^{-1} \to P_{\ImOp(K)}$ \citep{Henderson_1981}. Applying this limit to $K_{\le l}^{\mathrm{gauge}}$ and $K_{<l}^{\mathrm{gauge}}$ gives $S_{\le l,\delta} - S_{<l,\delta} \to P_{\T_{\le l}} - P_{\T_{<l}}$. Since every vector in $\T_{\le l} = \T_{<l} + \ImOp(\tilde{\JJ}_l^{\mathrm{gauge}})$ decomposes orthogonally into its projection in $\T_{<l}$ plus a remainder in $P_{\T_{<l}}^\perp\ImOp(\tilde{\JJ}_l^{\mathrm{gauge}})$, we have $\T_{\le l} = \T_{<l} \oplus P_{\T_{<l}}^\perp\ImOp(\tilde{\JJ}_l^{\mathrm{gauge}})$ and therefore $P_{\T_{\le l}} - P_{\T_{<l}} = P_{P_{\T_{<l}}^\perp\ImOp(\tilde{\JJ}_l^{\mathrm{gauge}})}$.

\medskip\noindent\emph{Part (3):} Summing the block Gramians up to block $m$ recovers the exact cumulative Gramian at the block boundary $l_m$, namely $\sum_{\mu=1}^m K_{B_\mu}^{\mathrm{gauge}} = \sum_{l=1}^{l_m} K_l^{\mathrm{gauge}} = K_{\le l_m}^{\mathrm{gauge}}$. At $m = M$ ($l_M = L$), the full-network Gramian $K_{\le L}^{\mathrm{gauge}}$ and hence $a_{\mathrm{macro}} > 0$ and $d_{\mathrm{macro}}$ are unchanged by grouping. At each block boundary, the cumulative block smoother satisfies $S_{\le B_m,\delta} = S_{\le l_m,\delta}$ (with $S_{<B_1,\delta} = S_{\le l_0,\delta} = 0$), so the block smoother increment telescopes the layer increments inside $B_m$:
\[
    S_{\le B_m,\delta} - S_{<B_m,\delta}
    = S_{\le l_m,\delta} - S_{\le l_{m-1},\delta}
    = \sum_{l \in B_m}\bigl(S_{\le l,\delta} - S_{<l,\delta}\bigr).
\]
Taking the quadratic form with $\tilde{r}$ and adding the block floor $|B_m|\epsilon_{\mathrm{floor}} = \sum_{l \in B_m}\epsilon_{\mathrm{floor}}$ shows that explained signal contributions add across each block:
\[
    b_{B_m}^{\mathrm{eff}}
    = \tilde{r}^\top\bigl(S_{\le B_m,\delta} - S_{<B_m,\delta}\bigr)\tilde{r} + |B_m|\epsilon_{\mathrm{floor}}
    = \sum_{l \in B_m}\Bigl[\tilde{r}^\top(S_{\le l,\delta} - S_{<l,\delta})\tilde{r} + \epsilon_{\mathrm{floor}}\Bigr]
    = \sum_{l \in B_m} b_l^{\mathrm{eff}}.
\]
Dividing both sides by the shared noise $a_{\mathrm{macro}} > 0$ gives $\sum_{l \in B_m}(\lRG_l)^{-1} = (\lRG_{B_m})^{-1}$, whose reciprocal is the first identity in~\eqref{eq:app_block_consist}. Because $\tr(K_{\le L}^{\mathrm{gauge}}) > 0$ implies at least one positive eigenvalue $\mu_1 > 0$ of $K_{\le L}^{\mathrm{gauge}}$, we have $d_{\mathrm{macro}} = \tr(S_{\le L,\delta}) \ge \mu_1/(\mu_1 + \delta_{\mathrm{eff}}) > 0$. Multiplying each coupling by the common positive factor $d_{\mathrm{macro}}/N_{\mathrm{obs}} > 0$ yields the second identity in~\eqref{eq:app_block_consist}, and setting $M = 1$ ($B_1 = \{1,\dots,L\}$) recovers single-block GLOO.

\medskip\noindent\emph{Part (4):} Abbreviate $A := \tilde{\JJ}_{\le l}^{\mathrm{gauge}} \in \R^{N_{\mathrm{obs}}\times p_{\le l}}$, so that $A A^\top = \sum_{k=1}^l K_k^{\mathrm{gauge}} = K_{\le l}^{\mathrm{gauge}}$ and $\Sigma_{\le l} = A A^\top + \delta_{\mathrm{eff}}I_{N_{\mathrm{obs}}}$. For $\delta_{\mathrm{eff}} > 0$, the ridge objective $q(w_{\le l}) := \|\tilde{r} - A w_{\le l}\|_2^2 + \delta_{\mathrm{eff}}\|w_{\le l}\|_2^2$ in~\eqref{eq:app_var_ul} is strongly convex with strictly positive-definite Hessian $\nabla^2 q(w_{\le l}) = 2(A^\top A + \delta_{\mathrm{eff}}I_{p_{\le l}}) \succ 0$. It therefore admits a unique global minimizer $w_{\le l}^*$, determined by setting the gradient to zero: $(A^\top A + \delta_{\mathrm{eff}}I_{p_{\le l}})w_{\le l}^* = A^\top\tilde{r}$.

From the identity $(A^\top A + \delta_{\mathrm{eff}}I_{p_{\le l}})A^\top = A^\top(A A^\top + \delta_{\mathrm{eff}}I_{N_{\mathrm{obs}}}) = A^\top\Sigma_{\le l}$, left-multiplying by $(A^\top A + \delta_{\mathrm{eff}}I_{p_{\le l}})^{-1}$ and right-multiplying by $\Sigma_{\le l}^{-1}$ gives $(A^\top A + \delta_{\mathrm{eff}}I_{p_{\le l}})^{-1}A^\top = A^\top\Sigma_{\le l}^{-1}$. Hence the unique minimizer and its fitted residual are
\[
    w_{\le l}^* = A^\top\Sigma_{\le l}^{-1}\tilde{r}, \qquad
    \tilde{r} - A w_{\le l}^* = \bigl(I_{N_{\mathrm{obs}}} - K_{\le l}^{\mathrm{gauge}}\Sigma_{\le l}^{-1}\bigr)\tilde{r} = \delta_{\mathrm{eff}}\Sigma_{\le l}^{-1}\tilde{r}.
\]
Substituting both expressions back into $q(w_{\le l}^*)$ and using $\|A^\top\Sigma_{\le l}^{-1}\tilde{r}\|_2^2 = \tilde{r}^\top\Sigma_{\le l}^{-1}K_{\le l}^{\mathrm{gauge}}\Sigma_{\le l}^{-1}\tilde{r}$ gives
\begin{align}
    q(w_{\le l}^*)
    &= \delta_{\mathrm{eff}}^2\,\tilde{r}^\top\Sigma_{\le l}^{-2}\tilde{r} + \delta_{\mathrm{eff}}\,\tilde{r}^\top\Sigma_{\le l}^{-1}K_{\le l}^{\mathrm{gauge}}\Sigma_{\le l}^{-1}\tilde{r} \nonumber\\
    &= \delta_{\mathrm{eff}}\,\tilde{r}^\top\Sigma_{\le l}^{-1}\bigl(\delta_{\mathrm{eff}}I_{N_{\mathrm{obs}}} + K_{\le l}^{\mathrm{gauge}}\bigr)\Sigma_{\le l}^{-1}\tilde{r}
    = \delta_{\mathrm{eff}}\,\tilde{r}^\top\Sigma_{\le l}^{-1}\tilde{r}
    = U_{\le l}(\tilde{r}),
\end{align}
since $\delta_{\mathrm{eff}}I_{N_{\mathrm{obs}}} + K_{\le l}^{\mathrm{gauge}} = \Sigma_{\le l}$, proving~\eqref{eq:app_var_ul}.
\end{proof}

\paragraph{Pre-norm versus post-norm layers and practical scope.}
In modern pre-norm residual networks (\texttt{Norm $\to$ Linear/Conv} with a skip connection, such as Vision Transformers and \texttt{Llama-3.2}), normalization acts on the incoming stream rather than on $W_l$'s output. Weight norms therefore directly affect the learned function, giving weight decay a direct regularizing role while radial gauge fixing removes arbitrary scale splits across paired factors such as LoRA adapters or linear/ReLU pairs (Appendix~\ref{app:impl_gauge}, Section~\ref{sec:adamw}).

In legacy post-norm blocks (\texttt{Linear/Conv $\to$ Norm}, such as original ResNets), rescaling $W_l \mapsto c_l W_l$ multiplies both the activation numerator and the normalization denominator by $c_l$, so $\|W_l\|_F$ cancels out of the forward pass (in the zero-$\epsilon$ limit, Lemma~\ref{lem:norm_null}). Radial gauge fixing still keeps RG-GLOO's coefficients invariant to $\|W_l\|_F$, but weight decay on such layers acts indirectly through effective angular step sizes rather than direct function regularization, which limits long-horizon SGD once training error vanishes (analyzed in Section~\ref{sec:limitations}). 

Finally, before stating the algorithm, we note that uniform output-space rescaling in Lemma~\ref{lem:rg_scale_invariance}, Part 2, holds whenever the proportional damping and signal floor dominate the fixed numerical safety floors in Algorithm~\ref{alg:rg_gloo}.

\subsection{Macroscopic Scale Conservation and Streaming Algorithm}\label{sec:rg_alg}

\subsubsection*{Conceptual Overview}
Theorem~\ref{thm:rg} proves two structural properties of the RG-GLOO couplings in Definition~\ref{def:rg}: because each layer Gramian $K_l = \tilde{\JJ}_l\tilde{\JJ}_l^\top$ is automatically positive semidefinite, adding layers makes the smoother grow in the positive-semidefinite matrix (Loewner) order ($S_{<l,\delta} \preceq S_{\le l,\delta}$), ensuring nonnegative layer signal contributions $E_{\le l} - E_{<l} \ge 0$, while summing the inverse couplings conserves the macroscopic regularization scale through the Harmonic Ward identity. 

Rather than holding all $L$ layer Gramians on the GPU simultaneously, Algorithm~\ref{alg:rg_gloo} is a \emph{streaming} algorithm because it offloads each $K_l$ to host RAM during the backward pass and fetches only one $K_l$ at a time back to the GPU to accumulate $K_{\le l}$, keeping additional GPU memory at $O(N_{\mathrm{obs}}^2)$ regardless of $L$ and $p_l$ at fixed calibration size. Appendix~\ref{app:implementation} proves this bound (Proposition~\ref{prop:gram}), the $0$-homogeneous normalization null-space and radial-gauge results (Lemma~\ref{lem:norm_null}, Proposition~\ref{prop:radial_gauge}), and exact score preservation under lumped-tail categorical whitening for $m>16$ (Proposition~\ref{prop:lumped_bregman}). 

We also note that because tail lumping enters only the periodic calibration pass that evaluates the scalar coefficients $\{\lWDl\}_{l=1}^L$, while forward losses and backpropagated optimizer gradients always use the exact $m$-class output, it affects training solely through those weight-decay values and introduces no separate regularizer or effect beyond the intended one in the GLOO method.

\subsubsection*{Macroscopic Scale Conservation and Streaming}

\begin{theorem}[Matrix (Loewner) Monotonicity and Harmonic Ward Identity]\label{thm:rg}
For any $L$-layer network (where each Gramian satisfies $K_l = \tilde{\JJ}_l\tilde{\JJ}_l^\top \succeq 0$) with $\delta_{\mathrm{eff}} > 0$, $b_{\mathrm{macro}} := E_{\le L} + L\epsilon_{\mathrm{floor}}$, and $\lambda_{\mathrm{macro}} := a_{\mathrm{macro}}/b_{\mathrm{macro}}$ following properties hold:
\begin{enumerate}
    \item \emph{Matrix (Loewner) Monotonicity:} $0 \preceq S_{<l,\delta} \preceq S_{\le l,\delta} \prec I_{N_{\mathrm{obs}}}$, so $E_{\le l} \ge E_{<l}$ and $b_l^{\mathrm{eff}} \ge \epsilon_{\mathrm{floor}} > 0$ for every $l = 1,\dots,L$.
    \item \emph{Macroscopic Permutation Invariance:} $a_{\mathrm{macro}}$, $b_{\mathrm{macro}}$, $d_{\mathrm{macro}}$, and $\lambda_{\mathrm{macro}}$ are strictly invariant to any permutation of layer ordering.
    \item \emph{Exact Harmonic Ward Conservation:} For $\tilde{r}\neq 0$ and $\tr(K_{\le L}) > 0$, both bare and GCV-scaled layer penalties conserve the macroscopic regularization scale harmonically:
    \begin{equation}\label{eq:ward_both}
        \left(\sum_{l=1}^L \frac{1}{\lRG_l}\right)^{-1} = \lambda_{\mathrm{macro}}, \qquad
        \left(\sum_{l=1}^L \frac{1}{\lambda_l^{\mathrm{RG\text{-}GCV}}}\right)^{-1} = \frac{d_{\mathrm{macro}}}{N_{\mathrm{obs}}}\lambda_{\mathrm{macro}} =: \lambda_{\mathrm{macro}}^{\mathrm{GCV}}.
    \end{equation}
\end{enumerate}
\end{theorem}
\begin{proof}
Since $K_{\le l} \succeq 0$ and $\delta_{\mathrm{eff}} > 0$, $\Sigma_{\le l} = K_{\le l} + \delta_{\mathrm{eff}} I_{N_{\mathrm{obs}}} \succ 0$ and $S_{\le l,\delta} = K_{\le l}\Sigma_{\le l}^{-1} = I_{N_{\mathrm{obs}}} - \delta_{\mathrm{eff}}\Sigma_{\le l}^{-1}$ has eigenvalues $\frac{\mu_j}{\mu_j + \delta_{\mathrm{eff}}} \in [0,1)$, so $0 \preceq S_{\le l,\delta} \prec I_{N_{\mathrm{obs}}}$ and $d_{\mathrm{macro}} = \tr(S_{\le L,\delta}) \in [0, N_{\mathrm{obs}})$.

For Claim~(1), write $A_l := \Sigma_{<l} \succ 0$ and let $K_l^{1/2} \succeq 0$ be the symmetric square root of $K_l$. By the matrix-inversion identity \citep{Henderson_1981},
\begin{equation}
    S_{\le l,\delta} - S_{<l,\delta}
    = \delta_{\mathrm{eff}}\bigl[A_l^{-1} - (A_l + K_l)^{-1}\bigr]
    = \delta_{\mathrm{eff}}\,A_l^{-1} K_l^{1/2}\bigl(I_{N_{\mathrm{obs}}} + K_l^{1/2} A_l^{-1} K_l^{1/2}\bigr)^{-1} K_l^{1/2} A_l^{-1} \succeq 0,
\end{equation}
since the middle inverse is positive definite and congruent conjugation preserves positive semidefiniteness. Hence $E_{\le l} - E_{<l} = \tilde{r}^\top(S_{\le l,\delta} - S_{<l,\delta})\tilde{r} \ge 0$ and $b_l^{\mathrm{eff}} \ge \epsilon_{\mathrm{floor}} > 0$.

For Claim~(2), for any permutation $\pi \in S_L$, addition commutativity gives $K_{\le L}^{(\pi)} := \sum_{k=1}^L K_{\pi(k)} = K_{\le L}$ and $\tr(K_{\le L}^{(\pi)}) = \tr(K_{\le L})$, leaving $\delta_{\mathrm{eff}}$, $\Sigma_{\le L}$, $S_{\le L,\delta}$, $a_{\mathrm{macro}}$, $b_{\mathrm{macro}}$, $d_{\mathrm{macro}}$, and $\lambda_{\mathrm{macro}}$ unchanged.

For Claim~(3), summing $b_l^{\mathrm{eff}}$ from $l = 1$ to $L$ telescopes the intermediate energies $E_{\le l}$:
\begin{equation}
    \sum_{l=1}^L b_l^{\mathrm{eff}} = \sum_{l=1}^L (E_{\le l} - E_{<l}) + L\epsilon_{\mathrm{floor}} = E_{\le L} - E_{<1} + L\epsilon_{\mathrm{floor}} = b_{\mathrm{macro}}.
\end{equation}
Dividing by $a_{\mathrm{macro}} > 0$ (positive since $\tilde{r}\neq 0$ and $\Sigma_{\le L}^{-1}\succ 0$) gives $\sum_{l=1}^L (\lRG_l)^{-1} = b_{\mathrm{macro}}/a_{\mathrm{macro}} = \lambda_{\mathrm{macro}}^{-1}$, and multiplying each $\lRG_l$ by the common positive factor $d_{\mathrm{macro}}/N_{\mathrm{obs}} > 0$ (positive since $\tr(K_{\le L}) > 0$) yields the second identity in~\eqref{eq:ward_both}.
\end{proof}

\begin{remark}[Macroscopic Scaling Without Depth Dilution]\label{rem:macro_vs_local_dof}
If one instead multiplied each layer by its incremental trace $d_l^{\mathrm{eff}}/N_{\mathrm{obs}} := \tr(S_{\le l,\delta} - S_{<l,\delta})/N_{\mathrm{obs}}$, then because $\sum_{l=1}^L d_l^{\mathrm{eff}} = d_{\mathrm{macro}} < N_{\mathrm{obs}}$, the average prefactor would decay artificially as $O(1/L)$ with network depth even at full interpolation ($d_{\mathrm{macro}} \to N_{\mathrm{obs}}$). Using the shared macroscopic factor $d_{\mathrm{macro}}/N_{\mathrm{obs}}$ in~\eqref{eq:rg_lambda} recovers the leading-order rule from Theorem~\ref{thm:gcv} ($\frac{d}{N}\frac{a}{b}$) at $L=1$ and approaches $\lRG_l$ as $d_{\mathrm{macro}}/N_{\mathrm{obs}}\to1$, preserves unweighted harmonic conservation~\eqref{eq:ward_both}, and requires only a single matrix inverse at $l=L$.
\end{remark}

\begin{algorithm}[!htbp]
\caption{RG-GLOO: Online Layer-Wise Regularization}
\label{alg:rg_gloo}
\small
\begin{algorithmic}[1]
\REQUIRE Model $f_\theta$ with $L$ 2D+ decay weight layers $\{W_l\}_{l=1}^L$ ($p_l = |W_l|$, 1D gains and biases unpenalized, Lemma~\ref{lem:norm_null}), optimizer (\texttt{SGD}: $\mu_l = \tau_l$, or \texttt{AdamW}: $\mu_l = \tau_l/\bar{d}_l$, Section~\ref{sec:adamw}), refresh interval $K (= 50)$ steps, defaults $\delta_0 = 10^{-4}$, $c_\delta = 0.02$, $\epsilon_{\mathrm{floor}} = 10^{-6}$, and exponential moving average (EMA) $\beta_{\mathrm{EMA}} = 0.8$.
\ENSURE Trained parameters $\theta$ and adaptive per-layer weight decays $\{\bar{\lambda}_{\mathrm{WD},l}\}_{l=1}^L$.
\FOR{training step $t = 1, 2, \dots, T$ on minibatch $\mathcal{B}_t$ ($100\%$ training set, $0\%$ validation split)}
    \IF{$t > T_{\mathrm{warm}}$ \textbf{and} $t \bmod K = 0$}
        \STATE \textbf{1. Backward Gram \& CPU Offload ($l = L \downarrow 1$):} On $B_{\mathrm{eff}}$ training samples, form lumped-tail Bregman residual $\tilde{r} \in \R^{N_{\mathrm{obs}}}$ (Proposition~\ref{prop:lumped_bregman}, Appendix~\ref{app:implementation}) and mean softmax uncertainty $\bar{h}_t = \frac{1}{B_{\mathrm{eff}}}\sum_{i=1}^{B_{\mathrm{eff}}}(1 - \|p_i\|_2^2) \in [0,1]$. Backpropagate $m_{\mathrm{eff}}$ whitened output directions to compute radial-gauge $K_l \in \R^{N_{\mathrm{obs}}\times N_{\mathrm{obs}}}$ and $\tr(F_l^{\mathrm{gauge}})$ via Proposition~\ref{prop:gram} and~\eqref{eq:radial_gauge_def} (Appendix~\ref{app:implementation}), offload $K_l$ to host RAM, and free GPU $K_l$.
        \STATE \textbf{2. Input-to-Output RG Sweep ($l = 1 \uparrow L$):} Initialize $K_{\le 0} = 0$, $E_{\le 0} = 0$, and $\delta_{\mathrm{eff}} = \max(\delta_0, c_\delta \sum_{l=1}^L \tr(K_l)/N_{\mathrm{obs}})$. For $l = 1 \uparrow L$ (placing skip shortcuts immediately before residual convolutions in each block), stream $K_l$ to GPU, update $K_{\le l} = K_{\le l-1} + K_l$, solve $\Sigma_{\le l} v = \tilde{r}$ ($\Sigma_{\le l} = K_{\le l} + \delta_{\mathrm{eff}}I_{N_{\mathrm{obs}}}$) via Cholesky, set $E_{\le l} = \|\tilde{r}\|_2^2 - \delta_{\mathrm{eff}}\tilde{r}^\top v$, and store $b_l^{\mathrm{eff}} = (E_{\le l} - E_{\le l-1}) + \epsilon_{\mathrm{floor}}$.
        \STATE \textbf{3. Closed-Form Layer Penalties:} Set $a_{\mathrm{macro}} = \|\tilde{r}\|_2^2 - E_{\le L}$ and $d_{\mathrm{macro}} = N_{\mathrm{obs}} - \delta_{\mathrm{eff}}\tr(\Sigma_{\le L}^{-1})$, then evaluate $\lWDl = \frac{d_{\mathrm{macro}}}{N_{\mathrm{obs}}}\frac{a_{\mathrm{macro}}}{b_l^{\mathrm{eff}}}\mu_l$ via~\eqref{eq:rg_lambda} for $l = 1, \dots, L$ (or scalar \textbf{GLOO-Global}, defined in Section~\ref{sec:adamw},~\eqref{eq:gloo_global_def}).
        \STATE \textbf{4. Cumulative Uncertainty-Gated EMA:} Update $W_t \leftarrow W_{t-1} + \bar{h}_t^2$, set $\eta_t^{\mathrm{EMA}} = \min\bigl((1 - \beta_{\mathrm{EMA}})\bar{h}_t,\, \bar{h}_t^2 / W_t\bigr)$, and update $\bar{\lambda}_{\mathrm{WD},l} \leftarrow (1 - \eta_t^{\mathrm{EMA}})\bar{\lambda}_{\mathrm{WD},l} + \eta_t^{\mathrm{EMA}}\lWDl$.
    \ENDIF
    \STATE Execute the optimizer step on $\mathcal{B}_t$. In the case of AdamW implementation, set decay to $\bar{\lambda}_{\mathrm{WD},l}/(1+\eta_t\bar{\lambda}_{\mathrm{WD},l})$, giving $w_l(t+1)=q_lw_l(t)-\eta_tD_l^{-1}\hat m_l(t)$, $q_l=(1+\eta_t\bar{\lambda}_{\mathrm{WD},l})^{-1}$. The exact proximal variant instead multiplies the entire unregularized update by $q_l$ (Proposition~\ref{prop:adamw_exact}), and LLM implementation details are in Appendix~C.
\ENDFOR
\end{algorithmic}
\end{algorithm}

\subsection{AdamW Scale Alignment and GLOO-Global}\label{sec:adamw}

\subsubsection*{Conceptual Overview}
Decoupled AdamW \citep{loshchilov2019decoupled} is the standard optimizer for Vision Transformers, multimodal models, and large language models. Storing per-parameter first and second moments ($\hat{m}_l$ and $\hat{v}_l$) doubles optimizer state memory compared with momentum SGD, yet that extra state buys a major practical benefit: a single global learning rate $\eta_t$ and a single global weight decay $\lWD$ work remarkably well across layers whose widths and raw Fisher curvatures span several orders of magnitude. At the same time, switching the exact same network from SGD to AdamW may shift the optimal scalar weight decay $\lWD^*$ by orders of magnitude as documented in Experimental section ($4{,}000\times$ jump on CIFAR-10 ResNet-18 in Figure~\ref{fig:opt_shift}).

This subsection aims to shed light on both of these empirical behaviors by putting them into context of our preconditioned proximal GLOO framework. It further proceeds to construct a tuning-free scalar regularizer (\textbf{GLOO-Global},~\eqref{eq:gloo_global_def}) for decoupled AdamW optimization:
\begin{enumerate}
    \item \emph{Why optimal weight decay jumps from SGD to AdamW (Proposition~\ref{prop:adamw_exact}):} Converting the dimensionless Fisher penalty $\lambda_l^{\mathrm{RG\text{-}GCV}}$ into Euclidean weight decay multiplies by mean Fisher curvature $\tau_l = \tr(F_l)/p_l$ under SGD, whereas AdamW already divides updates by its root-second-moment preconditioner $D_l = \mathrm{diag}(\sqrt{\hat{v}_l} + \epsilon_{\mathrm{adam}})$. Matching the same trace penalty in the $D_l$-metric therefore divides $\tau_l$ by the mean preconditioner $\bar{d}_l = \tr(D_l)/p_l$, giving $\mu_l^{\mathrm{AdamW}} = \tau_l/\bar{d}_l$. Because minibatch averaging shrinks stochastic gradient scales as $1/\sqrt{B}$~\eqref{eq:app_sqrtB} so that $\bar{d}_l \ll 1$, dividing by $\bar{d}_l$ naturally boosts $\lWD$ by orders of magnitude relative to SGD.
    \item \emph{Why one global learning rate and weight decay work on uniform backbones (Proposition~\ref{prop:adamw_equalization}):} AdamW's preconditioning $\hat{m}_l$ by $D_l^{-1}$ normalizes each layer's step size, allowing one global learning rate $\eta_t$ to move layers of very different gradient scales at comparable speed. Across uniform residual stages of width $C_l$, the scalings $\tau_l \propto C_l^{-2}$, $\bar{d}_l \propto C_l^{-1}$, and $b_l^{\mathrm{eff}} \propto C_l^{-1}$ make $\lambda_l^{\mathrm{RG\text{-}GCV}} \propto C_l$ cancel against $\tau_l/\bar{d}_l \propto C_l^{-1}$, aligning $\lWDl^{\mathrm{AdamW}}$ across stages~\eqref{eq:app_width_cancel}. Splitting explained signal equally ($b_l^{\mathrm{eff}} = b_{\mathrm{macro}}/L$) and taking the layer median of $\tau_l/\bar{d}_l$ yields scalar \textbf{GLOO-Global}~\eqref{eq:gloo_global_def} (evaluated in Section~\ref{sec:exp}), while full layer-wise \textbf{RG-GLOO} retains separate penalties for heterogeneous modules.
    \item \emph{Additional stability: Bounded proximal shrinkage across step sizes:} Solving the $D_l$-metric proximal update~\eqref{eq:app_adam_prox} replaces forward-Euler decay $1 - \eta_t\lWD$ with the contraction factor $(1 + \eta_t\lWD)^{-1} \in (0,1)$ for all $\eta_t, \lWD > 0$, while keeping the stationary balance $\hat{m}_l^* + \lWD D_l w_l^* = 0$ independent of $\eta_t$ (and reducing spherical angular norm sensitivity from $r_l^{-2}$ to $r_l^{-1}$, Section~\ref{sec:angular_dynamics}).
\end{enumerate}

\subsubsection*{Proximal Weight Decay and GLOO-Global}

\begin{proposition}[Preconditioned AdamW Conversion]\label{prop:adamw_exact}
Let $\eta_t>0$, $F_l\succeq0$, $\lambda_l^{\mathrm{RG\text{-}GCV}}\ge0$, and $D_l:=\mathrm{diag}(\sqrt{\hat v_l}+\epsilon_{\mathrm{adam}})\succ0$ on the updated coordinates. Given first moment $\hat m_l(t)$, define
\begin{equation}\label{eq:app_adam_prox}
    w_l(t+1) = \argmin_{w_l \in \R^{p_l}}\left\{ \bigl\langle \hat{m}_l(t),\, w_l - w_l(t)\bigr\rangle + \frac{1}{2\eta_t}\|w_l - w_l(t)\|_{D_l}^2 + \frac{1}{2}\lambda_l^{\mathrm{RG\text{-}GCV}}\,w_l^\top F_l\,w_l \right\},
\end{equation} and put $\tau_l:=\tr(F_l)/p_l$, $\bar d_l:=\tr(D_l)/p_l$, and $g_{\mathcal B,l}:=B^{-1}\sum_{i\in\mathcal B}s_{i,l}$. 

\noindent Then the following hold for the exact proximal update~\eqref{eq:app_adam_prox}:
\begin{enumerate}
    \item The unique trace-preserving scalar surrogate $F_l\approx\mu_lD_l$ has $\mu_l=\tau_l/\bar d_l$ and yields
\begin{equation}\label{eq:app_adamw_exact}
        w_l(t+1) = \frac{1}{1 + \eta_t\lWDl^{\mathrm{AdamW}}}\Bigl(w_l(t) - \eta_t D_l^{-1}\hat{m}_l(t)\Bigr), \qquad
        \lWDl^{\mathrm{AdamW}} := \lambda_l^{\mathrm{RG\text{-}GCV}}\,\frac{\tau_l}{\bar{d}_l}.
    \end{equation}
    For positive decay its shrinkage factor lies in $(0,1)$, with $\lWDl^{\mathrm{prox}}=\lWDl^{\mathrm{AdamW}}/(1+\eta_t\lWDl^{\mathrm{AdamW}})<1/\eta_t$. With $D_l$ and the coefficient frozen, its stationary equation is $\hat m_l^*+\lWDl^{\mathrm{AdamW}}D_lw_l^*=0$.
    \item As $\epsilon_{\mathrm{adam}}\to0$, $\tr(F_l)/\tr(D_l)$ is invariant to adjoining ``dead'' coordinates. Under a function-preserving rescaling $W_l\mapsto cW_l$ with consistently rescaled moment history, $\tau_l^{\mathrm{gauge}}/\bar d_l^{\mathrm{gauge}}=(\|W_l\|_F/r_{0,l})\tau_l/\bar d_l$ is invariant. Inverses are restricted to active coordinates in this limit.
    \item Assume i.i.d.\ minibatches, a stationary gradient law, $\hat v_{l,j}=\E[g_{\mathcal B,l,j}^2]$, $\|\E[s_{i,l}]\|_2^2\ll B^{-1}\tr(\mathrm{Cov}(s_{i,l}))$, and $\tr(\mathrm{Cov}(s_{i,l}))=\sigma_r^2\tr(F_l)$. Then $\bar d_l\le\sqrt{p_l^{-1}\E\|g_{\mathcal B,l}\|_2^2}+\epsilon_{\mathrm{adam}}\approx\sqrt{\sigma_r^2\tau_l/B}$, and
\begin{equation}\label{eq:app_sqrtB}
        \frac{\tau_l}{\bar{d}_l} \,\gtrsim\, \sqrt{\frac{B}{\sigma_r^2}}\,\sqrt{\tau_l}.
    \end{equation}
\end{enumerate}
\end{proposition}
\begin{proof}
Following proximal learning theory, setting the gradient of the strictly convex quadratic objective in~\eqref{eq:app_adam_prox} to zero gives
\begin{equation}
    \hat{m}_l(t) + \frac{1}{\eta_t}D_l\bigl(w_l(t+1) - w_l(t)\bigr) + \lambda_l^{\mathrm{RG\text{-}GCV}} F_l\,w_l(t+1) = 0.
\end{equation}
Left-multiplying by $\eta_t D_l^{-1}$ yields $(I_{p_l} + \eta_t\lambda_l^{\mathrm{RG\text{-}GCV}} D_l^{-1} F_l)w_l(t+1) = w_l(t) - \eta_t D_l^{-1}\hat{m}_l(t)$. Requiring the scalar proportionality $F_l \approx \mu_l D_l$ to preserve the exact trace $\tr(F_l) = \mu_l \tr(D_l)$ uniquely fixes $\mu_l = \frac{\tr(F_l)}{\tr(D_l)} = \frac{\tau_l}{\bar{d}_l}$ ($D_l^{-1}F_l \approx \frac{\tau_l}{\bar{d}_l}I_{p_l}$), yielding~\eqref{eq:app_adamw_exact}. 

Setting $w_l(t+1) = w_l(t) = w_l^*$ in~\eqref{eq:app_adamw_exact} cancels $\eta_t > 0$ identically to give $\hat{m}_l^* + \lWDl^{\mathrm{AdamW}} D_l w_l^* = 0$, while $(1 + \eta_t\lWDl^{\mathrm{AdamW}})^{-1} \in (0, 1)$ holds unconditionally for all $\eta_t > 0$, proving Claim~(1).

For Claim~(2), dimensional analysis follows immediately from $s_{i,l} = \nabla_{w_l} l_i$ ($[\bar{d}_l] = \mathrm{loss}/\mathrm{param}$) and $F_l = \frac{1}{B_{\mathrm{eff}}}\tilde{\JJ}_l^\top\tilde{\JJ}_l$ ($[\tau_l] = \mathrm{loss}/\mathrm{param}^2$). Appending $q$ identically ``dead'' coordinates, i.e., such that $F_{l,jj} = d_{l,j} = 0$, leaves both $\tr(F_l)$ and $\tr(D_l)$ unchanged, whereas coordinate-wise ratios would divide $0/0$. Under $W_l \mapsto c W_l$, $g_{\mathcal{B},l}(c W_l) = c^{-1} g_{\mathcal{B},l}(W_l)$ scales $\bar{d}_l$ by $c^{-1}$ (as $\epsilon_{\mathrm{adam}}\to0$, with moment history transformed by the same constant rescaling), so $\bar{d}_l^{\mathrm{gauge}} = (\frac{\|c W_l\|_F}{r_{0,l}})\bar{d}_l(c W_l) = \bar{d}_l^{\mathrm{gauge}}(W_l)$ is strictly $c$-invariant.

For Claim~(3), i.i.d.\ minibatch averaging gives $\mathrm{Cov}(g_{\mathcal{B},l}) = \frac{1}{B}\mathrm{Cov}(s_{i,l})$. When stochastic variance dominates the mean gradient, $\sum_{j=1}^{p_l}\E[g_{\mathcal{B},l,j}^2] \approx \frac{1}{B}\tr(\mathrm{Cov}(s_{i,l})) = \frac{\sigma_r^2}{B}p_l\tau_l$. Applying Jensen's inequality to the concave square-root function across $j=1,\dots,p_l$ gives $\frac{1}{p_l}\sum_{j=1}^{p_l}\sqrt{\E[g_{\mathcal{B},l,j}^2]} \le \sqrt{\frac{1}{p_l}\sum_{j=1}^{p_l}\E[g_{\mathcal{B},l,j}^2]} \approx \sqrt{\frac{\sigma_r^2}{B}}\sqrt{\tau_l}$, which inverts to~\eqref{eq:app_sqrtB}.
\end{proof}

Proposition~\ref{prop:adamw_exact} clarifies both the units and the magnitude of AdamW's weight-decay conversion. Approximating $F_l$ by $\mu_l D_l$ with $\mu_l = \tau_l/\bar{d}_l$ preserves the layer's total Fisher trace while reducing the matrix proximal step~\eqref{eq:app_adam_prox} to a simple scalar contraction (and recovers the exact matrix step whenever $F_l$ is proportional to $D_l$). 

Because the preconditioned direction $u_l := D_l^{-1}\hat{m}_l(t)$ is dimensionless, the step size $\eta_t$ carries units of $\mathrm{param}$, whereas $[\tau_l] = \mathrm{loss}/\mathrm{param}^2$ and $[\bar{d}_l] = \mathrm{loss}/\mathrm{param}$ give $\lWDl^{\mathrm{AdamW}}$ units of $\mathrm{param}^{-1}$, making $\eta_t\lWDl^{\mathrm{AdamW}}$ dimensionless inside $(1 + \eta_t\lWDl^{\mathrm{AdamW}})^{-1}$. Moreover, relative to SGD's factor $\tau_l$, dividing by $\bar{d}_l$ in~\eqref{eq:app_sqrtB} amplifies the decay coefficient by $\sqrt{B}/(\sigma_r\sqrt{\tau_l})$ (contributing $\sqrt{128}\approx 11.3$ from batch averaging at $B=128$, alongside the small curvature and noise scales estimated online by AdamW's exponential moving averages).

\vskip 0.5em
If one implemented the exact proximal step~\eqref{eq:app_adamw_exact} directly, the contraction $q_l := (1 + \eta_t\lWDl)^{-1}$ would multiply the entire unregularized iterate as $w_l(t+1) = q_l(w_l(t) - \eta_t u_l)$, which requires modifying the optimizer's internal update rule. Instead, to use unmodified off-the-shelf AdamW via its decoupled weight-decay parameter (which updates $w \leftarrow (1 - \eta_t\lambda_{\mathrm{opt}})w - \eta_t u_l$, as in our vision experiments), we set $\lambda_{\mathrm{opt},l} = \lWDl/(1 + \eta_t\lWDl)$ so that $1 - \eta_t\lambda_{\mathrm{opt},l} = q_l$, applying the GLOO contraction $q_l$ directly to the weights, $w_l(t+1) = q_l w_l(t) - \eta_t u_l$. These two approaches differ only at second order in step size, by $-\eta_t(1 - q_l)u_l = O(\eta_t^2\lWDl\|u_l\|_2)$ at fixed decay, with stationary balance $\hat{m}_l^* + [\lWDl/(1 + \eta_t\lWDl)]D_l w_l^* = 0$.

Building on this preconditioned update, Proposition~\ref{prop:adamw_equalization} next explains why a single global learning rate and weight decay align both steady-state weight norms and converted RG-GLOO penalties across layers of different widths.

\begin{proposition}[Scale Alignment under AdamW]\label{prop:adamw_equalization}
Consider $w_l(t+1)=(1+\eta_t\lWD)^{-1}(w_l(t)-\eta_tD_l^{-1}\hat m_l(t))$ with $\lWD>0$, $D_l\succ0$ frozen within each step, and $u_l:=D_l^{-1}\hat m_l$. Then the following hold:
\begin{enumerate}
    \item The update solves the local subproblem with linear loss direction $\hat m_l$, metric $D_l$, and penalty $\frac{\lWD}{2}w_l^\top D_lw_l$. A constant scaling of the gradient history by $\gamma_l>0$ leaves $u_l$ invariant when $\epsilon_{\mathrm{adam}}=0$. In any stationary regime with fixed $\eta_t=\eta$, $\E\langle w_l,u_l\rangle=0$, and $v_l:=\E\|u_l\|_2^2/p_l$,
    \[
        \frac{\E\|w_l\|_2^2}{p_l}=\frac{\eta v_l}{\lWD(2+\eta\lWD)},
    \]
    so uniform bounds $0 < v_{\min} \le v_l \le v_{\max} < \infty$ keep $\E\|w_l\|_2^2/p_l$ bounded within a layer-independent interval.
    \item Suppose residual stages of channel widths $C_l > 0$ satisfy $p_l = \kappa_p C_l^2$, $\tr(F_l) = \kappa_F$, $\bar{d}_l = \kappa_d\sqrt{\sigma_r^2\tau_l/B}$, and $b_l^{\mathrm{eff}} = b_{\mathrm{macro}}C_l^{-1}/\sum_{k=1}^L C_k^{-1}$ with positive stage-independent constants $\kappa_p,\kappa_F,\kappa_d,B,\sigma_r^2 > 0$. Then the channel width $C_l$ cancels in the converted decay:
\begin{equation}\label{eq:app_width_cancel}
        \lWDl^{\mathrm{AdamW}}
        = \underbrace{\lambda_{\mathrm{macro}}^{\mathrm{GCV}}\Bigl(\sum_{k=1}^L C_k^{-1}\Bigr) C_l}_{\lambda_l^{\mathrm{RG\text{-}GCV}}}
        \cdot
        \underbrace{\frac{1}{\kappa_d}\sqrt{\frac{B\kappa_F}{\sigma_r^2\kappa_p}}\,C_l^{-1}}_{\tau_l/\bar{d}_l}
        = \frac{\lambda_{\mathrm{macro}}^{\mathrm{GCV}}}{\kappa_d}\sqrt{\frac{B\kappa_F}{\sigma_r^2\kappa_p}}\sum_{k=1}^L C_k^{-1},
    \end{equation}
    and if each stage relation holds up to uniform factors in $[c_-, c_+]$ ($0 < c_- \le c_+ < \infty$), then $\lWDl^{\mathrm{AdamW}}$ remains bounded between positive constants independent of $C_l$. More generally, $\lWDl^{\mathrm{AdamW}}$ is identical across layers $l=1,\dots,L$ whenever $(\tau_l/\bar{d}_l)/b_l^{\mathrm{eff}}$ is constant across layers.
\end{enumerate}
\end{proposition}
\begin{proof}
Setting the gradient of $\langle\hat m_l(t),w_l-w_l(t)\rangle+\|w_l-w_l(t)\|_{D_l}^2/(2\eta_t)+(\lWD/2)w_l^\top D_lw_l$ to zero yields $(1+\eta_t\lWD)w_l(t+1)=w_l(t)-\eta_tD_l^{-1}\hat m_l(t)$, and multiplying the gradient history by $\gamma_l > 0$ scales both $\hat{m}_l$ and $D_l$ by $\gamma_l$ (at $\epsilon_{\mathrm{adam}}=0$), leaving $u_l = D_l^{-1}\hat{m}_l$ unchanged. Taking expected squared Euclidean norms at stationarity ($\E\|w_l(t+1)\|_2^2 = \E\|w_l(t)\|_2^2 = \E\|w_l\|_2^2$) gives
\[
    [(1+\eta\lWD)^2-1]\E\|w_l\|_2^2
    =-2\eta\E\langle w_l,u_l\rangle+\eta^2\E\|u_l\|_2^2.
\]
Using $(1+\eta\lWD)^2 - 1 = \eta\lWD(2+\eta\lWD)$, $\E\langle w_l, u_l\rangle = 0$, and $v_l = \E\|u_l\|_2^2/p_l$ yields the stationary radius formula, which maps $[v_{\min}, v_{\max}]$ linearly into a common positive interval across layers.

For Claim~(2), substituting $\tau_l = \tr(F_l)/p_l = (\kappa_F/\kappa_p)C_l^{-2}$ into $\bar{d}_l = \kappa_d\sqrt{\sigma_r^2\tau_l/B}$ and substituting $b_l^{\mathrm{eff}}$ into $\lambda_l^{\mathrm{RG\text{-}GCV}} = (d_{\mathrm{macro}}/N_{\mathrm{obs}})(a_{\mathrm{macro}}/b_l^{\mathrm{eff}})$ gives
\[
    \frac{\tau_l}{\bar{d}_l} = \frac{1}{\kappa_d}\sqrt{\frac{B\kappa_F}{\sigma_r^2\kappa_p}}\,C_l^{-1}, \qquad
    \lambda_l^{\mathrm{RG\text{-}GCV}} = \lambda_{\mathrm{macro}}^{\mathrm{GCV}}\Bigl(\sum_{k=1}^L C_k^{-1}\Bigr)C_l.
\]
Multiplying these two factors cancels $C_l \cdot C_l^{-1} = 1$ to yield~\eqref{eq:app_width_cancel}, and preserves positive $C_l$-independent two-sided bounds whenever the four stage inputs vary within $[c_-, c_+]$. Finally,~\eqref{eq:rg_lambda} gives $\lWDl^{\mathrm{AdamW}} = (d_{\mathrm{macro}}a_{\mathrm{macro}}/N_{\mathrm{obs}})[(\tau_l/\bar{d}_l)/b_l^{\mathrm{eff}}]$, which is identical across layers whenever $(\tau_l/\bar{d}_l)/b_l^{\mathrm{eff}}$ is constant.
\end{proof}

\paragraph{Global regularization.}
Proposition~\ref{prop:adamw_equalization} identifies width, moment, and signal-allocation conditions that align the converted layer penalties. Approximating layer signal contributions uniformly by $b_l^{\mathrm{eff}}=b_{\mathrm{macro}}/L$ gives $\lambda_l^{\mathrm{RG\text{-}GCV}}=L\lambda_{\mathrm{macro}}^{\mathrm{GCV}}$ preserves $(\sum_l(L\lambda_{\mathrm{macro}}^{\mathrm{GCV}})^{-1})^{-1}=\lambda_{\mathrm{macro}}^{\mathrm{GCV}}$ in~\eqref{eq:ward_both}. Aggregating the conversion ratios across layers by their median defines \textbf{GLOO-Global}:
\begin{equation}\label{eq:gloo_global_def}
        \lambda_{\mathrm{WD,global}}^{\mathrm{AdamW}} := L\,\lambda_{\mathrm{macro}}^{\mathrm{GCV}}\,\mathrm{median}_{1\le l\le L}\!\left(\frac{\tau_l}{\bar{d}_l}\right).
    \end{equation}
This construction selects one global decay coefficient online and explains why a shared coefficient can work well on uniform backbones. Section~\ref{sec:exp} evaluates predictive performance and compute, while layer-wise RG-GLOO retains separate coefficients for heterogeneous modules.

\subsection{Angular Dynamics on Scale-Invariant Normalized Layers}\label{sec:angular_dynamics}

\subsubsection*{Conceptual Overview}
How weight decay interacts with normalization depends on where normalization layers sit relative to linear or convolutional maps. Modern residual architectures typically place LayerNorm, RMSNorm, or pre-activation BatchNorm before each linear or convolutional map inside a residual branch (pre-norm residual blocks),
\begin{equation}\label{eq:modern_norm_before}
    h_{\mathrm{next}} = h + W_{\mathrm{out}}\,\sigma\bigl(W_{\mathrm{in}}\,\mathrm{Norm}(h)\bigr),
\end{equation}
as established for pre-activation ResNets by \citet{he2016identity} and for Transformers and large language models by \citet{pmlr-v119-xiong20b}. In~\eqref{eq:modern_norm_before}, rescaling $W_{\mathrm{in}} \mapsto c W_{\mathrm{in}}$ changes the scale entering a non-homogeneous nonlinearity $\sigma$ (such as attention softmax or GELU) and rescaling $W_{\mathrm{out}} \mapsto c W_{\mathrm{out}}$ changes the residual branch amplitude relative to the skip stream $h$. Thus weight norms directly shape the predictor in~\eqref{eq:modern_norm_before}, giving weight decay a direct capacity-control role.

By contrast, when BatchNorm, LayerNorm, or RMSNorm is placed immediately after a linear map without an intermediate skip addition, namely $u \mapsto \mathrm{Norm}(W_l u)$, positive homogeneity $\mathrm{Norm}(c W_l u) = \mathrm{Norm}(W_l u)$ makes the forward predictor invariant to the layer norm $r_l := \|W_l\|_F$, meaning that $f_{(c W_l, \theta_{-l})} = f_{(W_l, \theta_{-l})}$ for all $c > 0$ (Lemma~\ref{lem:norm_null}).

On such scale-invariant layers, weight decay no longer restricts the hypothesis class directly and instead acts through the effective angular step size on the unit sphere $\| \hat{W}_l \|_F = 1$. Building on the spherical dynamics analysis of \citet{arora2019theoretical,li2020exponential}, Proposition~\ref{prop:bn_eff_lr} formalizes how radial weight rescaling governs the angular updates of SGD and AdamW. We evaluate this regime empirically in Section~\ref{sec:exp_postnorm} and discuss its practical implications and remedies in Section~\ref{sec:limitations}.

\subsubsection*{Spherical Update Scaling under SGD and AdamW}

\begin{proposition}[Angular Learning Rates]\label{prop:bn_eff_lr}
Let $W_l=r_l\hat W_l\ne0$, $r_l=\|W_l\|_F$, $\|\hat W_l\|_F=1$, and assume $f_{(cW_l,\theta_{-l})}=f_{(W_l,\theta_{-l})}$ for all $c>0$. Put $\hat g_l(\hat W_l):=\nabla_{W_l}\hat L_N(\hat W_l)$. Then:
\begin{enumerate}
    \item The gradient satisfies
\begin{equation}\label{eq:bn_inv_grad}
        \bigl\langle \hat{W}_l,\, \hat{g}_l(\hat{W}_l)\bigr\rangle = 0, \qquad
        \nabla_{W_l}\hat{L}_N(r_l \hat{W}_l) = \frac{1}{r_l}\,\hat{g}_l(\hat{W}_l).
    \end{equation}
    \item For SGD with $\eta_t\lWDl\ll1$, the leading angular learning rate is $\eta_t/r_l(t)^2$. With constant learning rate, decay, and frozen gradient magnitude, the leading-order stationary radius satisfies
\begin{equation}\label{eq:app_eff_lr}
            r_l^* = \left(\frac{\eta_t \|\hat{g}_l\|_F^2}{2\lWDl}\right)^{\!1/4}, \qquad
            \eta_{\mathrm{eff},l}^* := \frac{\eta_t}{(r_l^*)^2} = \frac{\sqrt{2\,\eta_t\,\lWDl}}{\|\hat{g}_l\|_F} \propto \sqrt{\eta_t\,\lWDl}.
        \end{equation}
    \item For AdamW with $\epsilon_{\mathrm{adam}}=0$, a constant radial rescaling of the entire gradient history scales $\hat m_l$ and $D_l$ equally, leaving $u_l:=D_l^{-1}\hat m_l$ invariant. On active coordinates, vectorize $W_l$ and put $P_l^\perp:=I-\hat W_l\hat W_l^\top$. For the proximal update~\eqref{eq:app_adamw_exact}, if $\eta_t\|u_l(t)\|_2/r_l(t)$ is small,
    \[
       \hat W_l(t+1)-\hat W_l(t)
       =-\frac{\eta_t}{r_l(t)}P_l^\perp u_l(t)
        +O\!\left(\frac{\eta_t^2\|u_l(t)\|_2^2}{r_l(t)^2}\right).
    \]
\end{enumerate}
\end{proposition}
\begin{proof}
Following \citet{arora2019theoretical}, differentiating $\hat{L}_N(c W_l, \theta_{-l}) = \hat{L}_N(W_l, \theta_{-l})$ with respect to $c$ at $c = 1$ gives $\langle W_l, \nabla_{W_l}\hat{L}_N(W_l)\rangle = 0$, and differentiating $\hat{L}_N(r_l \hat{W}_l, \theta_{-l}) = \hat{L}_N(\hat{W}_l, \theta_{-l})$ with respect to $W_l = r_l \hat{W}_l$ gives~\eqref{eq:bn_inv_grad}.

Following \citet{li2020exponential} for Part~(2), one SGD step gives $W_l(t+1) = (1 - \eta_t\lWDl)r_l(t)\hat{W}_l(t) - \frac{\eta_t}{r_l(t)}\hat{g}_l(t)$, whose projection onto $T_{\hat{W}_l(t)}\mathbb{S}^{p_l-1}$ yields $\hat{W}_l(t+1) - \hat{W}_l(t) = -\frac{\eta_t}{r_l(t)^2}\hat{g}_l(t) + O(\eta_t^2)$ with $\eta_{\mathrm{eff},l}(t) = \eta_t / r_l(t)^2$. Because $\hat{g}_l(t) \perp \hat{W}_l(t)$, Pythagoras gives
\begin{equation}
    r_l(t+1)^2 = (1 - \eta_t\lWDl)^2 r_l(t)^2 + \frac{\eta_t^2}{r_l(t)^2}\|\hat{g}_l(t)\|_F^2,
\end{equation}
whose fixed point $r_l(t+1)^2 = r_l(t)^2 = (r_l^*)^2$ for $\eta_t\lWDl \ll 1$ solves $2\eta_t\lWDl(r_l^*)^4 = \eta_t^2\|\hat{g}_l\|_F^2$ to yield~\eqref{eq:app_eff_lr}. For Part~(3), a constant rescaling of the gradient history multiplies $\hat m_l$ and $D_l$ by the same positive factor, leaving $u_l$ unchanged. The positive scalar proximal contraction cancels when normalizing the updated weight, so
\[
    \hat W_l(t+1)=\frac{r_l(t)\hat W_l(t)-\eta_t u_l(t)}
    {\|r_l(t)\hat W_l(t)-\eta_t u_l(t)\|_2}.
\]
The derivative of $v\mapsto v/\|v\|_2$ at $r_l\hat W_l$ is $P_l^\perp/r_l$, giving the stated expansion. For the decay-only implementation $W_l(t+1)=q_lW_l(t)-\eta_t u_l(t)$ with $q_l=(1+\eta_t\lWDl)^{-1}$, the corresponding leading coefficient is $\eta_t/(q_lr_l)$, which likewise retains radial dependence.
\end{proof}

Proposition~\ref{prop:bn_eff_lr} shows that on scale-invariant layers, weight decay acts indirectly by changing the angular learning rate through the weight norm $r_l$. Because AdamW cancels one inverse-radius factor ($1/r_l$ rather than $1/r_l^2$), it is less sensitive to radial drift than SGD, although exact cancellation in the parameter displacement requires a consistently rescaled moment history and $\epsilon_{\mathrm{adam}} = 0$. Section~\ref{sec:limitations} examines how this radial-angular coupling affects long-horizon training on post-normalized networks and details practical remedies.

%% file: sec4_related.tex
\section{Related Work}\label{sec:related}

We situate GLOO and RG-GLOO across five interconnected threads spanning statistical cross-validation, influence analysis and information geometry, Bayesian marginal-likelihood estimation and outer-loop HPO, modern weight-decay mechanics, and renormalization-group theory in deep learning.

\paragraph{Cross-Validation and Overparameterization.}
Split-free predictive risk estimation originates with leave-one-out cross-validation (LOOCV) \citep{stone1974cv}, Allen's exact linear-algebraic PRESS shortcut \citep{allen1974press}, and linear unlearning approximations \citep{Hansen_1996}, surveyed comprehensively by \citet{Arlot_2010}. Asymptotically, LOOCV coincides with AIC \citep{Akaike_1974,Stone_1977} and its misspecification-robust generalizations \citep{Konishi_1996}, while WAIC and Pareto-smoothed importance sampling extend LOO risk estimation to singular and hierarchical Bayesian models \citep{Watanabe2010,Gelman_2013,Vehtari_2016}. Whereas discrete information criteria compare fixed model hypotheses, continuous regularization paths are classically tuned in linear and spline smoothing via generalized cross-validation (GCV) \citep{Craven_1978,Golub_1979}, which replaces sample leverages by their average trace, enjoys asymptotic optimality \citep{Li1987}, and parallels generalized maximum likelihood (GML) \citep{Wahba_1985,Gu_1991}, although non-flat singular spectra require numerical search and can exhibit multiple local minima \citep{Kent_2000}. High-dimensional statistics has recently extended cross-validation into overparameterization: \citet{Bartlett_2020} characterized benign overfitting via effective covariance ranks, \citet{Hastie_2022} analyzed ridgeless least-squares interpolation across the double-descent threshold (where unregularized residual-over-leverage LOO formulas degenerate into $0/0$), \citet{pmlr-v130-patil21a} established uniform consistency of ridge GCV and LOOCV under proportional asymptotics, \citet{Ham_2024} studied transformation-invariant fitted-value shrinkage, and \citet{pronzato2025weighted} introduced weighted LOOCV for integrated squared error estimation. 

The GLOO method, instead of numerically evaluating candidate penalties along an outer grid, where unregularized GCV suffers from a $(1 - d/N)^2$ collapse at $d = N$, operates in Fisher-whitened coordinates to produce the penalty \emph{itself} in closed form: $\frac{d}{N}\frac{a}{b}$ is the leading-order approximation to the finite whitened-GCV optimum, with an $O(N^{-2})$ remainder for fixed $d$ and bounded $a/b$ (Theorem~\ref{thm:gcv}; see also centered linear empirical-Bayes $g$-priors, \citealp{Liang_2008}). The leading-order rule motivates the continuation $\min(d/N,1)(a/b)$ used for larger fitted dimensions.

\paragraph{Influence Functions and Information Geometry.}
Refit-free case-deletion analysis builds on Hampel's influence curve \citep{Hampel_1974}, Cook's leverage diagnostics \citep{Cook_1977}, Pregibon's one-step GLM updates \citep{pregibon1981logistic}, Efron's jackknife \citep{Efron_1982}, and algorithmic stability guarantees \citep{HardtRechtSinger2016}, brought into modern machine learning for black-box model attribution \citep{pmlr-v70-koh17a}, finite-sample Swiss Army infinitesimal jackknife bounds \citep{pmlr-v89-giordano19a}, and high-dimensional approximate LOO \citep{Rad_2020}. Independently, information geometry endows canonical exponential-family losses with dually flat $(\nabla^{(e)}, \nabla^{(m)})$ connections, Bregman Pythagorean projections, Fenchel-Young losses, and pullback Fisher-Rao or Gauss-Newton metrics \citep{Bregman_1967,Csiszar_1975,Amari_1982,Amari_1998,JMLR:v6:banerjee05b,martens2015optimizing,amari2016ig,JMLR:v21:17-678,blondel2020learning,Nielsen_2020,Nielsen_2023}. 

First-order influence expansions capture $O_p(N^{-1})$ score optimism ($\Opt$ in Proposition~\ref{prop:if_opt}), which vanishes identically at interpolation ($s_\beta(\hat{\theta}) \to 0$) even when out-of-sample error remains substantial \citep{Zhang_2021,Hastie_2022}. By $m$-projecting targets onto the LOO manifold (Figure~\ref{fig:gloo_geom}), GLOO decouples regularization from probabilistic priors and retains the positive second-order Fisher transport geometry, motivating a proximal surrogate using the averaged GLOO coefficient, with origin centering specified separately (Theorem~\ref{thm:proximal}, \citealp{Rockafellar_1976,Parikh_2014}).

\paragraph{Bayesian Evidence and Hyperparameter Search.}
Type-II maximum likelihood adapts weight-prior precisions iteratively from training data across Bayesian neural networks, relevance vector machines, Gaussian processes, and GLM $g$-priors \citep{MacKay_1992,tipping2001,rasmussen2006gp,Liang_2008}. Scalable linearized Laplace approximations recently extended marginal-likelihood hyperparameter optimization to deep networks \citep{pmlr-v139-immer21a,NEURIPS2021_a7c95857}, although \citet{pmlr-v162-antoran22a} demonstrated that stochastic gradients and scale-invariant normalization layers bias naive Laplace evidence unless tangent linear models are re-optimized. Consequently, deep-learning practice and modern AutoML frameworks \citep{Hutter2019AutoML} rely predominantly on validation-split HPO, including Random Search \citep{bergstra2012random}, GP-BO and TPE \citep{NIPS2011_86e8f7ab,NIPS2012_05311655,Garnett_2023}, multi-fidelity Hyperband, BOHB, and ASHA \citep{li2018hyperband,falkner2018bohb,MLSYS2020_a06f20b3}, or implicit-differentiation bilevel HPO \citep{pmlr-v108-lorraine20a}. 

Validation-based HPO forfeits training data, multiplies GPU hours across trials, and prematurely prunes strong weight decay under early stopping (Section~\ref{sec:exp_grid}), whereas Laplace evidence requires iterative log-determinant updates. GLOO and RG-GLOO use a closed-form projection ratio refreshed every $K$ steps, without reserving validation data for weight-decay selection; held-out evaluation data remain separate.

\paragraph{Weight Decay and Layer Scaling.}
Decoupled weight decay in AdamW \citep{loshchilov2019decoupled} is foundational to Vision Transformers \citep{pmlr-v139-touvron21a,hassani2021escaping,NEURIPS2021_ff1418e8} and LoRA/QLoRA LLM finetuning \citep{hu2022lora,NEURIPS2023_1feb8787}. Recent work reveals that modern weight decay acts largely through optimization dynamics rather than static $\ell_2$ norm constraints: under $0$-homogeneous normalization placed after linear layers, SGD weight decay governs an effective angular learning rate $\eta_{\mathrm{eff}} \propto \sqrt{\eta\lWD}$ \citep{arora2019theoretical,li2020exponential}, stabilizes multipass SGD and single-epoch \texttt{bfloat16} LLM training \citep{NEURIPS2024_29496c94}, and defines an exponential moving-average (EMA) timescale whose optimal $\lWD^*$ shifts systematically with model and dataset scale \citep{pmlr-v267-wang25b}. Concurrently, Heavy-Tailed spectral analysis has motivated layer-wise learning-rate temperature balancing \citep{NEURIPS2023_c8a4dd7d}, while moduli regularization enforces geometric hidden-state sparsification in recurrent networks \citep{mackey2025moduli}. 

Empirical AdamW scaling rules \citep{pmlr-v267-wang25b} still require an initial reference sweep and assign a single scalar across all layers. Our preconditioned proximal conversion $\mu_l \in \{\tau_l, \tau_l/\bar{d}_l\}$ (Section~\ref{sec:adamw}, Propositions~\ref{prop:adamw_exact} and~\ref{prop:adamw_equalization}) provides a mechanism for the observed SGD-to-AdamW decay-scale shift and conditional stage-width scale alignment, supplying scalar \textbf{GLOO-Global} and per-layer \textbf{RG-GLOO} online while cleanly diagnosing spherical normalization effects (Section~\ref{sec:limitations}).

\paragraph{Renormalization Group and Deep Learning.}
Wilson's renormalization group (RG) \citep{Wilson_1974,delamotte2004} coarse-grains coupled fluctuations across scales via sequential Gaussian/Schur marginalization \citep{Henderson_1981,Ouellette_1981} and field rescaling. Prior connections between RG or field theory and deep learning have studied mutual-information spin coarse-graining \citep{Koch_Janusz_2018}, infinite-width NTK limits \citep{NEURIPS2018_5a4be1fa}, finite-width effective field theories \citep{Roberts_2022}, and layer-by-layer Fisher information flow \citep{weimar2025fisher}. 

Rather than analyzing learned representations descriptively, RG-GLOO turns input-to-output Wilsonian Schur marginalization into an active, macro-scale invariant per-layer regularizer: radial gauge fixing plus successive layer-wise Schur marginalization resolves internal layer-rescaling gauges, enforces the Harmonic Ward Identity $\bigl(\sum_{l=1}^L (\lRG_l)^{-1}\bigr)^{-1} = \lambda_{\mathrm{macro}}$ (Lemma~\ref{lem:rg_scale_invariance}, Proposition~\ref{prop:rg_consistency}, Theorem~\ref{thm:rg}), and scales to $L = 393$ LLM adapter matrices with additional Gramian GPU memory independent of depth at fixed calibration size (Proposition~\ref{prop:gram}).

%% file: sec5_experiments.tex
\section{Empirical Evaluation}\label{sec:exp}

We evaluate GLOO, GLOO-Global, and RG-GLOO across five empirical questions, starting with single-layer generalized linear models ($L=1$, Questions~1 and~2, testing Section~\ref{sec:theory}) before moving to multi-layer deep networks ($L>1$, Questions~3--5, testing Section~\ref{sec:rg}). Specifically, we examine: (1) single-layer ridge readouts sweeping from under- to overparameterization on random and learned representations (Section~\ref{sec:exp_transition}), (2) single-layer GLMs across $30$ public tabular regression and classification benchmarks against numerical GCV, Empirical Bayes evidence maximization, and validation-split tuning (Section~\ref{sec:exp_tabular}), (3) deep-network optimizer adaptation considering SGD and AdamW, scalar GLOO-Global on uniform AdamW backbones, and end-to-end GPU hyperparameter optimization against multi-fidelity, Bayesian, random, and grid searches (Section~\ref{sec:exp_grid}), (4) layer-wise RG-GLOO across deep architectures from shallow MLPs and ConvNets to Vision Transformers, Conv-Transformer hybrids, and $4$-bit QLoRA finetuning of Llama-3.2 language models (Section~\ref{sec:exp_deep}), and (5) legacy post-normalized ConvNets under long-horizon SGD and AdamW to isolate the effect of normalization placement and angular step-size dynamics (Section~\ref{sec:exp_postnorm}). Dataset sources and full training protocols are documented in Appendix~\ref{app:datasets}.

\subsection{From Under- to Over-parameterization}\label{sec:exp_transition}
\paragraph{Question 1.} \emph{Can GLOO be applied in both under- and over-parameterized regimes, i.e., does $\frac{d}{N}\lGLOO$ accurately approximate GCV in the underparameterized regime ($d < N$), and does $\lGLOO = a/b$ extend reliably into the overparameterized regime ($d \ge N$)?}

\begin{figure}[!htbp]
    \centering
    \includegraphics[width=0.485\textwidth]{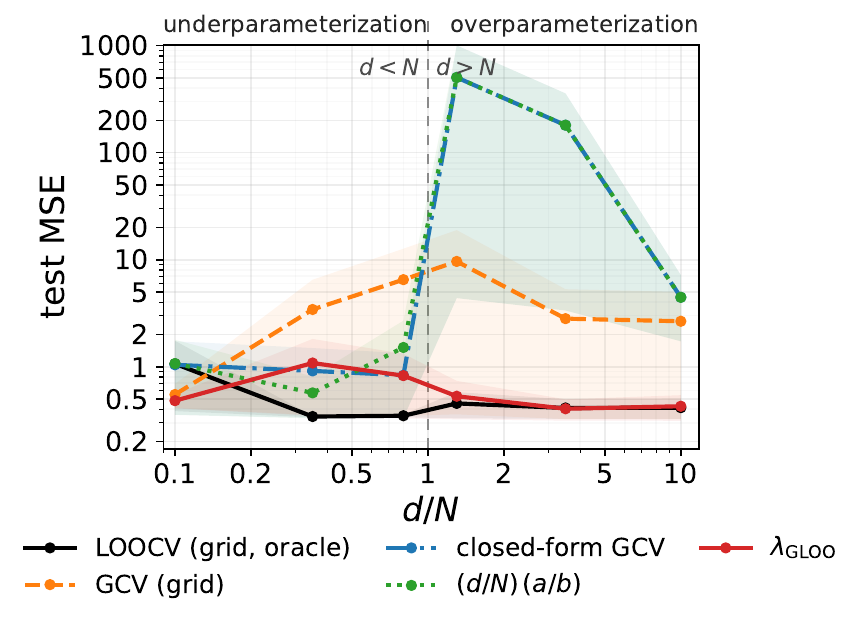}\hfill
    \includegraphics[width=0.485\textwidth]{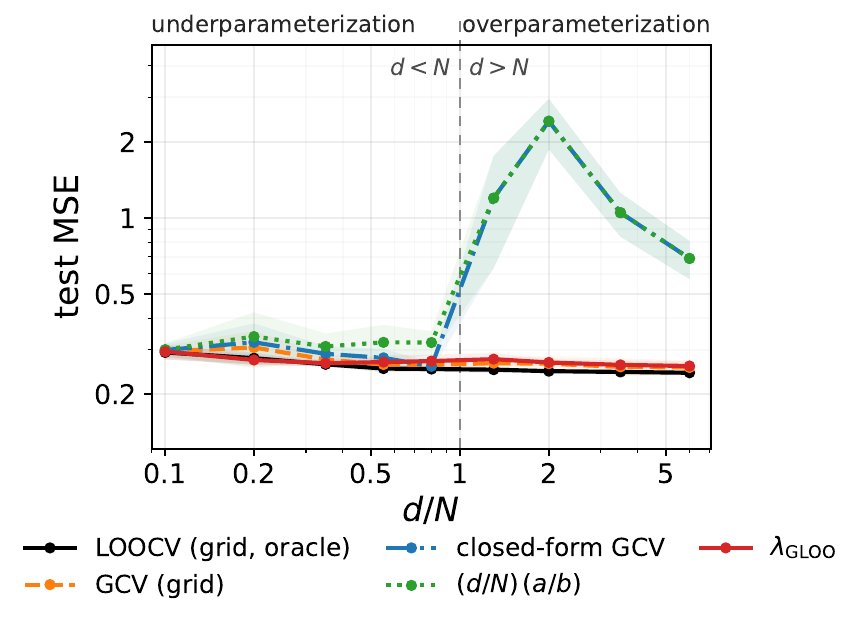}
    \caption{\textbf{Test error across the $d = N$ parameterization transition on California Housing.} Held-out test MSE (mean $\pm$ sd across seeds) of a linear ridge readout on random ReLU activations with fixed numerical floor $\delta > 0$ (left) and pretrained FFN activations with minibatch-SGD noise and $\delta = 0$ (right). Exact PRESS LOOCV and numerical GCV search a $40$-point $\lambda$-grid, whereas closed-form Fisher-whitened GCV~\eqref{eq:gcv_closed} (Theorem~\ref{thm:gcv}), its leading-order approximation $\frac{d}{N}(a/b)$ (both using noiseless projections), and $\lGLOO = a/b$ each require only a single evaluation with zero search. Both the $\delta$-floored and batch-noise variants keep $\lGLOO$ accurate across $d/N = 1$ and into overparameterization, whereas noiseless projection rules collapse above $d = N$.}
    \label{fig:transition}
\end{figure}

Validity across both regimes is particularly important for deep networks, where narrow early stems can be underparameterized ($p_l < N_{\mathrm{obs}} \ll N$) while wide intermediate blocks inside the same model are heavily overparameterized ($p_l \gg N \gg N_{\mathrm{obs}}$), and RG-GLOO handles both uniformly in output space (Definition~\ref{def:rg}, Remark~\ref{rem:macro_vs_local_dof}). At the single-block level, Theorem~\ref{thm:gcv} shows that $\frac{d}{N}(a/b)$ is a leading-order approximation to the interior Fisher-whitened GCV optimum below interpolation, whereas $\lGLOO = a/b$ remains well-defined into the overparameterized regime whenever its signal denominator is positive (Theorem~\ref{thm:gap}), even where first-order score optimism vanishes at interpolation (Proposition~\ref{prop:if_opt}). 
\paragraph{Experimental Design.} On standardized \textsc{California Housing} \citep{pace1997meaning} (subsampled to $N$ training rows), both panels of Figure~\ref{fig:transition} fit a linear ridge readout $\hat{y} = \Phi w$ from $d$-dimensional hidden activations $\Phi \in \R^{N \times d}$ to target outputs $y \in \R^N$ via ridge normal equations, evaluating each $\lambda$-selection rule by held-out test MSE. Varying width $d$ sweeps $d/N$ from $0.1$ into overparameterization (up to $10$, skipping $d/N = 1$), where generic activations span $\R^N$ and noiseless ($\lambda \to 0$) residuals vanish ($a \to 0$). The two panels test the two ways of keeping off-manifold residual energy $a > 0$ past $d = N$. The \emph{left panel} pushes inputs through a frozen, randomly initialized ReLU layer of width $d$ and computes $(a,b)$ analytically using a fixed numerical floor $\delta > 0$ (Remark~\ref{rem:general_spectrum}, Definition~\ref{def:rg}), whereas the \emph{right panel} extracts $d$-dimensional penultimate activations from a frozen pretrained ReLU feed-forward network (FFN) and reads $(a,b) = (\|y - \Phi w\|_2^2, \|\Phi w\|_2^2)$ from an unregularized readout trained by minibatch SGD ($\delta = 0$), relying solely on batch gradient noise (instead of the numerical floor in panel (a)) during training to prevent exact interpolation (Theorems~\ref{thm:gap} and~\ref{thm:proximal}).

\paragraph{Results.} Figure~\ref{fig:transition} confirms both theoretical regimes:
\begin{enumerate}
    \item \emph{Underparameterized validity ($d < N$, Theorem~\ref{thm:gcv}):} Below $d/N = 1$, closed-form $\lambda_{\mathrm{GCV}}^* = \frac{da}{b(N-d)-da}$~\eqref{eq:gcv_closed} and its leading-order rule $\frac{d}{N}\lGLOO$ closely track the $40$-point PRESS LOOCV oracle \citep{allen1974press} in both panels, extending empirically beyond the exact Fisher-whitened setting of Theorem~\ref{thm:gcv}.
    \item \emph{Overparameterized extension ($d > N$, Theorems~\ref{thm:gap} and~\ref{thm:proximal}):} Above $d/N = 1$, noiseless residuals vanish ($a \to 0$), causing unfloored closed-form GCV and $\frac{d}{N}(a/b)$ to collapse toward minimum-norm interpolation and spike in test error (while grid-searched GCV also degrades on random features as average leverages saturate). By contrast, $\lGLOO = a/b$ continues smoothly across $d/N = 1$ and tracks the PRESS LOOCV oracle throughout the overparameterized regime whether non-zero residual energy is maintained by a fixed numerical floor $\delta > 0$ (left, Remark~\ref{rem:general_spectrum}) or purely by minibatch-SGD gradient noise with $\delta = 0$ (right), where first-order score optimism vanishes at interpolation (Proposition~\ref{prop:if_opt}).
\end{enumerate}

\subsection{Tabular GLM Benchmarks}\label{sec:exp_tabular}
\paragraph{Question 2.} \emph{Does closed-form single-layer GLOO ($L=1$) match numerical GCV, Empirical Bayes evidence maximization, and holdout cross-validation in predictive accuracy while eliminating tuning overhead across diverse real-world datasets?}

\paragraph{Estimators and Tuning Baselines.}
We evaluate $30$ public datasets from UCI and OpenML \citep{Vanschoren_2014,JMLR:v22:19-920,sklearn}, comprising $19$ regression ($105{,}389$ total instances) and $11$ classification ($69{,}478$ total instances, with full statistics in Tables~\ref{tab:regression_datasets} and~\ref{tab:classification_datasets}), using $5$-fold cross-validation $\times$ $3$ random seeds ($15$ splits per dataset) on standardized features fit strictly within each training fold (subsampled to at most $400$ training rows per fold to induce a sharp finite-sample bias-variance trade-off). All methods share identical estimators, namely closed-form ridge with unpenalized intercept for regression ($R^2$ metric) and L-BFGS $\ell_2$-penalized multinomial logistic regression for classification (accuracy metric), and differ \emph{solely} in how $\lambda$ is chosen:
\begin{itemize}
    \item \textbf{GLOO (Ours):} Evaluates $\lGLOO = \|P_{\tilde{X}}^\perp\tilde{Y}\|_2^2 / \|P_{\tilde{X}}\tilde{Y}\|_2^2 = a/b$ (Corollary~\ref{cor:glm_gloo}) in closed form on the Fisher-whitened design in a single pass with zero grid search and zero validation split.
    \item \textbf{GCV:} Minimizes $\mathrm{GCV}(\lambda) = \frac{1}{N}\|\tilde{y} - S_\lambda\tilde{y}\|_2^2 / (1 - \frac{1}{N}\tr S_\lambda)^2$ via exact SVD scalar optimization (\texttt{SciPy} Brent search) for regression and IRLS deviance $/(N - \mathrm{df})^2$ grid search over $\lambda \in \{0, 10^{-8}, 10^{-6}, 10^{-5}, 10^{-4}, 10^{-3}, 10^{-2}, 10^{-1}, 1\}$ for classification \citep{Golub_1979}.
    \item \textbf{Evidence (Empirical Bayes):} Iterates MacKay's Type-II maximum-likelihood re-estimation $\lambda \leftarrow \gamma\|e\|_2^2 / ((N - \gamma)\|\hat{w}\|_2^2)$ ($\gamma = \tr S_\lambda$) to convergence for Gaussian ridge \citep{MacKay_1992}, and maximizes the Laplace log-evidence $\log p(\tilde{y}\mid\hat{w}) - \frac{\lambda}{2}\|\hat{w}\|_2^2 - \frac{1}{2}\log\det(X^\top W X + \lambda I)$ over the $\lambda$-grid for logistic classification.
    \item \textbf{Train-sel:} Holds out $20\%$ of each training fold as an internal validation split and selects $\lambda$ maximizing validation $R^2$ or accuracy over the candidate grid.
    \item \textbf{Test Oracle:} Selects $\lambda$ maximizing held-out \emph{test} score directly (an optimistic upper bound reported strictly for reference).
\end{itemize}

\begin{table}[!htbp]
\centering
\caption{Summary of the $30$-dataset single-layer GLM benchmark ($5$-fold cross-validation, CV, $\times$ $3$ seeds, with per-dataset scores in Table~\ref{tab:full_tabular}). \emph{Top:} For each dataset $k$, let $\Delta_k := \mathrm{score}_k(\mathrm{GLOO}) - \mathrm{score}_k(\text{baseline})$ be the signed mean-score difference ($R^2$ on regression, top-1 accuracy on classification). Win/Tie/Loss (W/T/L) counts datasets with $\Delta_k > \sigma_{\mathrm{pool},k}$, $|\Delta_k| \le \sigma_{\mathrm{pool},k}$, and $\Delta_k < -\sigma_{\mathrm{pool},k}$ using the $1\sigma$ pooled standard deviation (sd) across splits (describing score dispersion rather than formal hypothesis testing), and $\nu$ (\texttt{med}${\pm}$\texttt{IQR}) reports the cross-dataset median $\mathrm{med}_k(\Delta_k)$ paired with the interquartile range $\mathrm{IQR} = Q_{0.75}(\Delta) - Q_{0.25}(\Delta)$. \emph{Bottom:} Mean per-fold runtime and multiplicative wall-clock speedup of GLOO (${\pm}$sd across seeds). The final column projects a $5$-fold CV cost equal to $5\times$ the single-split Train-sel cost.}
\label{tab:tabular_summary}
\footnotesize
\setlength{\tabcolsep}{0pt}
\begin{tabular*}{\textwidth}{@{\extracolsep{\fill}}lcccccc@{}}
\toprule
 & \multicolumn{2}{c}{\textbf{GLOO vs.\ GCV}} & \multicolumn{2}{c}{\textbf{GLOO vs.\ Evidence}} & \multicolumn{2}{c}{\textbf{GLOO vs.\ Train-sel}} \\
\cmidrule(lr){2-3}\cmidrule(lr){4-5}\cmidrule(lr){6-7}
\textbf{Suite} & W / T / L & $\nu$ (med$\pm$IQR) & W / T / L & $\nu$ (med$\pm$IQR) & W / T / L & $\nu$ (med$\pm$IQR) \\
\midrule
Overall ($30$) & $5 / 24 / 1$ & $+.000{\pm}.009$ & $5 / 24 / 1$ & $+.000{\pm}.007$ & $1 / 27 / 2$ & $-.000{\pm}.008$ \\
Regression ($19$) & $0 / 19 / 0$ & $+.000{\pm}.004$ & $0 / 19 / 0$ & $+.000{\pm}.003$ & $0 / 19 / 0$ & $+.000{\pm}.006$ \\
Classification ($11$) & $5 / 5 / 1$ & $+.006{\pm}.023$ & $5 / 5 / 1$ & $+.006{\pm}.023$ & $1 / 8 / 2$ & $-.002{\pm}.021$ \\
\bottomrule
\end{tabular*}\\[0.55em]
\begin{tabular*}{\textwidth}{@{\extracolsep{\fill}}lccccc@{}}
\toprule
\textbf{Suite} & \textbf{GLOO Time} & \textbf{vs.\ GCV} & \textbf{vs.\ Evidence} & \textbf{vs.\ Train-sel} & \textbf{vs.\ $5$-Fold CV (proj.)} \\
\midrule
Overall ($30$) & $10.4$\,ms & $20.5{\pm}0.8\times$ & $18.5{\pm}0.7\times$ & $7.5{\pm}0.2\times$ & $37.5\times$ \\
Regression ($19$) & $4.4$\,ms & $1.0{\pm}0.0\times$ & $1.1{\pm}0.0\times$ & $2.8{\pm}0.1\times$ & $14.0\times$ \\
Classification ($11$) & $20.8$\,ms & $\mathbf{27.5{\pm}0.6\times}$ & $\mathbf{24.7{\pm}0.5\times}$ & $\mathbf{9.2{\pm}0.1\times}$ & $\mathbf{46.0\times}$ \\
\bottomrule
\end{tabular*}
\end{table}

\begin{table}[!htbp]
\centering
\caption{Complete $30$-dataset single-layer GLM benchmark (coefficient of determination $R^2$ for $19$ regression tasks and accuracy for $11$ classification tasks, reporting mean $\pm$ sample standard deviation, sd, across $5$-fold CV $\times$ $3$ seeds). Bold marks row-best among methods that do not use test data (GLOO, GCV, Evidence, Train-sel), whereas Test Oracle selects directly on held-out test data.}
\label{tab:full_tabular}
\scriptsize
\setlength{\tabcolsep}{0pt}
\begin{tabular*}{\textwidth}{@{\extracolsep{\fill}}llccccc@{}}
\toprule
\textbf{Dataset} & \textbf{$(N, d, m)$} & \textbf{GLOO (Ours)} & \textbf{GCV} & \textbf{Evidence} & \textbf{Train-sel} & \textbf{Test Oracle} \\
\midrule
\multicolumn{7}{@{}l}{\emph{Regression Benchmarks ($R^2$ metric, $19$ datasets)}} \\
\midrule
Linnerud Weight & $(20, 3, 1)$ & $-0.203{\pm}0.860$ & $-0.225{\pm}0.565$ & $-0.224{\pm}0.604$ & $\mathbf{-0.084{\pm}0.737}$ & $0.118{\pm}0.600$ \\
Yacht Hydrodynamics & $(308, 6, 1)$ & $0.620{\pm}0.042$ & $0.623{\pm}0.040$ & $0.622{\pm}0.041$ & $\mathbf{0.625{\pm}0.039}$ & $0.626{\pm}0.034$ \\
Diabetes & $(442, 10, 1)$ & $0.443{\pm}0.049$ & $0.442{\pm}0.047$ & $\mathbf{0.445{\pm}0.049}$ & $0.440{\pm}0.044$ & $0.450{\pm}0.046$ \\
QSAR Toxicity & $(546, 8, 1)$ & $0.463{\pm}0.068$ & $0.462{\pm}0.068$ & $0.459{\pm}0.065$ & $\mathbf{0.464{\pm}0.070}$ & $0.468{\pm}0.067$ \\
Energy Efficiency & $(768, 8, 1)$ & $\mathbf{0.907{\pm}0.010}$ & $\mathbf{0.907{\pm}0.010}$ & $\mathbf{0.907{\pm}0.010}$ & $0.906{\pm}0.009$ & $0.908{\pm}0.010$ \\
Concrete & $(1030, 8, 1)$ & $\mathbf{0.563{\pm}0.041}$ & $\mathbf{0.563{\pm}0.041}$ & $\mathbf{0.563{\pm}0.041}$ & $0.551{\pm}0.048$ & $0.571{\pm}0.028$ \\
Ames Housing & $(1460, 37, 1)$ & $0.735{\pm}0.135$ & $0.745{\pm}0.119$ & $0.744{\pm}0.121$ & $\mathbf{0.754{\pm}0.109}$ & $0.759{\pm}0.102$ \\
Airfoil Self-Noise & $(1503, 5, 1)$ & $\mathbf{0.517{\pm}0.034}$ & $\mathbf{0.517{\pm}0.034}$ & $\mathbf{0.517{\pm}0.034}$ & $0.514{\pm}0.034$ & $0.518{\pm}0.034$ \\
Wine Quality & $(1599, 11, 1)$ & $0.325{\pm}0.039$ & $0.331{\pm}0.033$ & $\mathbf{0.332{\pm}0.033}$ & $0.324{\pm}0.039$ & $0.338{\pm}0.028$ \\
Abalone & $(4177, 10, 1)$ & $\mathbf{0.501{\pm}0.022}$ & $\mathbf{0.501{\pm}0.022}$ & $\mathbf{0.501{\pm}0.021}$ & $0.477{\pm}0.047$ & $0.502{\pm}0.022$ \\
Friedman 1 & $(5000, 10, 1)$ & $\mathbf{0.719{\pm}0.017}$ & $0.718{\pm}0.017$ & $0.718{\pm}0.017$ & $0.716{\pm}0.021$ & $0.719{\pm}0.017$ \\
Friedman 2 & $(5000, 4, 1)$ & $\mathbf{0.864{\pm}0.008}$ & $\mathbf{0.864{\pm}0.008}$ & $\mathbf{0.864{\pm}0.008}$ & $\mathbf{0.864{\pm}0.008}$ & $0.865{\pm}0.007$ \\
Make Regression & $(5000, 20, 1)$ & $\mathbf{0.998{\pm}0.001}$ & $\mathbf{0.998{\pm}0.001}$ & $\mathbf{0.998{\pm}0.001}$ & $\mathbf{0.998{\pm}0.001}$ & $0.998{\pm}0.001$ \\
Superconductivity & $(10000, 81, 1)$ & $0.674{\pm}0.015$ & $\mathbf{0.685{\pm}0.011}$ & $0.672{\pm}0.012$ & $0.677{\pm}0.011$ & $0.685{\pm}0.010$ \\
Online News & $(10000, 58, 1)$ & $-0.824{\pm}2.652$ & $-0.063{\pm}0.166$ & $\mathbf{-0.038{\pm}0.117}$ & $-0.209{\pm}0.642$ & $-0.121{\pm}0.307$ \\
SGEMM GPU & $(10000, 14, 1)$ & $\mathbf{1.000{\pm}0.000}$ & $\mathbf{1.000{\pm}0.000}$ & $\mathbf{1.000{\pm}0.000}$ & $\mathbf{1.000{\pm}0.000}$ & $1.000{\pm}0.000$ \\
SARCOS & $(10000, 21, 1)$ & $\mathbf{0.405{\pm}0.016}$ & $0.404{\pm}0.017$ & $0.404{\pm}0.017$ & $0.400{\pm}0.017$ & $0.405{\pm}0.016$ \\
Bike Sharing Demand & $(17379, 16, 1)$ & $0.378{\pm}0.010$ & $0.381{\pm}0.009$ & $\mathbf{0.382{\pm}0.008}$ & $0.380{\pm}0.006$ & $0.382{\pm}0.007$ \\
California Housing & $(20640, 8, 1)$ & $\mathbf{0.156{\pm}0.911}$ & $0.057{\pm}0.965$ & $0.154{\pm}0.857$ & $0.028{\pm}1.021$ & $0.569{\pm}0.038$ \\
\midrule
\multicolumn{7}{@{}l}{\emph{Classification Benchmarks (Top-1 Accuracy metric, $11$ datasets)}} \\
\midrule
Iris & $(150, 4, 3)$ & $0.949{\pm}0.025$ & $\mathbf{0.971{\pm}0.031}$ & $\mathbf{0.971{\pm}0.031}$ & $0.967{\pm}0.031$ & $0.978{\pm}0.033$ \\
Wine & $(178, 13, 3)$ & $0.989{\pm}0.014$ & $0.983{\pm}0.014$ & $0.983{\pm}0.014$ & $\mathbf{0.990{\pm}0.014}$ & $0.994{\pm}0.012$ \\
Breast Cancer & $(569, 30, 2)$ & $\mathbf{0.979{\pm}0.006}$ & $0.960{\pm}0.018$ & $0.960{\pm}0.018$ & $0.968{\pm}0.016$ & $0.980{\pm}0.007$ \\
Statlog Vehicle & $(846, 18, 4)$ & $0.766{\pm}0.029$ & $0.778{\pm}0.036$ & $0.777{\pm}0.035$ & $\mathbf{0.790{\pm}0.030}$ & $0.798{\pm}0.032$ \\
Banknote Auth & $(1372, 4, 2)$ & $0.977{\pm}0.008$ & $\mathbf{0.992{\pm}0.006}$ & $\mathbf{0.992{\pm}0.006}$ & $\mathbf{0.992{\pm}0.006}$ & $0.993{\pm}0.005$ \\
Digits & $(1797, 64, 10)$ & $\mathbf{0.945{\pm}0.009}$ & $0.940{\pm}0.009$ & $0.940{\pm}0.009$ & $0.940{\pm}0.007$ & $0.949{\pm}0.009$ \\
MFeat Factors & $(2000, 216, 10)$ & $\mathbf{0.956{\pm}0.004}$ & $0.948{\pm}0.004$ & $0.948{\pm}0.004$ & $\mathbf{0.956{\pm}0.005}$ & $0.960{\pm}0.004$ \\
Spambase & $(4601, 57, 2)$ & $\mathbf{0.908{\pm}0.009}$ & $0.881{\pm}0.016$ & $0.881{\pm}0.016$ & $0.897{\pm}0.015$ & $0.912{\pm}0.009$ \\
Phoneme & $(5404, 5, 2)$ & $0.748{\pm}0.014$ & $\mathbf{0.751{\pm}0.012}$ & $\mathbf{0.751{\pm}0.012}$ & $0.744{\pm}0.023$ & $0.751{\pm}0.012$ \\
Letter & $(20000, 16, 26)$ & $0.625{\pm}0.011$ & $0.566{\pm}0.021$ & $0.566{\pm}0.021$ & $\mathbf{0.656{\pm}0.016}$ & $0.666{\pm}0.009$ \\
Adult & $(32561, 108, 2)$ & $0.818{\pm}0.010$ & $0.804{\pm}0.014$ & $0.804{\pm}0.014$ & $\mathbf{0.819{\pm}0.010}$ & $0.825{\pm}0.007$ \\
\bottomrule
\end{tabular*}
\end{table}

\paragraph{Results.}
Overall, Tables~\ref{tab:tabular_summary} and~\ref{tab:full_tabular} show that closed-form GLOO matches numerical GCV, Empirical Bayes (Evidence), and holdout validation (Train-sel) in predictive accuracy across the $30$ single-layer benchmarks while running substantially faster. 

To summarize accuracy across heterogeneous tasks without sensitivity to unbounded $R^2$ outliers, Table~\ref{tab:tabular_summary} reports for each baseline the signed per-dataset score gap $\Delta_k = \mathrm{score}_k(\mathrm{GLOO}) - \mathrm{score}_k(\text{baseline})$ via its cross-dataset median $\nu = \mathrm{med}_k(\Delta_k)$ and interquartile range $\mathrm{IQR} = Q_{0.75}(\Delta) - Q_{0.25}(\Delta)$ (the middle-$50\%$ spread across datasets), alongside Win/Tie/Loss (W/T/L) counts at the $1\sigma$ pooled standard deviation (sd) threshold across splits. 

Across all $30$ datasets, the median gap is $\nu = 0.000$ ($\mathrm{IQR} \in [0.007, 0.009]$), with zero losses on the $19$ regression tasks ($0/19/0$ W/T/L), $5/5/1$ W/T/L ($\nu = +0.006$, $\mathrm{IQR} = 0.023$) against GCV and Evidence on the $11$ classification tasks, and $1/8/2$ ($\nu = -0.002$, $\mathrm{IQR} = 0.021$) against Train-sel (high variance on \textsc{Linnerud Weight}, $N=20$, and \textsc{Online News} reflects the small-sample and high-leverage regimes discussed in Section~\ref{sec:limitations}).

In wall-clock runtime, GLOO ($4.4$\,ms per fold) ties SVD-based GCV ($1.0\times$) and Evidence ($1.1\times$) on linear ridge regression where analytic SVD shortcuts exist ($2.8\times$ faster than single-split Train-sel), whereas on iterative multinomial logistic classification ($20.8$\,ms) it runs $27.5\times$ faster than GCV, $24.7\times$ faster than Evidence, and $9.2\times$ faster than Train-sel ($20.5\times$, $18.5\times$, and $7.5\times$ faster overall across all $30$ tasks, and up to $46.0\times$ faster than projected $5$-fold CV). Because multi-layer deep networks admit no closed-form SVD shortcut and require a full multi-epoch GPU training run per candidate penalty, this computational advantage becomes even more pronounced in the deep learning experiments that follow (Sections~\ref{sec:exp_grid} and~\ref{sec:exp_deep}).

\subsection{Optimizer Adaptation and Hyperparameter Search in Deep Architectures}\label{sec:exp_grid}
\paragraph{Question 3.} \emph{Can online GLOO-Global and RG-GLOO in deep architectures adapt automatically across optimizers and replace weight-decay grid search, Bayesian optimization, and multi-fidelity early-stopping hyper-parameter tuning at lower wall-clock compute?}

\begin{figure}[!htbp]
    \centering
    \includegraphics[width=0.78\textwidth]{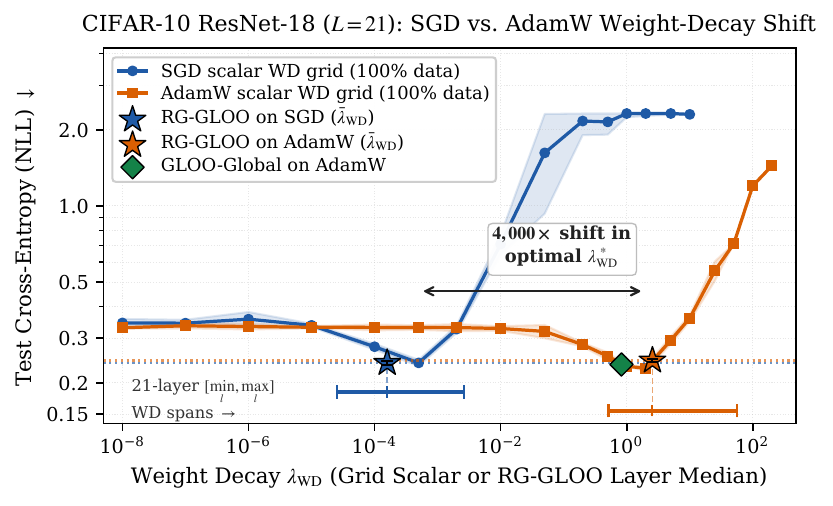}
    \caption{\textbf{Adaptive regularization for SGD  and AdamW.} Held-out test NLL ($\pm$sd, $n=3$ seeds, evaluated on the $10{,}000$ test images) of $40$-epoch step-LR CIFAR-10 ResNet-18 ($L=21$) models trained on the full $50{,}000$-image training set across scalar grids $\lWD \in [10^{-8}, 200]$: switching from SGD ($\eta = 0.1$, blue circles) to AdamW ($\eta = 3\times 10^{-4}$, orange squares) shifts the test-oracle grid minimum $\lWD^* = \argmin_{\lWD}\mathrm{Test\ NLL}$ by four orders of magnitude ($5.0\times 10^{-4} \to 2.0$). Calibrated strictly on training minibatches, RG-GLOO adapts regularization strength layer-wise (stars mark layer medians $\bar{\lambda}_{\mathrm{WD}}$, horizontal bottom bars show full $21$-layer $[\min_l, \max_l]$ spans), matching even SGD's test-oracle grid minimum ($0.239$ vs.\ $0.240$ NLL) and landing at $\bar{\lambda}_{\mathrm{WD}} = 2.56$ ($0.245$ NLL) on AdamW. Scalar GLOO-Global ($\lWD = 0.83$, green diamond) reaches $0.236$ NLL and $\mathbf{93.32\%}$ test accuracy (exceeding the test-NLL scalar oracle's $93.11\%$).}
    \label{fig:opt_shift}
\end{figure}

\begin{figure}[!htbp]
    \centering
    \includegraphics[width=0.78\textwidth]{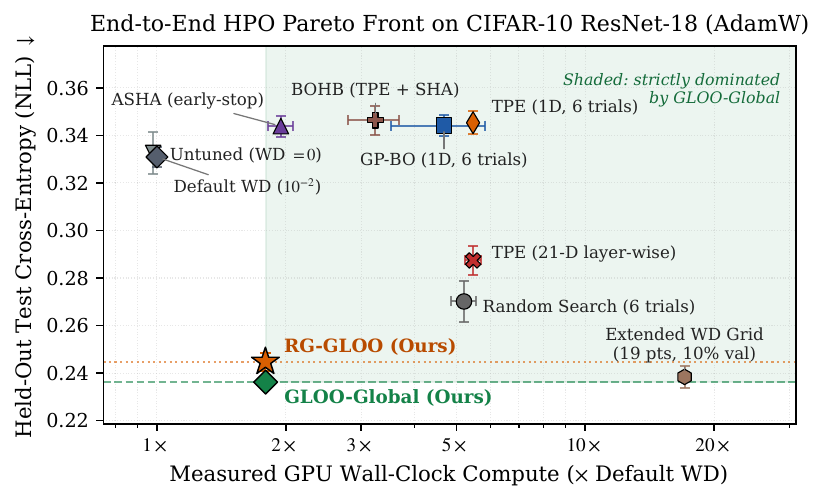}
    \caption{\textbf{End-to-end Pareto front on CIFAR-10 ResNet-18 (AdamW).} Held-out test cross-entropy NLL ($10{,}000$ test images) versus measured GPU wall-clock compute ($\times$ Default WD, mean $\pm$ sd across $n=3$ seeds). All outer-loop hyper parameter optimization (HPO) baselines train on $90\%$ of the training set ($45{,}000$ images) and select $\hat{\lambda}_{\mathrm{WD}} \in [10^{-8}, 200]$ by minimizing validation NLL on the $10\%$ validation split ($5{,}000$ images) with zero test leakage. Training once on all $50{,}000$ training images (calibrating $\lWD$ on training batches), tuning-free \textbf{GLOO-Global} ($0.236$ NLL, $\mathbf{93.32\%}$ Acc, $1.79\times$ cost) achieves lower test NLL and lower compute than every HPO baseline, including the $19$-point validation-selected grid ($17.05\times$ cost, $0.238$ NLL, green shaded region), at $9.5\times$ lower compute. Layer-wise \textbf{RG-GLOO} ($0.245$ NLL) likewise outperforms the evaluated Bayesian, random, and multi-fidelity searches.}
    \label{fig:hpo_pareto}
\end{figure}

\paragraph{Evaluation Protocols.}
We evaluate $40$-epoch step-LR CIFAR-10 \citep{krizhevsky2009learning,Torralba_2008} ResNet-18 ($L=21$, \citealp{he2016deep}, $\eta \times 0.1$ at Epoch~$30$, $n=3$ seeds) under two strictly separated protocols:
\begin{enumerate}
    \item \emph{Test-Oracle Grid Sweep (Figure~\ref{fig:opt_shift} \& Table~\ref{tab:deep_results}):} Every candidate scalar $\lWD \in [10^{-8}, 200]$ under SGD ($\eta=0.1$, $15$ points) and AdamW ($\eta=3\times 10^{-4}$, $19$ points) is trained on the full $50{,}000$-image training set and evaluated on the held-out $10{,}000$-image test set, reporting the \textbf{Test Oracle} minimum $\lWD^* = \argmin_{\lWD}\mathrm{Test\ NLL}$ ($0.240\pm.007$ NLL on SGD and $0.228\pm.005$ NLL on AdamW) selected directly on test labels.
    \item \emph{End-to-End Validation-Split HPO Benchmark (Figure~\ref{fig:hpo_pareto} \& Table~\ref{tab:main_overhead}):} Because deployable HPO does not use test data, all outer-loop HPO baselines, namely \textbf{ASHA} \citep{MLSYS2020_a06f20b3} ($9\to 3\to 1$ rungs at $\{4,13,40\}$ epochs), \textbf{BOHB} \citep{falkner2018bohb}, \textbf{Random Search} \citep{bergstra2012random}, Mat\'ern-$5/2$ \textbf{GP-BO} \citep{NIPS2012_05311655}, \textbf{1D TPE}, \textbf{21-D Layer-Wise TPE} \citep{NIPS2011_86e8f7ab} ($6$ trials), and the \textbf{19-Point Extended WD Grid}, partition the $50{,}000$ training images into $90\%$ train ($45{,}000$) and $10\%$ validation ($5{,}000$), train candidates on the $90\%$ split, select $\hat{\lambda}_{\mathrm{WD}} = \argmin\mathrm{Val\ NLL}$ on the validation split, and evaluate that validation-selected model on the held-out $10{,}000$-image test set alongside measured GPU wall-clock cost relative to Default WD ($10^{-2}$). By contrast, \textbf{GLOO-Global} and \textbf{RG-GLOO} require no validation split, train once on the full $50{,}000$-image training set (calibrating penalties strictly on training minibatches every $K=50$ steps), and are evaluated once on the same held-out test set.
\end{enumerate}
Because validation-selected HPO models are evaluated without a final full-data refit, Protocol~2 measures deployable end-to-end tuning cost and test accuracy without test leakage, whereas Protocol~1 supplies an optimistic Test Oracle selected on held-out test data.

\begin{table}[!htbp]
\centering
\caption{End-to-end GPU HPO benchmark on CIFAR-10 ResNet-18 ($L=21$, AdamW, $40$ epochs, $n=3$ seeds, evaluated on the held-out $10{,}000$-image test set). Outer-loop HPO methods train on $90\%$ of the training data and select $\hat{\lambda}_{\mathrm{WD}} \in [10^{-8}, 200]$ by minimizing validation NLL on the $10\%$ validation split, whereas GLOO-Global and RG-GLOO train once on the full training data and calibrate penalties on training minibatches.}
\label{tab:main_overhead}
\footnotesize
\setlength{\tabcolsep}{0pt}
\begin{tabular*}{\textwidth}{@{\extracolsep{\fill}}lccccc@{}}
\toprule
\textbf{Method} & \textbf{Val Split} & \textbf{Equiv.\ Ep.} & \textbf{Compute Cost} & \textbf{Test NLL $\downarrow$} & \textbf{Test Acc (\%) $\uparrow$} \\
\midrule
Untuned WD $= 0$ (ERM) & $0\%$ & $40$ & $0.98{\pm}0.01\times$ & $0.333{\pm}0.009$ & $92.00{\pm}0.15$ \\
Default WD ($10^{-2}$) & $0\%$ & $40$ & $1.00{\pm}0.00\times$ & $0.331{\pm}0.004$ & $92.12{\pm}0.08$ \\
\textbf{GLOO-Global (Ours)} & $0\%$ & $40$ & $1.79{\pm}0.00\times$ & $\mathbf{0.236{\pm}0.001}$ & $\mathbf{93.32{\pm}0.15}$ \\
\textbf{RG-GLOO (Ours)} & $0\%$ & $40$ & $1.79{\pm}0.00\times$ & $0.245{\pm}0.004$ & $92.34{\pm}0.07$ \\
ASHA (multi-fidelity early-stop) & $10\%$ & $81$ & $1.95{\pm}0.13\times$ & $0.344{\pm}0.004$ & $91.61{\pm}0.26$ \\
BOHB (TPE + Hyperband) & $10\%$ & $140$ & $3.24{\pm}0.45\times$ & $0.346{\pm}0.006$ & $91.86{\pm}0.10$ \\
GP-BO 1D ($6$ trials) & $10\%$ & $216$ & $4.68{\pm}1.16\times$ & $0.344{\pm}0.004$ & $91.72{\pm}0.19$ \\
Random Search ($6$ trials) & $10\%$ & $216$ & $5.21{\pm}0.34\times$ & $0.270{\pm}0.009$ & $92.25{\pm}0.64$ \\
TPE 1D ($6$ trials) & $10\%$ & $216$ & $5.47{\pm}0.10\times$ & $0.345{\pm}0.005$ & $91.82{\pm}0.29$ \\
TPE $21$-D Layer-Wise ($6$ trials) & $10\%$ & $216$ & $5.47{\pm}0.24\times$ & $0.287{\pm}0.006$ & $91.54{\pm}0.33$ \\
Full Extended WD Grid ($19$ pts) & $10\%$ & $684$ & $17.05{\pm}0.21\times$ & $0.238{\pm}0.005$ & $93.01{\pm}0.26$ \\
\bottomrule
\end{tabular*}
\end{table}

\paragraph{Results: Optimizer Adaptation and Pareto Front Leadership.}
In Figure~\ref{fig:opt_shift}, switching ResNet-18 from SGD to AdamW shifts the Test Oracle minimum $\lWD^*$ by \textbf{$4{,}000\times$} ($5.0\times 10^{-4}$ vs.\ $2.0$), causing SGD to collapse to $10.0\%$ random guessing ($>2.3$ NLL) if run at AdamW's optimal decay. Calibrated strictly from training batches with fixed GLOO defaults, the preconditioned conversion $\mu_l \in \{\tau_l, \tau_l/\bar{d}_l\}$ (Proposition~\ref{prop:adamw_exact}) shifts RG-GLOO's layer median $\bar{\lambda}_{\mathrm{WD}}$ automatically ($1.59\times 10^{-4}$ on SGD $\to$ $2.56$ on AdamW), matching even SGD's Test Oracle ($0.239\pm.005$ vs.\ $0.240\pm.007$) and achieving $0.245\pm.004$ NLL on AdamW, while scalar \textbf{GLOO-Global} ($\lWD = 0.83$, Proposition~\ref{prop:adamw_equalization}) reaches $0.236\pm.001$ NLL and $\mathbf{93.32\pm 0.15\%}$ test accuracy, exceeding even the Test Oracle's $93.11\pm 0.09\%$ accuracy (Table~\ref{tab:deep_results}).

GLOO-Global leads the measured compute-versus-NLL Pareto front against all evaluated validation-based HPO methods (Figure~\ref{fig:hpo_pareto}, Table~\ref{tab:main_overhead}). It achieves $0.236\pm.001$ NLL at $1.79\times$ cost, outperforming the $19$-point validation-selected grid's $0.238\pm.005$ mean NLL ($93.32\%$ vs.\ $93.01\%$ accuracy) at $9.5\times$ lower compute ($17.05\times$ grid cost). Layer-wise RG-GLOO ($0.245\pm.004$ NLL) likewise outperforms the evaluated Bayesian, random, and multi-fidelity searches in both mean NLL and compute. On the shallow three-layer CIFAR-10 MLP, RG-GLOO reaches $1.247\pm.007$ NLL at $1.11\times$ cost versus $1.245\pm.007$ NLL at $6.86\times$ cost for eight-trial three-dimensional TPE, matching predictive performance at $6.2\times$ lower compute.

\begin{table}[!htbp]
\centering
\caption{Wall-clock runtime and peak GPU VRAM for RG-GLOO ($K=50$). Times are per epoch for vision and per run for LLMs. Relative time change is $(T_{\rm RG}/T_{\rm base}-1)100\%$, and the projected $20$-run grid-cost ratio is $20T_{\rm base}/T_{\rm RG}$. Peak VRAM measures total GPU usage.}
\label{tab:overhead}
\scriptsize
\setlength{\tabcolsep}{0pt}
\begin{tabular*}{\textwidth}{@{\extracolsep{\fill}}llccccc@{}}
\toprule
\textbf{Benchmark} & \textbf{Opt.\ ($L$)} & \textbf{Base} & \textbf{RG-GLOO} & \textbf{Change} & \textbf{20-run ratio} & \textbf{VRAM} \\
\midrule
C10 MLP ($40$ ep, DataLoader) & SGD ($4$) & $8.64{\pm}0.06$\,s & $9.68{\pm}0.06$\,s & $+12.0\%$ & $17.9\times$ & $0.42$\,GB \\
C10 MLP ($40$ ep, DataLoader) & AdamW ($4$) & $8.70{\pm}0.06$\,s & $9.62{\pm}0.05$\,s & $+10.6\%$ & $18.1\times$ & $0.43$\,GB \\
C10 CNN ($40$ ep, DataLoader) & SGD ($6$) & $8.92{\pm}0.05$\,s & $10.15{\pm}0.09$\,s & $+13.8\%$ & $17.6\times$ & $0.68$\,GB \\
C10 CNN ($40$ ep, DataLoader) & AdamW ($6$) & $9.00{\pm}0.04$\,s & $10.20{\pm}0.09$\,s & $+13.3\%$ & $17.6\times$ & $0.69$\,GB \\
C10 ResNet-18 ($40$ ep) & SGD ($21$) & $13.57{\pm}0.06$\,s & $17.63{\pm}0.32$\,s & $+29.9\%$ & $15.4\times$ & $1.85$\,GB \\
C10 ResNet-18 ($40$ ep) & AdamW ($21$) & $11.89{\pm}0.81$\,s & $18.04{\pm}0.68$\,s & $+51.7\%$ & $13.2\times$ & $1.88$\,GB \\
C100 ResNet-34 ($200$ ep) & SGD ($36$) & $35.66{\pm}0.03$\,s & $35.35{\pm}3.56$\,s & $-0.9\%$ & --- & $2.64$\,GB \\
C100 WRN-28-10 ($200$ ep) & SGD ($29$) & $113.5{\pm}0.2$\,s & $101.8{\pm}6.4$\,s & $-10.3\%$ & --- & $4.12$\,GB \\
Llama-3.2-1B QLoRA (Alpaca) & AdamW ($225$) & $8.39{\pm}0.04$\,h & $10.87$\,h & $+29.6\%$ & --- & $5.63$\,GB \\
Llama-3.2-3B QLoRA (Alpaca) & AdamW ($393$) & $22.92{\pm}0.09$\,h & $28.62$\,h & $+24.9\%$ & --- & $7.52$\,GB \\
\bottomrule
\end{tabular*}
\end{table}

\paragraph{Runtime and GPU Memory.}
Table~\ref{tab:overhead} summarizes runtime and GPU memory. Across the CIFAR-10 configurations, relative runtime increases range from $10.6\%$ to $51.7\%$, corresponding to $13.2\times$--$18.1\times$ lower compute than a $20$-run scalar grid. Host-RAM Gramian streaming uses $O(N_{\rm obs}^2)$ additional GPU working memory at fixed calibration size, independently of depth (Proposition~\ref{prop:gram}). Total GPU usage also includes the model, activations, and optimizer state, with peak usage of $5.63$\,GB for Llama-3.2-1B and $7.52$\,GB for Llama-3.2-3B. Overall, in deep learning GLOO-Global and RG-GLOO adapt automatically across optimizers and lead the empirical compute-loss Pareto front, matching or outperforming validation-based hyperparameter searches at roughly an order of magnitude lower compute than scalar grid sweeps ($9.5\times$ to $18.1\times$ faster, while avoiding the exponential $G^L$ cost of layer-wise grids).

\subsection{Vision and Language Models}\label{sec:exp_deep}
\paragraph{Question 4.} \emph{How does RG-GLOO perform across shallow networks, heterogeneous vision backbones, and billion-parameter LLMs?}

\begin{figure}[!htbp]
    \centering
    \includegraphics[width=\textwidth]{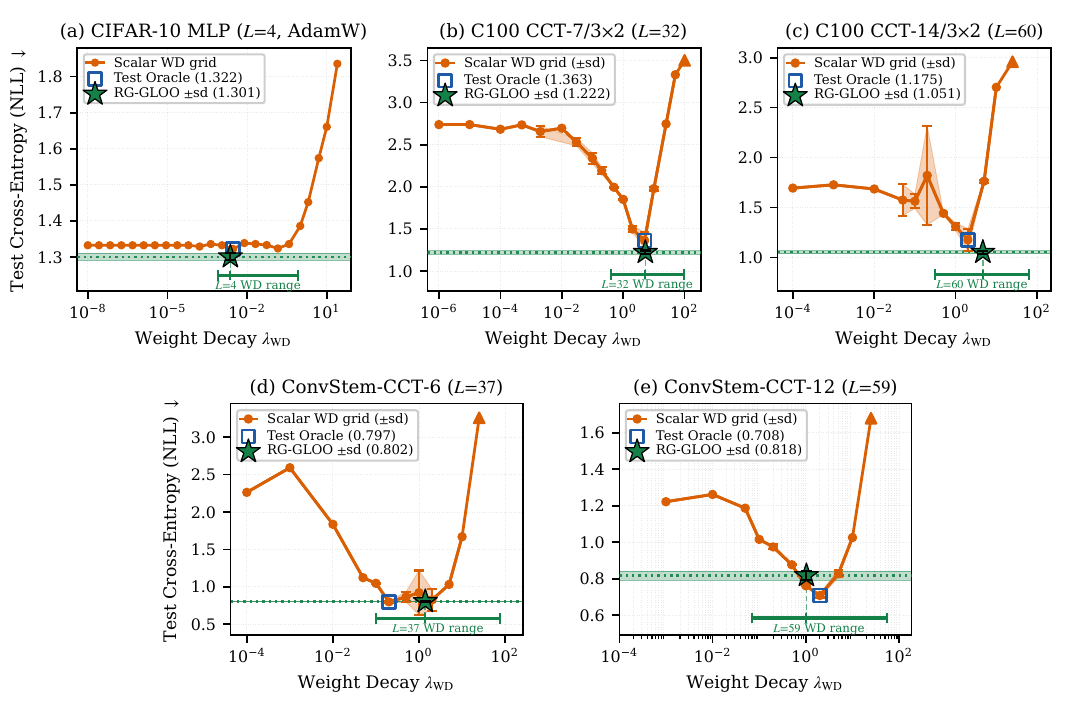}
    \caption{\textbf{Held-out test NLL across scalar weight-decay ($\lWD$) sweeps versus single-run RG-GLOO across five vision architectures.}
    All models train on the full $50{,}000$-image training set and are evaluated on the held-out $10{,}000$-image test set over $n=3$ seeds (shaded bands and error bars show $\pm$sd, with panel (a) at epoch $30$ and panels (b)--(e) at full schedule, and upward triangles marking diverged high-$\lWD$ points). Blue squares mark the Test Oracle ($\argmin_{\lWD}\mathrm{Test\ NLL}$), stars and dotted lines mark training-calibrated RG-GLOO (which does not use test data) at its harmonic-mean weight decay (Theorem~\ref{thm:rg}) and mean test NLL, and bottom bars span its $L$-layer $[\min_l, \max_l]$ range. 
    Because layer-wise adaptation overcomes the single-scalar constraint, single-run RG-GLOO achieves lower test NLL than even the Test Oracle across all grid points in panels (a), (b), and (c), matches the Test Oracle within $1\sigma$ in panel (d) ($0.802{\pm}.004$ vs.\ $0.797{\pm}.010$). In panel (e) RG-GLOO trails the Test Oracle ($0.818{\pm}.025$ vs.\ $0.708{\pm}.011$) demonstrating the recognized limitation, where post-convolution normalization counter acts the generalization effect of the GLOO. See Section~\ref{sec:limitations} for details and amendments.}
    \label{fig:wd_grids_app}
\end{figure}

\paragraph{Experimental Design.}
In Table~\ref{tab:deep_results} and Figure~\ref{fig:wd_grids_app}, all vision models are trained on the full $50{,}000$-image training set and evaluated on the held-out $10{,}000$-image test set across CIFAR-10 MLP and ResNet-18, CIFAR-100 CCT-7 and CCT-14, and ConvStem-CCT-6 and ConvStem-CCT-12 \citep{hassani2021escaping,NEURIPS2021_ff1418e8}. All experiments are repeated over $n=3$ random seeds, reporting mean $\pm$ sample standard deviation (sd) in tables and uncertainty bands in figures. For vision, Test Oracle reports the scalar grid minimum $\lWD^* = \argmin_{\lWD}\mathrm{Test\ NLL}$ selected directly on held-out test data.\footnote{In Table~\ref{tab:deep_results}, the epoch-$40$ CIFAR-10 MLP reference uses fixed $\lWD=10^{-2}$ (its $24$-point epoch-$30$ Test Oracle grid appears in Figure~\ref{fig:wd_grids_app}a), and scalar GLOO-Global on CIFAR-10 ResNet-18 with AdamW reaches $0.236{\pm}0.001$ NLL / $93.32{\pm}0.15\%$ accuracy (Table~\ref{tab:main_overhead}).} For $4$-bit NF4 QLoRA \citep{hu2022lora,NEURIPS2023_1feb8787} finetuning of Llama-3.2-1B and Llama-3.2-3B on Stanford Alpaca, models train on the $51{,}000$-example training split and are evaluated at epoch $1$ on the held-out $1{,}000$-example split, comparing zero-dropout RG-GLOO against the Dropout $0.1$ Baseline (standard QLoRA with LoRA dropout $0.1$, $\lWD=0$). Across all benchmarks, RG-GLOO calibrates its $L$ layer penalties strictly on training batches in a single run without using test data.

\begin{table}[!htbp]
\centering
\caption{Scaling across depth (mean $\pm$ sd over $n=3$ seeds, see Section~\ref{sec:exp_deep} and Appendix~\ref{app:datasets}). Vision Test Oracle selects $\argmin_{\lWD}\mathrm{Test\ NLL}$ on held-out test data, and LLM Dropout $0.1$ Baseline uses standard QLoRA (LoRA dropout $0.1$, $\lWD=0$). Across all benchmarks, RG-GLOO uses no dropout and calibrates strictly on training data without using test data.}
\label{tab:deep_results}
\scriptsize
\setlength{\tabcolsep}{0pt}
\begin{tabular*}{\textwidth}{@{\extracolsep{\fill}}lccc@{}}
\toprule
 & \multicolumn{2}{c}{\textbf{Automatic Weight-Decay Selection}} & \\
\cmidrule(lr){2-3}
\textbf{Benchmark (Opt., $L$)} & \textbf{Isolated $\lambda_l^{\mathrm{bare}}$} & \textbf{RG-GLOO (Ours)} & \textbf{Test Oracle} \\
\midrule
\multicolumn{4}{@{}l}{\emph{Vision Benchmarks (Held-Out Test NLL $\downarrow$ / Top-1 Acc \% $\uparrow$)}} \\
\midrule
C10 MLP (AdamW, $4$) & $1.262{\pm}.003{\,/\,}55.48{\pm}.33$ & $\mathbf{1.246{\pm}.004}{\,/\,}\mathbf{56.18{\pm}.09}$ & $1.260{\pm}.002{\,/\,}56.04{\pm}.07$ \\
C10 ResNet-18 (SGD, $21$) & $0.355{\pm}.008{\,/\,}92.02{\pm}.36$ & $\mathbf{0.239{\pm}.005}{\,/\,}92.98{\pm}.17$ & $0.240{\pm}.007{\,/\,}\mathbf{93.18{\pm}.30}$ \\
C10 ResNet-18 (AdamW, $21$) & $0.263{\pm}.007{\,/\,}92.70{\pm}.02$ & $0.245{\pm}.004{\,/\,}92.34{\pm}.07$ & $\mathbf{0.228{\pm}.005}{\,/\,}\mathbf{93.11{\pm}.09}$ \\
C100 CCT-7/3$\times$2 (AdamW, $32$) & $2.651{\pm}.022{\,/\,}57.60{\pm}.54$ & $\mathbf{1.222{\pm}.022}{\,/\,}\mathbf{66.38{\pm}.94}$ & $1.363{\pm}.096{\,/\,}62.63{\pm}2.28$ \\
C100 ConvStem-6 (AdamW, $37$) & $0.844{\pm}.026{\,/\,}78.19{\pm}.20$ & $0.802{\pm}.004{\,/\,}76.85{\pm}.19$ & $\mathbf{0.797{\pm}.010}{\,/\,}\mathbf{79.35{\pm}.35}$ \\
C100 ConvStem-12 (AdamW, $59$) & $0.943{\pm}.005{\,/\,}77.67{\pm}.25$ & $0.818{\pm}.025{\,/\,}77.47{\pm}.42$ & $\mathbf{0.708{\pm}.011}{\,/\,}\mathbf{79.45{\pm}.60}$ \\
C100 CCT-14/3$\times$2 (AdamW, $60$) & $1.530{\pm}.023{\,/\,}66.65{\pm}.29$ & $\mathbf{1.051{\pm}.016}{\,/\,}\mathbf{70.49{\pm}.36}$ & $1.175{\pm}.112{\,/\,}67.82{\pm}2.68$ \\
\midrule
\multicolumn{3}{@{}l}{\emph{Language-Model QLoRA Benchmarks (Held-Out Alpaca NLL $\downarrow$ / PPL $\downarrow$)}} & \textbf{Dropout $0.1$ Baseline} \\
\midrule
Llama-3.2-1B (AdamW, $225$) & $1.409{\pm}.013{\,/\,}4.092{\pm}.054$ & $\mathbf{1.398{\pm}.001}{\,/\,}\mathbf{4.049{\pm}.005}$ & $1.409{\pm}.013{\,/\,}4.092{\pm}.053$ \\
Llama-3.2-3B (AdamW, $393$) & $1.279{\pm}.015{\,/\,}3.595{\pm}.054$ & $\mathbf{1.267}{\,/\,}\mathbf{3.549}$ & $1.276{\pm}.011{\,/\,}3.583{\pm}.040$ \\
\bottomrule
\end{tabular*}
\end{table}

\paragraph{Global and Layer-Wise Regularization.}
Table~\ref{tab:deep_results} and Figure~\ref{fig:wd_grids_app} highlight both the necessity of RG screening and why layer-wise GLOO can surpass even a Test Oracle scalar grid. First, unscreened $\lambda_l^{\mathrm{bare}}$ degrades test NLL across every architecture relative to RG-GLOO (e.g.\ $2.651$ vs.\ $1.222$ on CCT-7, $1.530$ vs.\ $1.051$ on CCT-14, and $0.355$ vs.\ $0.239$ on ResNet-18 SGD), confirming the shared-variance coarse-graining of Section~\ref{sec:rg}. Second, whereas the vision Test Oracle uses held-out test data to select $\lWD^* = \argmin_{\lWD}\mathrm{Test\ NLL}$ and RG-GLOO does not use test data, the Test Oracle remains restricted to a single constant scalar shared across all $L$ layers. 

Adapting $L$ layer-specific penalties online from training batches alone enables single-run RG-GLOO to outperform even the Test Oracle in both test NLL and top-1 accuracy on CCT-7 ($1.222{\pm}.022$ vs.\ $1.363{\pm}.096$ NLL, $66.38\%$ vs.\ $62.63\%$ accuracy across $17$ points) and CCT-14 ($1.051{\pm}.016$ vs.\ $1.175{\pm}.112$ NLL, $70.49\%$ vs.\ $67.82\%$ accuracy, exceeding the $67.88\%$ grid maximum across all $12$ points), as well as in test NLL on Epoch-$30$ MLP ($1.301{\pm}.010$ vs.\ $1.322$ across $24$ points). 

On ConvStem-CCT-6 and ConvStem-CCT-12, unlike the unnormalized convolutional tokenizers of CCT-7 and CCT-14, the convolutional stem places normalization directly after convolutions (canceling direct weight-norm control, Lemma~\ref{lem:norm_null}) and finite-batch sequential screening ($B_{\mathrm{eff}}=128$) pushes redundant stem and deeper blocks toward the upper decay cap ($\lWDl \approx 40\text{--}77$), which explains why RG-GLOO matches the Test Oracle in NLL on ConvStem-CCT-6 ($0.802{\pm}.004$ vs.\ $0.797{\pm}.010$) while trailing on the deeper $59$-layer ConvStem-CCT-12 ($0.818{\pm}.025$ vs.\ $0.708{\pm}.011$) and in top-1 accuracy ($76.85\%$ and $77.47\%$, analyzed in Section~\ref{sec:limitations}). 

Finally, on uniform residual ConvNets under AdamW, online trajectory adaptation allows scalar GLOO-Global to exceed the Test Oracle in top-1 accuracy on both CIFAR-10 ResNet-18 ($93.32\%$ vs.\ $93.11\%$) and CIFAR-100 ResNet-34 ($78.84\%$ vs.\ $77.14\%$, accompanied by higher NLL $0.964$ vs.\ $0.822$ in Table~\ref{tab:bn_ablation}).

\paragraph{Llama Finetuning.}
RG-GLOO without dropout outperforms the Dropout $0.1$ Baseline in both held-out Alpaca NLL and perplexity. After one epoch, Llama-3.2-1B achieves $1.398\pm0.001$ NLL / $4.049\pm0.005$ PPL versus $1.409\pm0.013$ / $4.092\pm0.053$ for the Dropout $0.1$ Baseline, and Llama-3.2-3B achieves $1.267$ NLL / $3.549$ PPL versus $1.276\pm0.011$ / $3.583\pm0.040$ for the Dropout $0.1$ Baseline. With $225$ and $393$ regularized adapter matrices, peak GPU memory is $5.63$ and $7.52$\,GB, respectively, and runtime ratios are approximately $1.30$ and $1.25$ (Table~\ref{tab:overhead}).

\subsection{Post-Normalized ConvNets under SGD and AdamW}\label{sec:exp_postnorm}
\paragraph{Question 5.} \emph{How does placing BatchNorm immediately after every convolution affect GLOO-Global and RG-GLOO?}

\paragraph{Experimental Design.}
To test the angular learning-rate scaling of Section~\ref{sec:angular_dynamics} (Proposition~\ref{prop:bn_eff_lr}), we evaluate two legacy post-normalized ConvNets on CIFAR-100, namely WRN-28-10 ($L=29$, \citealp{zagoruyko2016wide}) and original ResNet-34 ($L=36$, \citealp{he2016deep}), where BatchNorm immediately follows every convolutional layer. All models train on the full $50{,}000$-image training set and are evaluated on the held-out $10{,}000$-image test set across $n=3$ random seeds, reporting mean $\pm$ sd test cross-entropy NLL and top-1 accuracy. 

Rows~1 and~2 of Table~\ref{tab:bn_ablation} follow the standard $200$-epoch step-LR Nesterov SGD protocol ($\eta = 0.1$ decayed by $0.2$ at epochs $\{60, 120, 160\}$) and compare tuning-free RG-GLOO ($K=50$) against the literature-reported constant weight decay $\lWD = 5\times 10^{-4}$ \citep{he2016deep,zagoruyko2016wide}. Row~3 evaluates $150$-epoch cosine-annealed AdamW ($\eta = 10^{-3}$) on ResNet-34, comparing online scalar GLOO-Global (converging near $\lWD = 0.45$) against the held-out Test Oracle minimum ($\lWD^* = 5.0$).

\begin{table}[!htbp]
\centering
\caption{\textbf{Legacy post-normalized ConvNets on CIFAR-100} (mean $\pm$ sd Test NLL $\downarrow$ / Acc \% $\uparrow$ across $n=3$ seeds). Under $150$-epoch AdamW (Row~3), tuning-free GLOO-Global surpasses the Test Oracle in accuracy ($78.84\%$ vs.\ $77.14\%$) while trailing in NLL, whereas under $200$-epoch step-LR SGD (Rows~1 and~2), effectively stopping weight shrinkage regularization after training error vanishes, leaves RG-GLOO $2.1$-$2.8$ percentage points behind constant $\lWD = 5\times 10^{-4}$ (discussed in Section~\ref{sec:limitations}).}
\label{tab:bn_ablation}
\footnotesize
\setlength{\tabcolsep}{0pt}
\begin{tabular*}{\textwidth}{@{\extracolsep{\fill}}lcc@{}}
\toprule
 & \textbf{Tuning Free} & \\
\cmidrule(lr){2-2}
\textbf{Architecture and Optimizer} & \textbf{GLOO / RG-GLOO} & \textbf{Reference Baseline} \\
\midrule
WRN-28-10, SGD ($200$ ep) & $1.041{\pm}.016{\,/\,}79.07$ & $\mathbf{0.763{\pm}.006}{\,/\,}\mathbf{81.12}$ \\
ResNet-34, SGD ($200$ ep) & $1.151{\pm}.049{\,/\,}75.63$ & $\mathbf{0.892{\pm}.003}{\,/\,}\mathbf{78.43}$ \\
ResNet-34, AdamW ($150$ ep, GLOO-Global) & $0.964{\pm}.006{\,/\,}\mathbf{78.84}$ & $\mathbf{0.822{\pm}.007}{\,/\,}77.14$ \\
\bottomrule
\end{tabular*}
\end{table}

\paragraph{Results.}
Table~\ref{tab:bn_ablation} reveals a sharp contrast between AdamW and long-horizon step-LR SGD on post-normalized networks. 
Under $150$-epoch AdamW (Row~3), where second-moment preconditioning reduces angular sensitivity from $1/r_l^2$ to $1/r_l$ (Proposition~\ref{prop:bn_eff_lr}), scalar GLOO-Global improves ResNet-34 held-out test accuracy to $78.84\%$ compared with $77.14\%$ for the Test Oracle, with test NLL $0.964$ versus $0.822$. 

Under $200$-epoch step-LR SGD (Rows~1 and~2, which report final Epoch-$200$ metrics), intermediate checkpoints on ResNet-34 (not shown) indicate that through Epoch~$120$ RG-GLOO closely tracks the literature decay scale ($\bar{\lambda}_{\mathrm{WD}} = 4.3\times 10^{-4}$ to $4.9\times 10^{-4}$ versus $\lWD = 5.0\times 10^{-4}$) and achieves lower test NLL than constant weight decay ($1.156$ versus $1.387$). The $2.1$ to $2.8$ percentage-point final accuracy gap opens only after Epoch~$120$, once training residuals approach zero and $\eta_t$ drops by $25\times$ to $125\times$, a regime analyzed in Section~\ref{sec:limitations}.

\paragraph{Code Availability.}
Reproducibility code for all experiments is available at \url{https://github.com/calmzone/gloo}.

%% file: sec6_limitations.tex
\section{Discussion and Limitations}\label{sec:limitations}

Four practical factors determine where GLOO and RG-GLOO work best and where care is needed: whether normalization layers sit before or after linear weights, extreme outlier points in very small datasets, the minibatch size used to estimate curvature online, and losses outside canonical exponential families. After examining these operating boundaries in Sections~\ref{sec:lim_norm} and~\ref{sec:lim_stat}, Section~\ref{sec:discussion} situates the framework within automated machine learning and relates its implicit inductive bias to No-Free-Lunch guarantees and Empirical-Bayes averaging.

\subsection{Normalization and Optimizer Dynamics}\label{sec:lim_norm}

In modern architectures using pre-norm residual blocks~\eqref{eq:modern_norm_before} \citep{he2016identity,pmlr-v119-xiong20b}, including the Vision Transformers and Llama-3.2 models evaluated in Section~\ref{sec:exp_deep}, rescaling a layer's weight matrix alters either the scale entering the nonlinearity or the residual branch amplitude relative to the skip stream, so weight decay regulates functional capacity directly. By contrast, legacy post-normalized ConvNets such as original ResNet-34 and WRN-28-10 place BatchNorm immediately after every convolution (Section~\ref{sec:exp_postnorm}, Table~\ref{tab:bn_ablation}), RG-GLOO trails fixed literature weight decay by $2.1$ to $2.8$ percentage points under $200$-epoch step-LR SGD (AdamW is affected less and tuning-free GLOO-Global surpasses the Test Oracle in accuracy).

Three mechanisms established in Section~\ref{sec:angular_dynamics} and Section~\ref{sec:exp_postnorm} explain this long-horizon SGD behavior:
\begin{enumerate}
    \item \emph{Normalization placed immediately after a linear map:} When BatchNorm, LayerNorm, or RMSNorm is applied directly to $W_l u$ with no intermediate bias, nonlinearity, or unnormalized skip addition, $0$-homogeneity $\mathrm{Norm}(c W_l u) = \mathrm{Norm}(W_l u)$ ($c > 0$) cancels the weight norm $r_l := \|W_l\|_F$ out of the forward predictor $f_\theta(x)$ (Lemma~\ref{lem:norm_null}), unlike the pre-norm residual design~\eqref{eq:modern_norm_before}.
    \item \emph{Optimizer-dependent angular dynamics:} On such scale-invariant layers, Proposition~\ref{prop:bn_eff_lr} shows that weight decay acts indirectly by altering the effective angular step size through the radius $r_l(t)$. Under SGD, shrinking $r_l(t)$ inflates the leading angular learning rate as $\eta_t / r_l(t)^2$ (with stationary scaling $\eta_{\mathrm{eff},l}^* \propto \sqrt{\eta_t\lWDl}$ in~\eqref{eq:app_eff_lr}), whereas AdamW's second-moment preconditioning cancels one inverse-radius factor to yield $\eta_t / r_l(t)$, making AdamW markedly less sensitive to radial drift.
    \item \emph{Late learning-rate drops after near-zero training error:} As observed in Section~\ref{sec:exp_postnorm}, RG-GLOO matches the standard decay scale and outperforms constant weight decay in test NLL through Epoch~$120$ on ResNet-34, and the gap opens only after training error vanishes ($\tilde{r} \to 0$) and $\eta_t$ drops by $25\times$ to $125\times$. At that point, RG-GLOO detects near-zero residual noise and stops shrinking $\|W_l\|_F$, whereas constant $\lWD$ continues shrinking $\|W_l\|_F$ and acts as an implicit angular learning-rate boost under SGD rather than as a capacity penalty.
\end{enumerate}

\paragraph{Practical Guidance.}
The architectural distinction as where normalization is placed ~\eqref{eq:modern_norm_before}, the angular scaling laws of Proposition~\ref{prop:bn_eff_lr}, and the diagnostics in Table~\ref{tab:bn_ablation} motivate three practical choices:
\begin{enumerate}
    \item \emph{Place normalization before linear or convolutional maps:} Adopting standard pre-norm residual blocks~\eqref{eq:modern_norm_before} \citep{he2016identity,pmlr-v119-xiong20b} keeps $f_\theta(x)$ genuinely sensitive to $\|W_l\|_F$ rather than canceling weight norms out, so GLOO and RG-GLOO regularize capacity directly.
    \item \emph{Use optimizer-aware regularization:} The uniform-backbone scale relations in Proposition~\ref{prop:adamw_equalization} motivate AdamW with GLOO-Global, while RG-GLOO retains layer adaptivity for heterogeneous modules.
    \item \emph{Project weights onto the sphere when using long-horizon SGD on post-normalized layers:} If first-order SGD is required on a post-normalized network, renormalizing $W_l \leftarrow r_{0,l} W_l / \|W_l\|_F$ after each step fixes $\eta_{\mathrm{eff},l}(t) = \eta_t / r_{0,l}^2$ so the angular step size follows $\eta_t$ cleanly while applying GLOO strictly to functionally active weights (such as unnormalized skip projections and the readout head $W_L$).
\end{enumerate}

\subsection{Statistical and Calibration Limits} \label{sec:lim_stat}
Three additional statistical and scope conditions merit explicit attention in practice:
\begin{enumerate}
    \item \emph{Ultra-small sample sizes and heavy-tailed leverage outliers:} Assumption~\ref{assump:detailed}(A3) requires maximum leverage $h_{ii}$ to be small so no single observation dominates the projection subspaces. When $N$ is extremely small ($N = 20$ on Linnerud Weight) or covariates exhibit severe heavy-tailed leverage (Online News in Table~\ref{tab:full_tabular}), squared residual projections inherit high finite-sample variance, mirroring a known vulnerability of classical PRESS and GCV \citep{Cook_1977,Li1987}. 
    
    In classification, our logarithmic Bregman residual calibration $\|\tilde{r}_i\|_2^2 = -\log p_{i,y_i}$ (Proposition~\ref{prop:lumped_bregman}, Appendix~\ref{app:implementation}) prevents $1/p_{i,y_i}$ blow-up on misclassified outliers. In heavy-tailed regression, replacing Euclidean least-squares weights with IRLS weights offers an analogous safeguard.
    \item \emph{Minibatch calibration size $B_{\mathrm{eff}}$ and post-interpolation score vanishing:} Estimating Fisher Gramians online requires $B_{\mathrm{eff}}$ large enough to resolve dominant curvature directions. At fixed retained output dimension, increasing $B_{\mathrm{eff}}$ raises Gramian GPU working memory quadratically and dense factorization work cubically per refresh, trading calibration resolution against computational cost (Proposition~\ref{prop:gram}). The vision and LLM experiments use $B_{\mathrm{eff}}\in\{128,256\}$, damping $\delta_{\mathrm{eff}}=\max(\delta_0,c_\delta\tr(K_{\le L})/N_{\mathrm{obs}})$, and the refresh intervals specified in Appendix~C. 
    
    GLOO regularization, if switched on before training error vanishes, keeps the network from overfitting. However, if an unregularized network interpolates training data completely ($\tilde{r} \to 0$) before any regularization is applied, instantaneous $a_{\mathrm{macro}}$ vanishes. A brief warmup $T_{\mathrm{warm}}$ ($2$ epochs or $5\%$ of steps) paired with cumulative Fisher-uncertainty gating ($\eta_t^{\mathrm{EMA}} \propto \bar{h}_t^2 / W_t$, Step~4 of Algorithm~\ref{alg:rg_gloo}) is therefore important to lock in pre-interpolation geometry without a validation set.
    \item \emph{Model misspecification and non-regularization hyperparameters:} Our exact equivalence between the pullback Fisher matrix $F_N(\theta)$ and the expected Hessian relies on canonical exponential-family losses. Under severe distributional misspecification or non-Bregman objectives (such as contrastive or ranking losses), the residual-Hessian matrix $R_N^{\mathrm{res}}(\theta)$ in~\eqref{eq:app_hess_decomp} no longer vanishes in expectation, motivating Takeuchi-style sandwich curvature corrections $F_N^{-1} J_N F_N^{-1}$ \citep{White_1982,Konishi_1996}.
\end{enumerate}

\subsection{Relation to AutoML, No-Free-Lunch, and Implicit Priors}\label{sec:discussion}

\paragraph{Automated Machine Learning.}
Automated machine learning (AutoML) automates three coupled stages of model building: pipeline and model-family selection, neural architecture search (NAS), and hyperparameter optimization (HPO) \citep{Hutter2019AutoML}. Standard AutoML systems address HPO from the outside, treating training as a black-box validation oracle queried across repeated trials (Section~\ref{sec:exp_grid}). For regularization, that outer-loop approach withholds training data for validation, prematurely prunes strong weight decay under aggressive multi-fidelity early stopping, and scales poorly once distinct penalties are needed across dozens or hundreds of layers. 
GLOO and RG-GLOO instead calibrate regularization analytically inside the training loop, making them potentially a natural inner-loop component for AutoML pipelines. Taking continuous global or layer-wise weight decay off the outer search grid shrinks the HPO search space and ensures that every candidate architecture, data pipeline, or learning-rate schedule evaluated by an AutoML or NAS controller is automatically self-regularized in a single pass.

\paragraph{No-Free-Lunch and Implicit Local Priors.}
Under Wolpert's supervised No-Free-Lunch (NFL) theorem, averaged uniformly over all logically possible off-training-set target functions, no learning algorithm or cross-validation rule outperforms any other \citep{Wolpert_1996}. Note that GLOO does not violate NFL or claim assumption-free generalization. Rather, it means that the user need not specify an explicit parametric weight prior or tune a prior precision hyperparameter by hand.

Instead, GLOO's prior structure emerges locally from geometry and smoothness. Within each tangent neighborhood, the canonical Bregman (KL) divergence is locally quadratic \citep{amari2016ig} and induces the Laplace-type penalty $\frac{\Lambda_t}{2}\|\theta - \theta_0\|_{F_N(\theta_t)}^2$, whose Fisher metric and scalar precision $\Lambda_t \propto \min(d/N, 1)(a/b)$ are estimated directly from empirical minibatch moments of off-manifold residual noise $a$ and on-manifold fitted signal $b$ (Theorem~\ref{thm:proximal}, Proposition~\ref{prop:dual_loop}, and Section~\ref{sec:rg}). Neglecting normalization constants that are functions of $\theta_t$ and thus independent of $\theta$, this penalty acts as an Empirical-Bayes local Gaussian prior aligned with the sample Fisher geometry (compare the linear $g$-prior relation in Section~\ref{sec:related}). Crucially, its Gaussianity is induced by local smoothness and chartwise Fisher-metric homogeneity along short leave-one-out geodesics (Assumption~\ref{assump:detailed}), rather than by infinite-width limits or ensemble averaging.

Combined with i.i.d.\ sampling, bounded leverage, and a fixed architecture (setting effective dimensions $d$ or layer parameter counts $p_l$ across both $d < N$ and $d \ge N$, regimes that often coexist within a single deep model), this geometry-induced local prior supplies the concrete inductive bias required by NFL, providing a single-model shrinkage alternative to other approaches such as Bayesian predictive averaging \citep[e.g.,][]{NIPS1999_52d080a3}.

In deep nonlinear networks, moving from one flat parameter vector $\theta \in \R^d$ to coupled layers with overlapping output sensitivities and internal rescaling symmetries, RG-GLOO layers correspond to  hierarchical priors incorporating the influence of previous network layers when defining the local geometry. Specifically, radial-gauge normalization removes weight rescalings that leave predictions unchanged, while input-to-output Schur conditioning penalizes each layer according to the additional signal it explains beyond earlier layers, preserving the network's total regularization strength across depth (Theorem~\ref{thm:rg}).

In line with NFL, GLOO therefore generalizes through the inductive bias of i.i.d.\ sampling, smoothness and locality (inducing Gaussianity directly from the local geometry), together with the choice of architecture.

%% file: sec7_conclusion.tex
\section{Conclusion}\label{sec:conclusion}

Selecting regularization hyperparameters in supervised learning usually means setting aside validation data and running repeated training trials across candidate penalties. In this work, we asked two central questions from Section~\ref{sec:intro}: whether the geometry of the leave-one-out generalization gap can determine regularization directly from training data even as training error vanishes, and how that regularization should be allocated across the coupled layers of a deep network.

Geometric Leave-One-Out (GLOO) answers the first question by projecting observations onto the local leave-one-out prediction manifold in the Fisher metric, separating prediction error orthogonally into unexplained noise and fitted signal. Because this noise-to-signal ratio is scale-free and requires neither a weight prior nor a validation split, it turns leave-one-out geometry directly into a closed-form regularizer that recovers Fisher-whitened generalized cross-validation in under-parameterized models and extends smoothly across interpolation into overparameterized regimes when paired with ridge damping or early-training warmup. 

To answer the second question, Renormalization-Group GLOO (RG-GLOO) pushes layer sensitivities into one shared output space and conditions sequentially from input to output. Each layer is penalized according to the additional signal it explains beyond upstream layers while conserving the network's overall regularization scale in depth-independent GPU working memory. Viewing this geometric penalty through optimizer preconditioning further explains why optimal weight decay shifts dramatically between SGD and AdamW, why AdamW naturally aligns regularization scales across uniform stages so that a single adaptive scalar (GLOO-Global) suffices on uniform-scale backbones, and how normalization placement shapes angular update dynamics.

Across the empirical questions posed in Section~\ref{sec:exp}, our experiments show that these theoretical properties translate into fast, reliable training across model families. Spanning the under- to over-parameterized transition, tabular generalized linear models, convolutional networks, Vision Transformers, and quantized finetuning of billion-parameter language models, GLOO, GLOO-Global, and RG-GLOO calibrate weight decay online in a single training run. They match classical cross-validation and Empirical Bayes methods at a fraction of the runtime, adapt automatically across optimizers to lead the compute-versus-loss Pareto front against modern hyperparameter search algorithms, and match or surpass single-scalar Test Oracles and dropout baselines when layer-wise or online adaptation matters most.

Finally, our experiments on legacy post-normalized ConvNets together with Section~\ref{sec:limitations} clarify the practical boundaries of the framework. Very small datasets with extreme leverage outliers, losses outside canonical exponential families, and post-convolution BatchNorm under late SGD learning-rate drops require care, yet most of these regimes are straightforward to avoid in practice through standard pre-norm residual blocks, adequate calibration batches, or spherical weight projection. Within this broad domain, GLOO turns leave-one-out cross-validation from a costly post-hoc check into an online, self-tuning regularizer for shallow and deep learning alike.

%% file: appendix.tex

\section{Notation and Abbreviations}\label{app:notation}

Tables~\ref{tab:notation} and~\ref{tab:abbrev} provide self-contained reference dictionaries for all mathematical symbols and all method, optimization, and model-architecture abbreviations used throughout the manuscript.

\begin{table}[!htbp]
\centering
\caption{Summary of core mathematical notation and correspondence to Algorithm~\ref{alg:rg_gloo}.}
\label{tab:notation}
\scriptsize
\setlength{\tabcolsep}{3.5pt}
\begin{tabularx}{\textwidth}{@{} >{\raggedright\arraybackslash}p{0.23\textwidth} >{\raggedright\arraybackslash}p{0.22\textwidth} >{\raggedright\arraybackslash}X @{}}
\toprule
\textbf{Symbol} & \textbf{Domain / Shape} & \textbf{Definition and Geometric Interpretation} \\
\midrule
$x_i,\,X_i$ & $\mathcal X_{\mathrm{in}}$ & Observed input and random input; $\mathcal X_{\mathrm{in}}$ denotes the input space \\
$g_x,\,\mathrm{dist}_g$ & $\M\subseteq\mathcal X_{\mathrm{in}}$ & Riemannian inner product on $T_x\M$ and induced geodesic distance on the input manifold \\
$U_k,\,V_k$ & $U_k\subset\M$, $V_k\subset\Omega$ & Input patches and open parameter neighborhoods; local parameter segments lie in $\mathcal B\cap\overline V_k$ \\
$(\varphi, \varphi^*)$ & $\X \to \R$, $\X^* \to \R$ & Legendre-conjugate strictly convex $C^3$ potentials ($\nabla\varphi^* = (\nabla\varphi)^{-1}$) \\
$z_i(\theta),\, \mu_i(\theta)$ & $\X^* \subset \R^m$, $\X \subset \R^m$ & Natural output (logits) $f_\theta(x_i)$ and mean prediction $\nabla\varphi^*(z_i)$ \\
$\tilde{y}_i,\, y_i$ & $\overline{\X}$, $\X^*$ & Primal target (e.g.\ one-hot label) and dual target $y_i = \nabla\varphi(\tilde{y}_i)$ (when interior) \\
$L_{\varphi^*}(z_i, \tilde{y}_i)$ & $\R_{\ge 0}$ & Fenchel-Young loss $\varphi^*(z_i) - \langle\tilde{y}_i, z_i\rangle + \varphi(\tilde{y}_i) = D_\varphi(\tilde{y}_i\,\|\,\mu_i) = \Dphi(z_i\,\|\,y_i)$ \\
$H_{\varphi^*}(z_i)$ & $\R^{m \times m}_{\succeq 0}$ & Output-space Fisher matrix $\nabla^2\varphi^*(z_i) = (\nabla^2\varphi(\mu_i))^{-1} = L_i L_i^\top$ \\
$A^+,\,A^\dagger$ & $\R^{s\times r}$ for $A\in\R^{r\times s}$ & Interchangeable notation for the Moore-Penrose pseudoinverse. A superscript $+$ on an iterate denotes its updated value. \\
$J_i(\theta),\, \tilde{J}_i(\theta)$ & $\R^{m \times p}$ & Logit Jacobian $\partial z_i/\partial\theta$ and Fisher-whitened Jacobian $L_i^\top J_i$ \\
$s_i(\theta),\, \tilde{r}_i$ & $\R^p$, $\R^m$ & Score $J_i^\top(\mu_i - \tilde{y}_i)$ and whitened residual $L_i^+(\mu_i - \tilde{y}_i)$ ($\tilde{J}_i^\top \tilde{r}_i = s_i$) \\
$F_N(\theta),\, F_l$ & $\R^{p \times p}$, $\R^{p_l \times p_l}$ & Full empirical pullback Fisher $\frac{1}{N}\sum_{j=1}^N \tilde{J}_j^\top\tilde{J}_j$ and layer-$l$ block \\
$G_N(x_i,x_j,\theta),\, h_{ii}$ & $\R^{m\times m}$, $\R_{\ge 0}$ & Hat-matrix block of the Fisher-whitened tangent model $\frac{1}{N}\tilde{J}_i F_N^{-1}\tilde{J}_j^\top$ and leverage $\tr(G_N(x_i,x_i,\theta))$ \\
$z_\perp^\beta,\, a_\beta,\, b_\beta(\theta)$ & $\X^*$, $\R_{\ge 0}$, $\R_{\ge 0}$ & $m$-projection onto $S_{-\beta}$, off-manifold noise $L_{\varphi^*}(z_\perp^\beta,\tilde{y}_\beta)$, signal energy $\Dphi(z_\beta\,\|\,z_\perp^\beta)$ \\
$\II_\beta[\delta,\delta],\, R_i^{\mathrm{res}}$ & $\R^m$, $\R^{p\times p}$ & Extrinsic curvature $D^2_\theta z_\beta[\delta,\delta]$ and residual Hessian $\sum_c(\mu_{i,c}-\tilde{y}_{i,c})\nabla^2_\theta z_{i,c}$ \\
$\Opt,\, \Curv$ & $\R_{\ge 0}$, $\R_{\ge 0}$ & $O_p(N^{-1})$ score optimism and $O_p(N^{-2})$ leverage curvature for quadratic working losses~\eqref{eq:opt_curv} \\
$N_{\mathrm{obs}},\, K_l,\, K_{\le l}$ & $\mathbb{N}$, $\R^{N_{\mathrm{obs}}\times N_{\mathrm{obs}}}$ & $m_{\mathrm{eff}}B_{\mathrm{eff}}$, gauge-fixed layer-$l$ Gramian $\tilde{\JJ}_l\tilde{\JJ}_l^\top$, UV$\to$IR cumulative sum $\sum_{k=1}^l K_k$ \\
$\delta_{\mathrm{eff}},\, \Sigma_{\le l},\, S_{\le l,\delta}$ & $\R_{>0}$, $\R^{N_{\mathrm{obs}}\times N_{\mathrm{obs}}}$ & Trace floor $\max(\delta_0, c_\delta\tr(K_{\le L})/N_{\mathrm{obs}})$, $\Sigma_{\le l} = K_{\le l}+\delta_{\mathrm{eff}} I$, smoother $K_{\le l}\Sigma_{\le l}^{-1}$ \\
$U_{\le l},\, E_{\le l},\, \tilde{r}^{(l)}$ & $\R_{\ge 0}$, $\R_{\ge 0}$, $\R^{N_{\mathrm{obs}}}$ & Unexplained energy $\delta_{\mathrm{eff}}\tilde{r}^\top\Sigma_{\le l}^{-1}\tilde{r}$, explained signal $\|\tilde{r}\|_2^2 - U_{\le l}$, residual after upstream smoothing $\delta_{\mathrm{eff}}\Sigma_{<l}^{-1}\tilde{r}$ \\
$b_l^{\mathrm{eff}},\, a_{\mathrm{macro}},\, d_{\mathrm{macro}}$ & $\R_{>0}$, $\R_{\ge 0}$, $[0,N_{\mathrm{obs}})$ & Layer signal contribution $(E_{\le l}-E_{<l})+\epsilon_{\mathrm{floor}}$, macroscopic noise $U_{\le L}$, effective DoF $\tr(S_{\le L,\delta})$ \\
$\lRG_l,\, \lambda_l^{\mathrm{RG\text{-}GCV}},\, \lWDl$ & $\R_{\ge 0}$ & Bare $a_{\mathrm{macro}}/b_l^{\mathrm{eff}}$, macro-GCV $\frac{d_{\mathrm{macro}}}{N_{\mathrm{obs}}}\lRG_l$, decoupled decay $\lambda_l^{\mathrm{RG\text{-}GCV}}\mu_l$ \\
$O(\cdot),\, o(\cdot),\, O_p(\cdot),\, o_p(\cdot)$ & Asymptotics & Deterministic ($|f|\le Cg$, $f/g\to 0$) and stochastic (bounded / vanishing in probability) Landau order notation \\
$\Delta_k,\, \nu$ & $\R$ & Per-dataset signed score gap $\mathrm{score}_k(\mathrm{GLOO}) - \mathrm{score}_k(\text{baseline})$ and cross-dataset median $\mathrm{med}_k(\Delta_k)$ (Table~\ref{tab:tabular_summary}) \\
\bottomrule
\end{tabularx}
\end{table}

\begin{table}[!htbp]
\centering
\caption{Dictionary of abbreviations for regularization, cross-validation, optimization, and HPO methods (top) and model architectures and evaluation metrics (bottom).}
\label{tab:abbrev}
\scriptsize
\renewcommand{\arraystretch}{0.73}
\setlength{\tabcolsep}{3.5pt}
\begin{tabularx}{\textwidth}{@{} >{\raggedright\arraybackslash}p{0.18\textwidth} >{\raggedright\arraybackslash}p{0.26\textwidth} >{\raggedright\arraybackslash}X @{}}
\toprule
\textbf{Abbreviation} & \textbf{Full Name} & \textbf{Description / Role in Paper} \\
\midrule
\multicolumn{3}{@{}l}{\textbf{Regularization, Cross-Validation, Optimization, and HPO Methods}} \\
\midrule
\textbf{GLOO} & Geometric Leave-One-Out & Closed-form Fisher/ridge penalty ($\frac{d}{N}\frac{a}{b}$ for $d < N$ and $\frac{a}{b}$ at $d \ge N$, Section~\ref{sec:theory}) \\
\textbf{GLOO-Global} & Global Scalar GLOO & Online scalar weight decay shared across all $L$ layers (Section~\ref{sec:adamw}, Proposition~\ref{prop:adamw_equalization},~\eqref{eq:gloo_global_def}) \\
\textbf{RG-GLOO} & Renormalization-Group GLOO & Input-to-output ($l=1\to L$) layer-wise adaptive weight decay (Section~\ref{sec:rg}, Algorithm~\ref{alg:rg_gloo}) \\
ERM / WD & Empirical Risk Min.\ / Weight Decay & Unregularized training-loss minimization ($\lWD = 0$) and decoupled parameter shrinkage $\lWD$ \\
CV / LOO / LOOCV & $K$-Fold / Leave-One-Out CV & Holdout $K$-fold and hold-one-out predictive risk estimators \citep{stone1974cv} \\
PRESS & Predicted Residual Error Sum of Squares & Exact algebraic linear LOOCV shortcut \citep{allen1974press} \\
GCV / GML & Generalized CV / Gen.\ Max.\ Likelihood & Rotation-invariant trace surrogate \citep{Craven_1978,Golub_1979} and profile-likelihood counterpart \citep{Wahba_1985} \\
AIC / BIC / WAIC & Akaike / Bayesian / Widely Applicable IC & Asymptotic and Bayesian predictive complexity criteria \citep{Akaike_1974,Watanabe2010,Gelman_2013} \\
IJ / NTK & Infinitesimal Jackknife / Neural Tangent Kernel & Linearized data-weight influence \citep{pmlr-v89-giordano19a} and infinite-width tangent kernel \citep{NEURIPS2018_5a4be1fa} \\
Evidence / BNN / GP & Empirical Bayes / Bayesian NN / Gaussian Process & Marginal-likelihood optimization over priors \citep{MacKay_1992,rasmussen2006gp,pmlr-v139-immer21a} \\
Train-sel & Validation-Split Selection & Holdout validation tuning ($80\%/20\%$ on tabular tasks and $90\%/10\%$ in deep HPO benchmarks) \\
HPO / GP-BO & Hyperparameter / GP Bayesian Opt. & Outer-loop validation search and Mat\'ern-$5/2$ Expected Improvement BO \citep{NIPS2012_05311655,Garnett_2023} \\
TPE (1D / $L$-D) & Tree-structured Parzen Estimator & Density-ratio BO tuning scalar $\lWD$ (1D) or per-layer $\{\lWDl\}_{l=1}^L$ ($L$-D) \citep{NIPS2011_86e8f7ab} \\
ASHA / BOHB & Async.\ Successive Halving / BO+HB & Multi-fidelity early-stopping HPO across epoch rungs \citep{li2018hyperband,falkner2018bohb,MLSYS2020_a06f20b3} \\
SGD / AdamW / K-FAC & Stochastic GD / AdamW / Kronecker Curv. & First-order ($\mu_l = \tau_l$), variance-preconditioned ($\mu_l = \tau_l/\bar{d}_l$), and natural-gradient optimizers \\
IRLS & Iteratively Reweighted LS & GLM quadratic working problem (weights fixed in frozen IRLS) \\
VJP / EMA & Vector-Jacobian / Exp.\ Avg. & Reverse-mode sensitivities and uncertainty-gated moving average \\
\midrule
\multicolumn{3}{@{}l}{\textbf{Model Architectures, Normalization Layers, and Evaluation Metrics}} \\
\midrule
GLM & Generalized Linear Model & Single-layer ($L=1$) exponential-family model (Section~\ref{sec:glm}) \\
MSE / NLL / PPL & Mean Sq.\ Err.\ / Neg.\ Log-Lik. & Regression ($R^2$, MSE), NLL, and perplexity $\mathrm{PPL}=\exp(\mathrm{NLL})$ \\
W/T/L, IQR, sd & Win-Tie-Loss, IQR, Std.\ Dev. & $1\sigma$-pooled counts, interquartile range $Q_{0.75}-Q_{0.25}$, split sd \\
MLP / FFN / CNN & Multi-Layer Perceptron / FFN / ConvNet & Fully connected ReLU networks ($L \in \{3,4\}$) and convolutional networks ($L=6$) \\
BN / LN / RMSNorm & Batch / Layer / RMS Normalization & $0$-homogeneous activation normalizations inducing radial null-spaces (Lemma~\ref{lem:norm_null}, Appendix~\ref{app:implementation}) \\
ResNet-18 / 34 & Deep Residual Networks ($18$ / $34$) & Residual ConvNets with $L=21$ (CIFAR-10) and $L=36$ (CIFAR-100) decay matrices \citep{he2016deep} \\
WRN-28-10 & Wide Residual Network ($28\times 10$) & Wide residual ConvNet with $L=29$ decay matrices on CIFAR-100 \citep{zagoruyko2016wide} \\
CCT-7 / CCT-14 & Compact Conv.\ Vision Transformers & \texttt{CCT-7/3$\times$2} ($L=32$) and \texttt{CCT-14/3$\times$2} ($L=60$) with conv tokenizer + SeqPool \citep{NEURIPS2021_ff1418e8} \\
ConvStem-CCT-6 / 12 & Conv-Stem Compact Transformers & $3$-stage residual conv stem + $6$- or $12$-block Transformer ($L=37, 59$) \citep{NEURIPS2021_ff1418e8} \\
LoRA / QLoRA & (Quantized) Low-Rank Adaptation & Rank-$16$ adapters ($A_l, B_l$) over $4$-bit NF4 frozen LLM weights \citep{hu2022lora,NEURIPS2023_1feb8787} \\
Llama-3.2-1B / 3B & Meta Llama-3.2 ($1$B / $3$B) & Pretrained LLMs ($L=225$ and $L=393$ LoRA matrices) finetuned on Stanford Alpaca \\
\bottomrule
\end{tabularx}
\end{table}

\section{Implementation and Guarantees}\label{app:implementation}

This appendix collects the formal numerical implementation statements and proofs referenced in Sections~\ref{sec:gap_proximal} to~\ref{sec:rg_alg} and~\ref{sec:limitations}: natural-gradient and K-FAC preconditioned updates (Appendix~\ref{app:impl_kfac}), minibatch Khatri-Rao Jacobian rank structure (Appendix~\ref{app:impl_kr}), Kronecker-factored Gramian streaming in $O(1)$ GPU memory (Appendix~\ref{app:impl_gram}), scale-invariant normalization null-spaces and radial gauge verification (Appendix~\ref{app:impl_gauge}), and score-preserving lumped-tail categorical whitening for large-vocabulary classification and LLMs (Appendix~\ref{app:impl_lumped}).

\subsection{Natural-Gradient and K-FAC Updates}\label{app:impl_kfac}

Whenever an optimizer preconditions parameter updates directly by the inverse Fisher metric $\bar{F}^{-1}$, as in Amari's natural gradient descent \citep{Amari_1998} or Kronecker-factored approximate curvature (K-FAC) \citep{martens2015optimizing}, the Fisher matrix inside Theorem~\ref{thm:proximal}'s proximal penalty cancels identically, yielding pure dimensionless decoupled shrinkage without trace conversion.

\begin{corollary}[Natural-Gradient and K-FAC GLOO Update]\label{cor:ngd_kfac}
Fix $\bar{F}\succ0$ and let $\hat{\mathcal{L}}_{\mathrm{sur}}(\theta,\theta_t)=\hat{L}_N(\theta)+\frac{\lambda}{2}\theta^\top\bar{F}\theta$. The natural-gradient update is
\begin{equation}
    \theta_{t+1} = \theta_t - \eta_t \bar{F}^{-1}\bigl(\nabla_\theta \hat{L}_N(\theta_t) + \lambda\bar{F}\theta_t\bigr)
    = (1 - \eta_t\lambda)\theta_t - \eta_t \bar{F}^{-1}\nabla_\theta \hat{L}_N(\theta_t).
\end{equation}
Its backward-Euler form is $(1 + \eta_t\lambda)^{-1}(\theta_t - \eta_t\bar{F}^{-1}\nabla_\theta\hat{L}_N(\theta_t))$. For K-FAC blocks $\bar{F}_l \approx S_l \otimes A_l$, it becomes $\mathrm{vec}(W_l)^+ = (1 + \eta_t\lambda_l)^{-1}[\mathrm{vec}(W_l) - \eta_t(S_l^{-1} \otimes A_l^{-1})\mathrm{vec}(\nabla_{W_l}\hat{L}_N)]$.
\end{corollary}
\begin{proof}
Differentiating $\hat{\mathcal{L}}_{\mathrm{sur}}(\theta, \theta_t)$ gives $\nabla_\theta \hat{L}_N + \lambda\bar{F}\theta$. Left-multiplying by $-\eta_t\bar{F}^{-1}$ uses $\bar{F}^{-1}(\lambda\bar{F}\theta) = \lambda\theta$, and substituting the Kronecker inverse $(S_l \otimes A_l)^{-1} = S_l^{-1} \otimes A_l^{-1}$ \citep{martens2015optimizing} yields the K-FAC update directly.
\end{proof}

Here the inverse Fisher preconditioner cancels the Fisher penalty directly, leaving dimensionless decoupled weight shrinkage as the natural-gradient and K-FAC specialization of GLOO \citep{Amari_1998,martens2015optimizing}.

\subsection{Minibatch Khatri-Rao Jacobian Structure}\label{app:impl_kr}

At a linear readout layer, the leave-one-out Jacobian projector reduces to the penultimate activations alone, whereas hidden-layer Jacobians couple forward activations with sample-varying backward sensitivities. Definition~\ref{def:khatri_rao} and Proposition~\ref{prop:khatri_rao} formalize why hidden layers generally have higher Jacobian rank than activation-only approximations.

\begin{definition}[Kronecker and Block Khatri-Rao Products]\label{def:khatri_rao}
\textnormal{(\citealp{KhatriRao1968}.)} For matrices $U \in \R^{m \times d_l}$ and row vectors $v^\top \in \R^{1 \times d_{l-1}}$, the Kronecker product $U \otimes v^\top \in \R^{m \times d_l d_{l-1}}$ satisfies the mixed-product identity $(U_1 \otimes v_1^\top)(U_2 \otimes v_2^\top)^\top = (U_1 U_2^\top)\langle v_1, v_2\rangle$. Given sample-indexed pairs $\{(U_i, v_i)\}_{i=1}^B$, stacking the $B$ Kronecker blocks $\{U_i \otimes v_i^\top\}_{i=1}^B$ vertically forms a \emph{row-wise block Khatri-Rao product} $\mathcal{K} \in \R^{mB \times d_l d_{l-1}}$.
\end{definition}

\begin{proposition}[Activation-Only Projectors]\label{prop:khatri_rao}
Let $\JJ_l\in\R^{mB\times d_l d_{l-1}}$ have sample blocks $J_{i,l}=B_{i,l}\otimes a_{i,l-1}^\top$, $i=1,\dots,B$, with activation matrix $A_{l-1}=[a_{1,l-1},\dots,a_{B,l-1}]^\top\in\R^{B\times d_{l-1}}$ and downstream sensitivities $B_{i,l}:=\partial z(x_i)/\partial a_{i,l}\in\R^{m\times d_l}$.
\begin{enumerate}
    \item At the linear readout $z_i=W_La_{i,L-1}$, $B_{i,L}=I_m$ and $\JJ_L=P_{\mathrm{comm}}(A_{L-1}\otimes I_m)$ for an orthogonal stride permutation $P_{\mathrm{comm}}$. Thus $P_{\JJ_L}$ depends only on $A_{L-1}$ and $\rank(\JJ_L)=m\rank(A_{L-1})\le m d_{L-1}$. The activation-only reduction also holds for $B=1$ when $\rank(L_1^\top B_{1,l})=\rank(L_1^\top)$.
    \item For $l<L$, $B>1$, and sample-varying $B_{i,l}$, $\rank(\JJ_l)=r^*:=\min(mB,d_l d_{l-1})$ outside a Zariski-closed subset of Lebesgue measure zero in $\R^{Bm d_l}\times\R^{B d_{l-1}}$. If $r^*>m d_{l-1}$, then almost everywhere $\rank(\JJ_l)>m\rank(A_{l-1})$ and $P_{\JJ_l}\neq P_{\mathrm{comm}}(P_{A_{l-1}}\otimes I_m)P_{\mathrm{comm}}^\top$.
\end{enumerate}
\end{proposition}
\begin{proof}
For Part~(1), when $B_{i,L} = I_m$ for all $i=1,\dots,B$, an orthogonal stride permutation $P_{\mathrm{comm}} \in \R^{mB \times mB}$ gives $\JJ_L = P_{\mathrm{comm}}(A_{L-1} \otimes I_m)$. Using $(U \otimes V)^+ = U^+ \otimes V^+$ yields $P_{\JJ_L} = P_{\mathrm{comm}}(P_{A_{L-1}} \otimes I_m)P_{\mathrm{comm}}^\top$, which depends exclusively on $A_{L-1}$ with $\rank(\JJ_L) = m\rank(A_{L-1})$. Similarly, when $B = 1$, $\tilde{J}_{1,l} = (L_1^\top B_{1,l}) \otimes a_{1,l-1}^\top$ has range $\ImOp(L_1^\top)$ whenever $\rank(L_1^\top B_{1,l}) = \rank(L_1^\top)$.

For Part~(2), $\rank(\JJ_l) < r^*$ if and only if all $r^* \times r^*$ polynomial minors of $\JJ_l$ vanish, which defines a Zariski-closed subset of $\R^{B m d_l} \times \R^{B d_{l-1}}$ that has Lebesgue measure zero as soon as one configuration attains rank $r^*$. Enumerating the standard basis pairs $\{(e_p, \tilde{e}_q) : 1 \le p \le d_l,\, 1 \le q \le d_{l-1}\}$ of $\R^{d_l} \times \R^{d_{l-1}}$ by assigning $a_{i,l-1} = \tilde{e}_{q(i)}$ and setting row $c \in \{1,\dots,m\}$ of $B_{i,l}$ to $e_{p(i,c)}^\top$ so the first $r^*$ pairs $(p(i,c), q(i))$ are distinct makes the first $r^*$ rows of $\JJ_l$ distinct orthonormal basis vectors $e_{p(i,c)}^\top \otimes \tilde{e}_{q(i)}^\top$ of $\R^{d_l d_{l-1}}$. Thus $\rank(\JJ_l) = r^*$ almost everywhere, strictly exceeding $m\rank(A_{l-1}) \le m d_{l-1}$ whenever $r^* > m d_{l-1}$.
\end{proof}

For example, $B>d_{l-1}$ and $d_l>m$ imply $r^*>m d_{l-1}$, which explains why the linear readout's activation-only projector generally does not extend to nonlinear hidden layers.

\subsection{Factored Gramian Streaming}\label{app:impl_gram}

Forming full $N_{\mathrm{obs}}\times p_l$ layer Jacobians explicitly would be prohibitive in deep networks. Proposition~\ref{prop:gram} shows how Algorithm~\ref{alg:rg_gloo} evaluates each layer Gramian $K_l$ and Fisher trace directly from forward activations and backpropagated sensitivities while keeping additional GPU working memory independent of network depth.

\begin{proposition}[Gramian Streaming and Memory Bounds]\label{prop:gram}
For a dense linear, convolutional, or LoRA layer $l$, let $C_{ij}^{(l)}:=\langle a_{i,l-1},a_{j,l-1}\rangle$ and $\tilde B_{i,l}:=L_i^\top\frac{\partial z(x_i)}{\partial a_{i,l}}\in\R^{m_{\mathrm{eff}}\times d_l}$, where $d_l:=\dim(a_{i,l})$. For $K_l\in\R^{N_{\mathrm{obs}}\times N_{\mathrm{obs}}}$,
\begin{equation}\label{eq:gram_block}
    [K_l]_{i,j} = \bigl(\tilde{B}_{i,l} \tilde{B}_{j,l}^\top\bigr) C_{ij}^{(l)}, \qquad
    \tr(F_l) = \frac{1}{B_{\mathrm{eff}}}\sum_{i=1}^{B_{\mathrm{eff}}} \|\tilde{B}_{i,l}\|_F^2\, C_{ii}^{(l)}.
\end{equation}
Offloading all $K_l$ to host RAM and streaming them one at a time in Algorithm~\ref{alg:rg_gloo} requires $O(LN_{\mathrm{obs}}^3)$ factorization time, $O(N_{\mathrm{obs}}^2)$ additional GPU memory for the Gramian sweep, and $O(LN_{\mathrm{obs}}^2)$ host memory.
\end{proposition}
\begin{proof}
\emph{Step 1 (Softmax Fisher factorization):}
For $p_i = \mathrm{softmax}(z_i) \in \mathring{\Delta}^{m-1}$, define $L_i^\top := \mathrm{diag}(\sqrt{p_i})(I_m - \mathbf{1}p_i^\top) \in \R^{m \times m}$, so $L_i L_i^\top = (I_m - p_i\mathbf{1}^\top)\mathrm{diag}(p_i)(I_m - \mathbf{1}p_i^\top) = \mathrm{diag}(p_i) - p_i p_i^\top = H_{\varphi^*}(z_i)$ with $\ker(L_i) = \Span(\sqrt{p_i})$. For any $\tilde{y}_i \in \Delta^{m-1}$, the Pearson residual $\tilde{r}_i := \mathrm{diag}(\sqrt{p_i})^{-1}(p_i - \tilde{y}_i)$ satisfies $L_i \tilde{r}_i = p_i - \tilde{y}_i$ and $\langle \sqrt{p_i}, \tilde{r}_i\rangle = \mathbf{1}^\top(p_i - \tilde{y}_i) = 0 \implies \tilde{r}_i \perp \ker(L_i)$, proving $\tilde{r}_i = L_i^+(p_i - \tilde{y}_i)$ identically via $m_{\mathrm{eff}}$ batched vector-Jacobian products seeded by $v_{i,c} = \sqrt{p_{i,c}}(e_c - p_i)$.

\medskip\noindent\emph{Step 2 (Factored Gramian and Fisher trace):}
For a dense layer $a_{i,l} = W_l a_{i,l-1}$, $\tilde{J}_{i,l} = \tilde{B}_{i,l} \otimes a_{i,l-1}^\top$ \citep{martens2015optimizing}, so the Kronecker mixed-product identity (Definition~\ref{def:khatri_rao}) gives $[K_l]_{i,j} = \tilde{J}_{i,l}\tilde{J}_{j,l}^\top = (\tilde{B}_{i,l}\tilde{B}_{j,l}^\top)\langle a_{i,l-1}, a_{j,l-1}\rangle = (\tilde{B}_{i,l}\tilde{B}_{j,l}^\top)C_{ij}^{(l)}$ and $\tr(F_l) = \frac{1}{B_{\mathrm{eff}}}\sum_{i=1}^{B_{\mathrm{eff}}}\tr([K_l]_{i,i})$, proving~\eqref{eq:gram_block}. LoRA adapters $\Delta W_l = \frac{\alpha_{\mathrm{lora}}}{r} B_l A_l$ use $C_{ij}^{(l,A)} = \langle a_{i,l-1}, a_{j,l-1}\rangle$ for $A_l$ and bottleneck inner products $C_{ij}^{(l,B)} = \langle A_l a_{i,l-1}, A_l a_{j,l-1}\rangle$ for $B_l$, while \texttt{Conv2d} uses unfolded patches (or the fast spatial-mean surrogate $C_{ij}^{(l)} = \frac{k_H k_W}{H_{\mathrm{in}}W_{\mathrm{in}}}\sum_{h,w}\langle a_{i,l-1}[:,h,w], a_{j,l-1}[:,h,w]\rangle$ with spatially summed $\tilde{B}_{i,l}$).

\medskip\noindent\emph{Step 3 (GPU memory bound):}
Stage~1 of Algorithm~\ref{alg:rg_gloo} forms one $N_{\mathrm{obs}}\times N_{\mathrm{obs}}$ matrix $K_l$ at a time during backpropagation, offloads it to host CPU RAM (\texttt{bfloat16} for $L > 64$, FP32 otherwise), and frees GPU $K_l$. Stage~2 holds only $K_{\le l}$, one streamed $K_l$, and its $N_{\mathrm{obs}}\times N_{\mathrm{obs}}$ Cholesky factor on GPU simultaneously, bounding the additional Gramian working memory by $O(N_{\mathrm{obs}}^2)$ independent of $L$ and $p_l$, without bounding total training memory.
\end{proof}

Here $N_{\mathrm{obs}}=m_{\mathrm{eff}}B_{\mathrm{eff}}$ counts retained scalar outputs in the calibration batch. The calibration size $B_{\mathrm{eff}}$ counts examples, or selected supervised token positions for LLMs, and need not equal the optimizer batch size. The Gramian GPU working memory is therefore $O((m_{\mathrm{eff}}B_{\mathrm{eff}})^2)$, or $O(B_{\mathrm{eff}}^2)$ at fixed output compression, independently of training-set size $N$ and depth $L$. Offloading follows backpropagation ($l=L\downarrow1$), whereas the Cholesky sweep streams in forward order ($l=1\uparrow L$). Host storage remains $O(LN_{\mathrm{obs}}^2)$, and dense factorization costs $O(LN_{\mathrm{obs}}^3)$ per coefficient refresh. The GPU bound excludes model parameters, optimizer state, activations, logits, and sensitivity/cotangent tensors. LoRA uses the layer factorization of \citet{hu2022lora}.

\subsection{Scale-Invariant Normalization and Radial Gauges}\label{app:impl_gauge}

Normalization layers and homogeneous activations allow weights to be rescaled without changing network predictions, which would otherwise distort raw curvature estimates. Lemma~\ref{lem:norm_null} characterizes the resulting radial null-space, and Proposition~\ref{prop:radial_gauge} verifies that evaluating Gramians on a canonical reference sphere restores invariance to weight rescaling.

\begin{lemma}[Euler Radial Null-Space]\label{lem:norm_null}
\textnormal{(After \citealp{arora2019theoretical,li2020exponential}.)} Suppose layer $l$ with projection weights $W_l \neq 0$ is immediately followed by a positively $0$-homogeneous normalization map $\mathrm{Norm}(c\,W_l a) = \mathrm{Norm}(W_l a)$ ($c > 0$, e.g.\ BatchNorm, LayerNorm, or zero-$\epsilon$ RMSNorm). Then for every sample $x_i$, $w_l = \mathrm{vec}(W_l)$ lies in the exact null-space of $J_{i,l}$ and $F_l$: $J_{i,l} w_l = 0$ and $F_l w_l = 0$.
\end{lemma}
\begin{proof}
Differentiating the $0$-homogeneous identity $f(x_i, c W_l) \equiv f(x_i, W_l)$ with respect to $c$ at $c = 1$ via Euler's homogeneous function theorem gives $0 = J_{i,l} w_l$ \citep{arora2019theoretical}, and hence $F_l w_l = \frac{1}{N}\sum_{i=1}^N J_{i,l}^\top H_{\varphi^*}(z_i)(J_{i,l} w_l) = 0$. Following standard decoupled weight-decay practice \citep{loshchilov2019decoupled}, 2D+ projection matrices (\texttt{Linear.weight}, \texttt{Conv2d.weight}, LoRA $A_l, B_l$) enter \texttt{decay\_group}, whereas 1D affine gains, biases, and embeddings remain unpenalized ($\lWD = 0$).
\end{proof}

\begin{proposition}[Canonical Radial Gauge Invariance]\label{prop:radial_gauge}
Let layer $l$ be followed by a $0$-homogeneous normalization map or paired with a $1$-homogeneous piecewise-linear rescaling $(W_l\mapsto cW_l,\ W_{l+1}\mapsto c^{-1}W_{l+1},\ c>0)$. Set $r_{0,l}=\sqrt{2d_{\mathrm{out},l}}$ and $\hat W_l:=\frac{r_{0,l}}{\|W_l\|_F}W_l$, and define
\begin{equation}\label{eq:radial_gauge_def}
    K_l^{\mathrm{gauge}} := \left(\frac{\|W_l\|_F}{r_{0,l}}\right)^{\!2} K_l(W_l), \qquad
    \tr(F_l^{\mathrm{gauge}}) := \left(\frac{\|W_l\|_F}{r_{0,l}}\right)^{\!2} \tr(F_l(W_l)).
\end{equation}
Then $K_l^{\mathrm{gauge}}$ and $\lWDl$ are invariant under the stated rescaling. For AdamW, use $\bar d_l^{\mathrm{gauge}}=(\|W_l\|_F/r_{0,l})\bar d_l$.
\end{proposition}
\begin{proof}
Differentiating $f(x_i, c W_l) \equiv f(x_i, W_l)$ (with $W_{l+1} \mapsto c^{-1}W_{l+1}$ in the $1$-homogeneous case) with respect to $c W_l$ gives $J_{i,l}(c W_l) = c^{-1}J_{i,l}(W_l)$, so $K_l(c W_l) = c^{-2}K_l(W_l)$ and $\tr(F_l(c W_l)) = c^{-2}\tr(F_l(W_l))$. Multiplying by $(\|c W_l\|_F / r_{0,l})^2 = c^2(\|W_l\|_F / r_{0,l})^2$ cancels $c^{-2}$ identically.
\end{proof}

The identities $J_{i,l}(cW_l)=c^{-1}J_{i,l}(W_l)$, $K_l(cW_l)=c^{-2}K_l(W_l)$, and $\tr(F_l(cW_l))=c^{-2}\tr(F_l(W_l))$ make the raw decay scale as $\lWDl\propto c^{-2}$ when $\|W_l\|_F$ grows. Evaluation at the canonical fan-out radius removes this dependence, restoring the quadratic scaling $\frac12\lWDl\|W_l\|_F^2\propto c^2$.

\subsection{Softmax Whitening for Large Vocabularies}\label{app:impl_lumped}

When the number of classes $m$ is large, backpropagating all $m$ output directions per calibration step is unnecessary because most predicted probability mass concentrates on a small subset of classes. Proposition~\ref{prop:lumped_bregman} shows that retaining the target class and top predicted classes while lumping the remaining tail into a single state preserves the exact parameter score and calibrates residual norms stably.

\begin{proposition}\label{prop:lumped_bregman}
Let $m>m_{\mathrm{eff}}\ge3$, $y_i\in\{1,\dots,m\}$, and $p_i=\mathrm{softmax}(z_i)\in\mathring{\Delta}^{m-1}$. Define $S_i=\{y_i\}\cup\mathrm{top}\text{-}(m_{\mathrm{eff}}-2)_{c\neq y_i}(p_{i,c})$, $T_i=\{1,\dots,m\}\setminus S_i$, and $\bar p_i=(p_{i,S_i},p_{i,\mathrm{tail}})\in\Delta^{m_{\mathrm{eff}}-1}$, with $p_{i,\mathrm{tail}}:=\sum_{c\in T_i}p_{i,c}$ and $\bar y_i=e_1\in\R^{m_{\mathrm{eff}}}$.
\begin{enumerate}
    \item For $\bar J_{i,S_i}=J_{i,S_i}$ and $\bar J_{i,\mathrm{tail}}=\sum_{c\in T_i}\frac{p_{i,c}}{p_{i,\mathrm{tail}}}J_{i,c}$, we have $\mathbf1^\top\bar p_i=1$, $\bar L_i\bar L_i^\top=\mathrm{diag}(\bar p_i)-\bar p_i\bar p_i^\top$, and $\bar J_i^\top(\bar p_i-\bar y_i)=J_i^\top(p_i-\tilde y_i)=s_i(\theta)$ for every $J_i$.
    \item Let $\bar r_i:=\mathrm{diag}(\sqrt{\bar p_i})^{-1}(\bar p_i-\bar y_i)$, $\hat u_i:=\bar r_i/\|\bar r_i\|_2$, and $\tilde r_i:=\sqrt{-\log p_{i,y_i}}\,\hat u_i$. Then $\|\bar r_i\|_2^2=\frac{1-p_{i,y_i}}{p_{i,y_i}}$ and $\|\tilde r_i\|_2^2=-\log p_{i,y_i}$, agreeing to leading order in $1-p_{i,y_i}$ as $p_{i,y_i}\to1$.
\end{enumerate}
\end{proposition}
\begin{proof}
Because $y_i \in S_i$, we have $\tilde{y}_{i,c} = 0$ for every tail class $c \in T_i$. Multiplying $\bar{p}_{i,\mathrm{tail}} = p_{i,\mathrm{tail}}$ by $\bar{J}_{i,\mathrm{tail}}^\top$ cancels $p_{i,\mathrm{tail}}$ in the denominator to give $\bar{J}_{i,\mathrm{tail}}^\top \bar{p}_{i,\mathrm{tail}} = \sum_{c\in T_i} p_{i,c} J_{i,c}^\top$, and adding the exact $S_i$ coordinates gives $\bar{J}_i^\top(\bar{p}_i - \bar{y}_i) = J_i^\top(p_i - \tilde{y}_i) = s_i(\theta)$, proving Claim~(1). For Claim~(2), $\|\bar{r}_i\|_2^2 = \frac{(1-p_{i,y_i})^2}{p_{i,y_i}} + (1 - p_{i,y_i}) = \frac{1 - p_{i,y_i}}{p_{i,y_i}}$, which for $p_{i,y_i} = 1 - \epsilon$ ($\epsilon \to 0^+$) agrees with $-\log(1-\epsilon) = \epsilon + O(\epsilon^2)$ to leading order while $-\log p_{i,y_i} \ll p_{i,y_i}^{-1}$ prevents misclassified outliers ($p_{i,y_i} \ll 1$) from dominating $\|\tilde{r}\|_2^2$.
\end{proof}

The construction reduces the vocabulary to an active head and a lumped tail. Note, that rescaling preserves the residual direction, but not the score magnitude. Examples include $m=100$ on CIFAR-100 and $m=128{,}256$ on Llama-3.2. The calibrated norm matches the exact NLL Bregman divergence and grows logarithmically, rather than as $1/p_{i,y_i}$, on low-confidence samples.

\section{Datasets and Experimental Protocols}\label{app:datasets}

\subsection{Tabular Datasets}
To evaluate GLOO across well-understood linear and GLM settings, we assembled $30$ public datasets ($19$ regression and $11$ classification, totaling $174{,}867$ instances) from UCI, OpenML \citep{Vanschoren_2014,JMLR:v22:19-920}, and \texttt{scikit-learn} \citep{sklearn} guided by four criteria: (i) established benchmark status in regularization and model-selection studies, (ii) feature dimensionality $d \in [3, 216]$ permitting exact SVD/IRLS reference verification, (iii) sample sizes spanning $N \in [20, 32{,}561]$, and (iv) domain diversity across biomedical, physical, environmental, vision-feature, and socioeconomic tasks (Tables~\ref{tab:regression_datasets} and~\ref{tab:classification_datasets}).

\begin{table}[!htbp]
\centering
\caption{Statistics and original sources of the $19$ public regression datasets ($105{,}389$ total samples).}
\label{tab:regression_datasets}
\footnotesize
\setlength{\tabcolsep}{0pt}
\begin{tabular*}{\textwidth}{@{\extracolsep{\fill}}lrrl@{}}
\toprule
\textbf{Dataset} & \textbf{$N$} & \textbf{$d$} & \textbf{Original Source} \\
\midrule
Linnerud Weight & 20 & 3 & \citet{sklearn} \\
Yacht Hydrodynamics & 308 & 6 & \citet{Vanschoren_2014} \\
Diabetes & 442 & 10 & \citet{efron2004least} \\
QSAR Aquatic Toxicity & 546 & 8 & \citet{Vanschoren_2014} \\
Energy Efficiency & 768 & 8 & \citet{tsanas2012accurate} \\
Concrete Compressive Strength & 1,030 & 8 & \citet{yeh1998modeling} \\
Ames Housing & 1,460 & 37 & \citet{decock2011ames} \\
Airfoil Self-Noise & 1,503 & 5 & \citet{Vanschoren_2014} \\
Wine Quality & 1,599 & 11 & \citet{cortez2009modeling} \\
Abalone & 4,177 & 10 & \citet{Vanschoren_2014} \\
Friedman 1 & 5,000 & 10 & \citet{friedman1991multivariate} \\
Friedman 2 & 5,000 & 4 & \citet{friedman1991multivariate} \\
Make Regression & 5,000 & 20 & \citet{sklearn} \\
Superconductivity & 10,000 & 81 & \citet{hamidieh2018data} \\
Online News Popularity & 10,000 & 58 & \citet{Fernandes_2015} \\
SGEMM GPU Kernel Performance & 10,000 & 14 & \citet{Nugteren_2015} \\
SARCOS Inverse Dynamics & 10,000 & 21 & \citet{Vijayakumar_2005} \\
Bike Sharing Demand & 17,379 & 16 & \citet{fanaee2014event} \\
California Housing & 20,640 & 8 & \citet{pace1997meaning} \\
\midrule
\textbf{Total (19 regression benchmarks)} & \textbf{105,389} & - & - \\
\bottomrule
\end{tabular*}
\end{table}

\begin{table}[!htbp]
\centering
\caption{Statistics and original sources of the $11$ public classification datasets ($69{,}478$ total samples).}
\label{tab:classification_datasets}
\footnotesize
\setlength{\tabcolsep}{0pt}
\begin{tabular*}{\textwidth}{@{\extracolsep{\fill}}lrrrl@{}}
\toprule
\textbf{Dataset} & \textbf{$N$} & \textbf{$d$} & \textbf{$m$} & \textbf{Original Source} \\
\midrule
Iris & 150 & 4 & 3 & \citet{fisher1936use} \\
Wine & 178 & 13 & 3 & \citet{Aeberhard_1994} \\
Breast Cancer Wisconsin & 569 & 30 & 2 & \citet{wolberg1990multisurface} \\
Statlog Vehicle Silhouettes & 846 & 18 & 4 & \citet{Vanschoren_2014} \\
Banknote Authentication & 1,372 & 4 & 2 & \citet{Vanschoren_2014} \\
Optical Recognition of Digits & 1,797 & 64 & 10 & \citet{sklearn} \\
MFeat Factors & 2,000 & 216 & 10 & \citet{Vanschoren_2014} \\
Spambase & 4,601 & 57 & 2 & \citet{Vanschoren_2014} \\
Phoneme & 5,404 & 5 & 2 & \citet{Vanschoren_2014} \\
Letter Recognition & 20,000 & 16 & 26 & \citet{frey1991letter} \\
Adult Census Income & 32,561 & 108 & 2 & \citet{Vanschoren_2014} \\
\midrule
\textbf{Total (11 classification benchmarks)} & \textbf{69,478} & - & - & - \\
\bottomrule
\end{tabular*}
\end{table}

\subsection{Training Protocols and Reproducibility}
Unless specified otherwise below, the deep-learning implementation uses fixed RG-GLOO defaults $\delta_0=10^{-4}$, $c_\delta=0.02$, $\epsilon_{\mathrm{floor}}=10^{-6}$, $m_{\mathrm{eff}}=16$, $\beta_{\mathrm{EMA}}=0.8$, $\mu_l=\tau_l$ (SGD) or $\mu_l=\tau_l/\bar d_l$ (AdamW), and post-scaling safety bounds $[10^{-6},10^2]$. In the vision AdamW implementation, setting the optimizer decay to $\lWDl/(1+\eta_t\lWDl)$ gives $w_l^+=(1+\eta_t\lWDl)^{-1}w_l-\eta_tD_l^{-1}\hat m_l$. This contracts the old weights but differs from the full proximal update, which also contracts the gradient displacement (Section~\ref{sec:adamw}). The LLM implementation instead applies capped manual shrinkage before the optimizer step, as detailed below.
\begin{itemize}
    \item \textbf{CIFAR-10 Vision \& End-to-End HPO Suite (Sections~\ref{sec:exp_grid} and~\ref{sec:exp_deep}):} Standard $50{,}000 / 10{,}000$ split \citep{krizhevsky2009learning,Torralba_2008}, random crop ($32\times 32$, padding $4$) + horizontal flip, $40$ epochs, batch size $128$, step-LR decay ($\times 0.1$ at Epoch~$30$, $n=3$ seeds) under SGD ($\eta = 0.1$, momentum $0.9$, default $\lWD = 5\times 10^{-4}$) and AdamW ($\eta = 3\times 10^{-4}$, default $\lWD = 10^{-2}$). Extended full-data grids sweep $24$ points in $[10^{-8}, 25]$ on MLP and $15$ (SGD) or $19$ (AdamW) points in $[10^{-8}, 200]$ on ResNet-18 and report the held-out Test Oracle minimum $\lWD^* = \argmin_{\lWD}\mathrm{Test\ NLL}$. The MLP Test Oracle grid in Figure~\ref{fig:wd_grids_app}a is evaluated at epoch $30$ before the learning-rate drop, whereas Table~\ref{tab:deep_results} compares epoch-$40$ RG-GLOO with the fixed $\lWD=10^{-2}$ baseline. Validation HPO methods ($90\%/10\%$ train/val, selecting $\hat{\lambda}_{\mathrm{WD}} = \argmin\mathrm{Val\ NLL}$ before held-out test evaluation) evaluate ASHA (rungs $\{4, 13, 40\}$), BOHB, Random Search, Mat\'ern-$5/2$ GP-BO, 1D TPE, $21$-D Layer-Wise TPE, and the $19$-point Extended WD Grid over $[10^{-8}, 200]$. Online GLOO-Global and RG-GLOO use full training data, $K = 50$, $B_{\mathrm{eff}} = 256$, and $2$-epoch warmup.
    \item \textbf{CIFAR-100 Vision Transformers, Hybrids, and ConvNets (Sections~\ref{sec:exp_deep} and~\ref{sec:exp_postnorm}):} Standard $50{,}000 / 10{,}000$ split ($100$ classes, $n=3$ seeds, \citealp{krizhevsky2009learning}). \texttt{CCT-7/3$\times$2} ($L=32$, \citealp{hassani2021escaping}) uses $100$ epochs, AdamW $\eta = 5\times 10^{-4}$, $5$-epoch warmup + cosine decay, batch $128$, standard crop+flip, and a $17$-point WD grid $[10^{-6}, 10^2]$. \texttt{CCT-14/3$\times$2} ($L=60$, $200$ epochs, $\eta = 5\times 10^{-4}$), \texttt{ConvStem-CCT-6} ($L=37$, $160$ epochs, $\eta = 8\times 10^{-4}$), and \texttt{ConvStem-CCT-12} ($L=59$, $180$ epochs, $\eta = 6\times 10^{-4}$) use AutoAugment + $16\times 16$ Cutout, extended WD grids through $\lWD = 25$, $K = 100$, $B_{\mathrm{eff}} = 128$, and trace-preserving conversion $\mu_l = \tau_l/\bar{d}_l$, reporting the held-out Test Oracle minimum $\lWD^* = \argmin_{\lWD}\mathrm{Test\ NLL}$. ConvNets (\texttt{ResNet-34} $L=36$, \texttt{WRN-28-10} $L=29$) evaluate both canonical $200$-epoch step-LR Nesterov SGD ($\eta = 0.1 \times 0.2$ at $\{60, 120, 160\}$, $\lWD^* = 5\times 10^{-4}$, $K=50$) \citep{he2016deep,zagoruyko2016wide} and $150$-epoch cosine AdamW ($\eta = 10^{-3}$, Cutout-$16$, WD grid through $25$).
    \item \textbf{Llama-3.2 QLoRA Finetuning (Section~\ref{sec:exp_deep}):} RG-GLOO finetunes pretrained \texttt{Llama-3.2-1B} and \texttt{Llama-3.2-3B} in $4$-bit NF4 (\texttt{bfloat16}) with rank-$16$ ($\alpha_{\mathrm{lora}} = 32$) LoRA adapters \citep{hu2022lora,NEURIPS2023_1feb8787} on \texttt{q\_proj}, \texttt{k\_proj}, \texttt{v\_proj}, \texttt{o\_proj}, \texttt{gate\_proj}, \texttt{up\_proj}, \texttt{down\_proj} plus \texttt{lm\_head} (\texttt{lm\_head.lora\_A} frozen, giving $L = 225$ and $L = 393$ trainable matrices), trained on $52$k Stanford Alpaca ($1{,}000$-example validation split, max sequence length $512$, effective batch $32$, AdamW $\eta = 2\times 10^{-4}$, linear warmup + cosine decay, gradient clip $1.0$, $n=3$ seeds). The Dropout $0.1$ Baseline uses LoRA dropout $0.1$ ($\lWD=0$), whereas RG-GLOO uses dropout $0$, calibrates online on training data, and reports epoch-$1$ held-out Alpaca evaluation. RG-GLOO refreshes every $K = 50$ optimizer steps ($B_{\mathrm{eff}} = 128$, $m_{\mathrm{eff}} = 16$, $5\%$ warmup, host-RAM \texttt{bfloat16} Gramian offload), and evaluates out-of-distribution perplexity on WikiText-103 \citep{merity2017pointer}. The LLM update applies a gradient-force cap and bounds the manual per-step shrinkage fraction by $0.99$ before the AdamW step.
    \item \textbf{Implementation and Reproducibility:} The accompanying implementation includes numerical checks of Ward conservation, coarse-graining direction, Khatri-Rao rank, radial gauge invariance, lumped-tail Bregman whitening, and AdamW preconditioning, together with scripts for the tabular GLM benchmarks, $d/N$ transition curves, vision/HPO sweeps, and LLM QLoRA training.
\end{itemize}

\section{Consistency of Averaged GLOO}\label{app:shared_consistency}

We distinguish approximation of LOO risk values at a coefficient refresh from consistency of the minimizer of a frozen surrogate. The former retains the aggregation constant in~\eqref{eq:steiner_main}; the latter depends on the location of the consensus anchor.

\subsection{Proof of Lemma~\ref{lem:shared_risk_consistency}}\label{app:shared_risk_proof}

Lemma~\ref{lem:shared_risk_consistency} bounds the approximation error between the consensus-centered quadratic surrogate at a refresh iterate $\theta_t$ and the empirical leave-one-out risk.

\begin{proof}
All quantities are evaluated at $\theta_t$. Abbreviate $Q_\beta:=Q_{\beta,t}(\theta_t)$ and
$\delta_t:=\hat L_N(\theta_t)-\hat L_N(\hat\theta)$. Apply Theorem~\ref{thm:gap} to each observation, average~\eqref{eq:gap_identity}, and use~\eqref{eq:loocv_decomp} to obtain
\[
 \LOOCV=\hat L_N(\hat\theta)+\overline{\lambda I}+\bar R.
\]
Applying Theorem~\ref{thm:proximal} once to the collection of quadratic penalties gives, by~\eqref{eq:steiner_main},
$\hat{\mathcal L}_{\mathrm{sur}}(\theta_t,\theta_t)+C_t
=\hat L_N(\theta_t)+\Lambda_t\bar Q$.
Define the empirical covariance with normalization $1/N$ by
$\operatorname{Cov}_N(\lambda,I):=\overline{\lambda I}-\Lambda_t\bar I$.
Subtracting yields
\begin{equation}\label{eq:shared_risk_error}
 \hat{\mathcal L}_{\mathrm{sur}}(\theta_t,\theta_t)+C_t-\LOOCV
 =\delta_t-\bar R-\operatorname{Cov}_N(\lambda,I)
   +\Lambda_t(\bar Q-\bar I).
\end{equation}
Cauchy--Schwarz gives $|\operatorname{Cov}_N(\lambda,I)|\le s_\lambda s_I$, while~\eqref{eq:common_metric_bound} gives $|\bar Q-\bar I|\le D_t$. Since $\Lambda_t\ge0$,
\begin{equation}\label{eq:shared_risk_error_bound}
 \left|\hat{\mathcal L}_{\mathrm{sur}}(\theta_t,\theta_t)+C_t-\LOOCV\right|
 \le |\delta_t|+|\bar R|+s_\lambda s_I+\Lambda_t D_t.
\end{equation}
The assumptions make every term on the right $o_p(1)$. Equation~\eqref{eq:shared_risk_consistency} follows, and adding an $o_p(1)$ difference preserves any probability limit of LOO risk.
\end{proof}

The dispersion condition in Lemma~\ref{lem:shared_risk_consistency} can be weakened to
\[
 \operatorname{Cov}_N(\lambda,I)=o_p(1),\qquad \Lambda_t D_t=o_p(1).
\]
The relevant covariance uses the Fisher integral $I_\beta$; the covariance with $b_\beta$ in Theorem~\ref{thm:proximal} instead measures sharing before the common-metric approximation. Neither covariance vanishes merely because individual geometric remainders do.

A useful alternative requires only control of the averaged GLOO coefficient. Suppose the full-data and leave-one-out fits are stationary in the identifiable coordinates and lie in $\mathcal B$, as in Assumption~\ref{assump:detailed}. On the event in (A2), let $m_0:=\lambda_{\min}/2$. Stationarity of the leave-one-out objective implies
$\nabla\hat L_N(\hat\theta^{(-\beta)})=N^{-1}\nabla l_\beta(\hat\theta^{(-\beta)})$.
Strong convexity of $\hat L_N$, its stationarity at $\hat\theta$, and (A1) therefore give
\[
 m_0\|\hat\theta^{(-\beta)}-\hat\theta\|_2
 \le \|\nabla\hat L_N(\hat\theta^{(-\beta)})\|_2
 \le \frac{M_\beta}{N}.
\]
The segment joining the two fits lies in the convex ball $\mathcal B$, so (A1) also gives
$|l_\beta(\hat\theta^{(-\beta)})-l_\beta(\hat\theta)|
\le M_\beta^2/(m_0N)$.
Because $N^{-1}\sum_\beta M_\beta^2=O_p(1)$, averaging proves
\begin{equation}\label{eq:loo_erm_stability}
 \left|\LOOCV-\hat L_N(\hat\theta)\right|
 \le \frac{1}{m_0N^2}\sum_\beta M_\beta^2
 =O_p(N^{-1}).
\end{equation}
If $\bar R=o_p(1)$, the averaged gap identity now yields
$\overline{\lambda I}=\LOOCV-\hat L_N(\hat\theta)-\bar R=o_p(1)$.
Since $\lambda_\beta,I_\beta\ge0$,
\[
 |\operatorname{Cov}_N(\lambda,I)|
 \le \overline{\lambda I}+\Lambda_t\bar I.
\]
Consequently, the additional product condition $\Lambda_t\bar I=o_p(1)$ suffices for vanishing averaging error. In particular,
$\Lambda_t=O_p(1)$ and $\bar I=o_p(1)$ suffice, with no bound on the largest rate or its second moment. Together with $\delta_t=o_p(1)$, $\bar R=o_p(1)$, and $\Lambda_t D_t=o_p(1)$, these conditions prove~\eqref{eq:shared_risk_consistency}. The metric condition concerns the shared $\bar F=F_N(\theta_t)$ explicitly; chartwise homogeneity in (A4) alone does not assert it.

Lemma~\ref{lem:shared_risk_consistency} evaluates the surrogate at the iterate where its rate is refreshed. At another admissible $\theta$, evaluate the per-sample rates, transport integrals, remainders, and covariance at $\theta$, while keeping the anchors and quadratic metric fixed. Retaining $\Lambda_t$ then adds
$[\Lambda_t-\blGLOO(\theta)]\bar I(\theta)$ to the corresponding identity~\eqref{eq:shared_risk_error}, so this term must also vanish for the same risk comparison. For the centered objective alone, the difference in~\eqref{eq:shared_risk_consistency} is reduced by $C_t$, so retaining its LOO probability limit additionally requires $C_t=o_p(1)$ or restoring that known constant.

\subsection{Proof of Lemma~\ref{lem:shared_minimizer_consistency}}\label{app:shared_minimizer_proof}

Lemma~\ref{lem:shared_minimizer_consistency} shows that minimizing the frozen consensus-centered surrogate remains consistent whenever the consensus anchor converges to the empirical risk minimizer.

\begin{proof}
Write $f_N:=\hat L_N$, $c_N:=\bar\theta_\perp$, and
$P_N(\theta):=\Lambda_t\|\theta-c_N\|_{\bar F}^2/2$.
The objective $f_N+P_N$ is continuous and strongly convex on compact $\mathcal B$, so its minimizer exists and is unique. The feasible point $c_N$ satisfies $P_N(c_N)=0$, whereas $P_N(\theta)\ge0$ everywhere. Optimality thus gives
\[
 f_N(\theta_N^{\mathrm{sur}})
 \le f_N(\theta_N^{\mathrm{sur}})+P_N(\theta_N^{\mathrm{sur}})
 \le f_N(c_N).
\]
Using $\nabla f_N(\hat\theta)=0$ and the Hessian bounds along the segments in $\mathcal B$ yields
\[
 \frac{m_N}{2}\|\theta_N^{\mathrm{sur}}-\hat\theta\|_2^2
 \le f_N(\theta_N^{\mathrm{sur}})-f_N(\hat\theta)
 \le f_N(c_N)-f_N(\hat\theta)
 \le \frac{L_N}{2}\|c_N-\hat\theta\|_2^2.
\]
Taking square roots proves~\eqref{eq:shared_minimizer_bound}. If $L_N/m_N=O_p(1)$ and $c_N-\hat\theta=o_p(1)$, the bound is $o_p(1)$. In particular, $\hat\theta\to_p\theta^*$ implies $\theta_N^{\mathrm{sur}}\to_p\theta^*$.
\end{proof}

For (A1)-(A2), one may take $m_N=\lambda_{\min}/2$ with probability tending to one and $L_N=N^{-1}\sum_\beta M_\beta=O_p(1)$, on identifiable coordinates. Anchors in $\mathcal B$ have a mean in $\mathcal B$ by convexity. Their mean must additionally approach $\hat\theta$; for example, $N^{-1}\sum_\beta\|\theta_\perp^{(\beta)}-\hat\theta\|_2^2=o_p(1)$ suffices by Jensen's inequality. No independence of the anchors or upper bound on the averaged GLOO coefficient is needed. The lemma concerns minimizers of frozen consensus-centered objectives on $\mathcal B$; an unconstrained minimizer satisfies the same bound whenever it lies there.